\documentclass[11pt,a4paper]{article}
\usepackage[margin=25mm]{geometry}
\usepackage[T1]{fontenc}
\usepackage{lmodern,microtype,booktabs,amsmath,amssymb,graphicx,enumitem,array,float,multirow}
\usepackage[table]{xcolor}
\usepackage[colorlinks=true,linkcolor=blue,citecolor=blue,urlcolor=blue]{hyperref}
\usepackage{caption}
\usepackage{pgfplots}
\pgfplotsset{compat=1.18}
\setlist{itemsep=2pt,topsep=4pt}
\newcommand{\best}[1]{\textbf{#1}}

\newcommand{\pctgt}{\%\text{GT}}
\newcommand{\SNRCov}{SNR-Cov}
\newcommand{\SINRCov}{SINR-Cov}
\newcommand{\SINRCovG}[1]{SINR-Cov\textsubscript{#1}}
\newcommand{\SINRSum}{SINR-Sum}
\newcommand{\SINRCap}{SINR-Cap}
\newcommand{\SNRCap}{SNR-Cap}
\newcommand{\TwinField}{TwinField}
\newcommand{\SumField}{SumField}
\newcommand{\ObjField}{ObjField}
\newcommand{\TwinDiff}{TwinDiff}
\newcommand{\ValueField}{ValueField}
\newcommand{\ci}[2]{\ensuremath{#1{\scriptstyle\,\pm\,#2}}}  %

\definecolor{oiblue}{RGB}{0,114,178}
\definecolor{oigreen}{RGB}{0,158,115}
\definecolor{oiorange}{RGB}{230,159,0}
\definecolor{oipink}{RGB}{204,121,167}
\definecolor{oiverm}{RGB}{213,94,0}
\definecolor{oisky}{RGB}{86,180,233}
\definecolor{oidark}{RGB}{51,51,51}

\title{Learning Conditional and Joint Transmitter\\ Placement from City Maps}
\author{\c{C}a{\u{g}}kan Yapar}

\begin{document}
\maketitle

\begin{abstract}
Transmitter placement is usually solved by search, from classical optimization to reinforcement learning, which evaluates a propagation model for many candidate deployments of every new map. We instead train networks to place interacting transmitters directly from the city map, so that a new map needs no search beyond ranking a shortlist of candidates. We study adding a transmitter next to an existing one whose radio map is known (conditional placement) and placing two transmitters jointly. For 60{,}000 urban maps, exhaustive search with a learned propagation model provides optimal reference deployments under coverage, signal-to-interference-plus-noise ratio (SINR) and capacity objectives. In conditional placement, predicting each site's objective value reaches 98.6\% of the optimum. Joint placement has too many pairs for such a prediction, but each site has a value: the best objective of any pair containing it. Predicting these values and pairing the highest-ranked sites with partners proposed by the conditional models reaches 97.6\% of the optimum with one propagation model evaluation and 99.1\% with 86 on average; timed grid searches that do better on average take at least eight times as long. Interacting transmitters can thus be placed near-optimally from the city map with few propagation model evaluations.
\end{abstract}

\section{Introduction}
\label{sec:introduction}

Deciding where to place base-station transmitters is an essential step of wireless network planning, and networks are rarely planned one transmitter at a time. Often, a transmitter is added to an existing network, for example to close a coverage gap or to add capacity: the existing transmitters stay where they are, and the new site has to complement them. We call this \emph{conditional} placement. When a new area is covered, several transmitters are placed together, which we call \emph{joint} placement. In both tasks, the objective has to capture the interaction between the transmitters. We therefore use objectives that couple the transmitters through coverage by either transmitter, through the signal-to-interference-plus-noise ratio (SINR), or through capacity. The optimum depends on the objective: a deployment that maximizes coverage need not maximize capacity, so every result has to be normalized by the optimum of the evaluated objective.

A candidate deployment is assessed with a propagation model, and the search for a good deployment requires many such assessments. Most planning methods search every new map: classical base-station planning by integer programming with greedy refinement~\cite{palizban2017automation} or evolutionary search~\cite{isabona2023accurate}, interference-aware greedy selection with ray tracing~\cite{taus2026optimal}, and pattern search, meta-heuristics and reinforcement learning with a learned propagation model inside the loop~\cite{seretis2024fast,bakirtzis2024aiassisted,lee2025autobs,feng2026radiomap,mallik2026emf}. For one of the urban maps considered in this paper, an exhaustive search evaluates the radio map of a transmitter at each of about 17{,}000 candidate sites. This takes about a minute on a GPU with a fast learned propagation model. Such models are much faster than ray tracing, and when trained on measurements they can also be more accurate~\cite{zhang2020plnet,bakirtzis2025differentiate}. A joint search must, in addition, score every pair of these sites, and the number of combinations grows with every further transmitter.

An alternative is to learn the placement itself. Learned placement models avoid the search at inference time: trained on solved instances or on expert designs, they predict a placement directly from the city map, or propose a few candidates that the propagation model then ranks. Few works have taken this route, and they differ in what the network predicts. The indirect formulation predicts a heatmap, such as the radio map of the optimal transmitter, and recovers the sites from its peaks. DA-cGAN~\cite{liu2020dacgan} places several indoor transmitters in this way, by thresholding and clustering a predicted received power map; its targets are designs by human experts, and its placements are evaluated by their deviation from these designs. The direct formulation, introduced by BSCSM-GAN~\cite{he2025bscsm}, predicts a score map, i.e., the objective value of every candidate site. Against exhaustive search reference placements of a single transmitter for 167{,}525 city maps, score maps gave the strongest results, and diffusion-based heatmap models added an inference time search over several sampled candidates~\cite{yapar2026comcom}. The power objective of that study, the received power averaged in dB, does not carry over to several transmitters: its direct two-transmitter extension, the sum of the two dB-averaged powers, is maximized by the two individually best sites and gives no incentive to separate them. In this paper, we learn the placement of interacting transmitters, in the two tasks above. We compare heatmap, score map and diffusion formulations for them, together with value maps, introduced below. Each placement is measured by the objective value it attains, relative to exhaustive search reference deployments for 60{,}000 city maps, and the learned methods are compared with grid searches of similar latency.

Conditional placement keeps the candidate set of a single transmitter. The existing network enters the model as an input, as proposed in DA-cGAN~\cite{liu2020dacgan}, which showed the effect of this input qualitatively. The score map, now the objective value of every candidate site given the existing network, still has one entry per site. The single-transmitter formulations therefore carry over, and we compare heatmap, score map and diffusion models; what changes is that the best site depends on where the existing transmitters are and what they already cover. We study conditional placement with one existing transmitter (Tx), a setting we call Fixed-1Tx: the models receive its radio map, i.e., the power received from it at every receiver, as an input. The approach is not limited to one existing transmitter. For every objective of this paper, the existing transmitters enter only through two values at each receiver, the strongest of their received powers and their sum, so that a model that receives these two maps as inputs could be trained for any number of existing transmitters (Section~\ref{sec:fixed_obj}); with one existing transmitter, both maps equal its radio map.

Joint placement, which we study for two transmitters (Joint-2Tx), changes the problem more. The transmitters are exchangeable: the label is an unordered pair of sites, and a model must not depend on their order. And the number of deployments is quadratic in the number of sites: a map with $L$ feasible sites has $L(L-1)/2$ candidate pairs, about $1.4\times10^{8}$ for typical maps in our dataset. A joint score map would need one entry per pair, so the formulation that was strongest for a single transmitter does not carry over directly~\cite{yapar2026comcom}. This raises the main question of this paper: if a score map over all pairs is out of reach, what should a network predict so that two good sites can be recovered from its output, how close does the result come to the exhaustive optimum, and at what cost? Heatmap formulations, which predict two-dimensional maps whatever the number of transmitters, and the multi-sample inference of diffusion models have been expected to be the natural route~\cite{yapar2026comcom}. We test this expectation with a network that predicts the two individual radio maps of the optimal pair and decodes each by its maximum (\TwinField); networks that predict a single map, from which a clustering step extracts two sites as in DA-cGAN~\cite{liu2020dacgan} (\SumField, \ObjField); and a diffusion model over the two radio maps (\TwinDiff), whose sampled candidate pairs are ranked with the propagation model. Finally, we return to a target with one entry per site, which connects the two settings. The \emph{value map} assigns to each site the best objective value of any pair that contains it, and its maximum is the joint optimum. A network that predicts it (\ValueField) ranks the sites, the conditional score map models propose partners for the highest-ranked ones, and the propagation model ranks the resulting pairs. All methods are evaluated against exhaustive search reference deployments for 60{,}000 city maps.

The network architectures are the same for every objective; the objective enters through the training labels and, where candidates are ranked, through the ranking. A new objective therefore requires new labels, not a new method. We train the models for four joint and seven conditional objectives, from thresholded coverage counts to sums of SINR and of capacity, and a single value network with four outputs, one per joint objective, is at most 0.13 percentage points (pp) behind four separate networks on any objective (Section~\ref{sec:value_results}). In machine-learning terms, the learned methods amortize the exhaustive search~\cite{amos2023tutorial}: it is solved once for each training map, and the trained network returns a placement, or a few candidates to rank, for a new map without repeating the search (Section~\ref{sec:related}). Placement from city maps suits this scheme for two reasons. The instance and the decision share one grid, since every candidate site is a pixel of the city map, so that the placement model can be an image-to-image network. And the objectives are sums over the receivers of functions of the radio maps, which such networks predict well~\cite{levie2021radiounet,feng2025saippnet}.

Two observations on cost frame the results. First, on maps of this size the exhaustive joint search is hardly more expensive than the conditional one. Both are dominated by computing the radio maps of all candidate sites, which takes about a minute; scoring all $1.4\times10^{8}$ pairs adds only 4--18\,s on a GPU (Section~\ref{sec:runtime}). What a learned placement model saves is therefore, as for a single transmitter, the evaluation of the propagation model at every candidate site. A simpler way to save most of these evaluations is to search only a coarse grid of candidate sites: in Joint-2Tx, searching all pairs of one site per $7\times7$ pixels gives 98.8\% of the optimum on average in about 1.6\,s, about 2\% of the exhaustive time. We therefore measure the learned methods against such grids as well. Second, the combinatorial growth takes over beyond two transmitters: an exhaustive search over all triples of sites of one map would already take on the order of a GPU-day by our estimate (Section~\ref{sec:disc_limits}), which is why exact references, and our dataset, stop at two transmitters. A practical alternative for $K$ transmitters is greedy placement: place an initial pair jointly, or a single transmitter as in~\cite{yapar2026comcom}, and then add transmitters one at a time, each at the best site given the transmitters already deployed, found by a conditional search or proposed by a conditional model. In a large area, the planning region would move with each new transmitter to the part of the area that it is to serve; the transmitters placed before then often lie at the edge of the region, a case that our conditional dataset includes (Section~\ref{sec:dataset_generation}). Greedy placement has a price already for two transmitters. On the 6{,}000 test maps, placing the best single site first and then its best partner, both found exhaustively, reaches on average 98.8\%, 98.2\%, 93.0\% and 98.2\% of the joint optimum for the four Joint-2Tx objectives, and only 19\% for sum SINR on the worst map (Section~\ref{sec:value_maps}). The joint and conditional settings are the two building blocks of such a scheme; the scheme itself, with learned models and more than two transmitters, is not evaluated in this paper.

\subsection{Contributions}
\label{sec:contributions}

This paper makes the following contributions:
\begin{enumerate}[nosep]
  \item \emph{Learned placement of interacting transmitters.} We train networks to place transmitters that interact directly from the city map, in a \emph{conditional} setting (Fixed-1Tx: a transmitter is added next to an existing one, whose radio map is an input; seven objectives) and a \emph{joint} setting (Joint-2Tx: two transmitters; four objectives), under coverage, SINR and capacity objectives that couple the transmitters. For training and evaluation, we compute exhaustive search reference deployments for 60{,}000 city maps in both settings. Because the radio map of each site is reused for all pairs that contain it, the joint search, which scores about $1.4\times10^{8}$ pairs per map, costs little more than the conditional one.
  \item \emph{Value maps.} We define the value map, which assigns to every site the best objective value of any pair that contains it, so that joint placement again has a target with one entry per site, and compute it for all 60{,}000 maps. A value network ranks the sites, and the conditional score map models propose partners for the highest-ranked ones (\ValueField). This reaches 97.6\% of the optimum on average with a single propagation model evaluation and 99.1\% with 86 evaluations on average, more than \TwinDiff{} with one hundred candidates in less than a sixtieth of its time; averaged over the objectives, every timed grid search that is better takes at least eight times as long.
  \item \emph{Comparison of formulations.} In conditional placement, the score map, conditioned on the radio map of the existing transmitter, remains the strongest formulation: its argmax reaches 98.6\% of the optimum on average. Since every objective depends on the existing transmitters only through the strongest and the total received power at each receiver, the formulation extends to more existing transmitters with two input maps; we do not train this extension. In joint placement, predicting the two radio maps of the optimal pair and decoding each by its maximum (\TwinField) is the fastest method, at 94\% of the optimum in about 9\,ms. It is ahead of extracting two sites by clustering, as in DA-cGAN, from a predicted combined pathloss map (\SumField) and level with clustering a predicted SINR or capacity map (\ObjField). A diffusion model over the two radio maps, whose sampled pairs are ranked with the propagation model (\TwinDiff), improves with the number of candidates, but a grid search reaches the quality of every tested number of candidates faster.
  \item \emph{Problem structure and cost.} The reference deployments quantify how strongly the objectives conflict: the coverage-optimal pairs stored by the search retain only 58--61\% of the sum SINR optimum. They also show how much objective value a displaced transmitter costs, most for sum SINR, on which every method is furthest from the optimum, and what placing the transmitters one at a time costs relative to joint placement. We measure the latency of every method per map, including all its propagation model evaluations, against exhaustive and grid search: coarse grids, not the exhaustive search, are the baseline that a learned method has to beat, and beyond two transmitters, the combinatorial cost of joint search takes over.
\end{enumerate}

Section~\ref{sec:related} reviews related work. Section~\ref{sec:system_model} defines the system model and objectives, and Section~\ref{sec:dataset_generation} the exhaustive search. Section~\ref{sec:properties} analyzes the reference deployments. Section~\ref{sec:methods} describes the placement methods and Section~\ref{sec:setup} the experimental setup. Section~\ref{sec:results} presents the results, Section~\ref{sec:discussion} discusses them, and Section~\ref{sec:conclusion} concludes the paper.

\section{Related Work}
\label{sec:related}

\paragraph{Radio map prediction and learned propagation models.}
A radio map assigns a propagation quantity, such as the pathloss of a transmitter, to every location of an area. Its estimation from measurements, from a description of the environment, or from both is reviewed in~\cite{romero2022rme,zeng2024ckm,feng2025survey,wang2026tutorial}. Deep networks that predict the pathloss radio map of a transmitter from a city map include RadioUNet~\cite{levie2021radiounet}, trained on the simulated RadioMapSeer dataset~\cite{yapar2022dataset}, PMNet~\cite{lee2023pmnet,lee2024scalable}, DC-Net~\cite{chen2024dcnet} and the diffusion model RadioDiff~\cite{wang2025radiodiff}, and challenges have compared such networks for outdoor~\cite{yapar2023challenge,yapar2024overview} and indoor~\cite{bakirtzis2025indoorchallenge} pathloss prediction and for prediction aided by sparse measurements~\cite{yapar2025mlsp}. They compute in milliseconds what ray tracing computes in seconds to minutes~\cite{yapar2026comcom}, which serves applications that need many radio maps~\cite{bakirtzis2025empowering}, such as localization~\cite{yapar2023localization} and network planning~\cite{bakirtzis2024aiassisted}. Compared with measurements, their accuracy is competitive with that of ray tracing. PLNet, trained on simulated and measured data, reported lower errors against field measurements than an empirical model and a commercial ray tracer~\cite{zhang2020plnet}. On operator data from 13 cities, deep models matched a differentiable ray tracer when both were fitted to the same synthetic data, and were more accurate when trained on measurements~\cite{bakirtzis2025differentiate}. The agreement of ray tracing with measurements also depends strongly on the antenna information~\cite{manukyan2025limitations}. We therefore treat a learned model, not a ray tracer, as the propagation model of the planning problem. We use SAIPP-Net~\cite{feng2025saippnet}, the method that ranked first in the most recent of these challenges~\cite{yapar2025mlsp}, trained on ray-traced data (Section~\ref{sec:propagation}), because measurement data at the required scale were not available to us (Section~\ref{sec:disc_limits}).

\paragraph{Transmitter placement with propagation models.}
Classical base-station planning searches over candidate sites, scoring each candidate with an empirical or ray tracing propagation model, for example by integer programming with greedy refinement~\cite{palizban2017automation} or multi-objective evolutionary search~\cite{isabona2023accurate}. Interference-aware submodular greedy selection with ray tracing has recently been proposed for sparse multi-transmitter placement in realistic urban scenes~\cite{taus2026optimal}. Learned propagation models reduce the cost of each evaluation inside such loops, for instance in pattern search~\cite{seretis2024fast}, meta-heuristic optimizers~\cite{bakirtzis2024aiassisted} and reinforcement learning for sequential or joint multi-site deployment~\cite{lee2025autobs,feng2026radiomap,mallik2026emf}. These methods use the propagation model inside an iterative search at inference time. The methods studied here instead predict placements directly from the city map, optionally ranking a small number of candidates with the propagation model.

\paragraph{Learning to optimize from images.}
Learning a map from the parameters of an optimization problem to its solution, so that a new instance is solved by evaluating a model instead of running an optimization algorithm, is known as amortized optimization or learning to optimize~\cite{amos2023tutorial}; methods of this kind for combinatorial problems are reviewed in~\cite{bengio2021machine}. In wireless communications, deep networks have been trained to imitate an iterative power-allocation algorithm at a fraction of its run time~\cite{sun2018learning} and to schedule links from the locations of the transmitters and receivers alone, by spatial convolutions~\cite{cui2019spatial}. When both the instance and the decision are images, the model can be an image-to-image network. In structural topology optimization, a network predicts a near-optimal material layout from the boundary conditions and the optimization settings, without iterating the optimizer~\cite{yu2019deep}; TopologyGAN supplies physical fields computed on the initial design domain as input channels~\cite{nie2021topologygan}, and TopoDiff guides a diffusion model with learned surrogate models~\cite{maze2023diffusion}. In robotic grasping, GG-CNN predicts the quality and pose of a grasp at every pixel of a depth image~\cite{morrison2018closing}, and in object detection, CenterNet locates objects at the peaks of predicted heatmaps~\cite{zhou2019objects}. Learned transmitter placement from city maps belongs to this class. Score and value maps rate every candidate site as GG-CNN rates every pixel, and heatmap targets peak at the optimal sites. The radio map of an existing transmitter enters the conditional models as an input channel, as the physical fields do in TopologyGAN, and \TwinDiff{} ranks its samples with the propagation model, where TopoDiff guides the sampling with surrogates.

\paragraph{Learned placement from maps.}
DA-cGAN~\cite{liu2020dacgan} translates an indoor floor plan into a heatmap of the received power (RSRP) of the indoor transmitters, called radio dots, and recovers their positions from it by thresholding and HDBSCAN clustering. It also proposed conditioning the placement on transmitters that are already present: the measured received power map of the surrounding co-channel macro cells enters the generator through a separate encoder branch. This is the idea behind our Fixed-1Tx models, which receive the radio map of the deployed transmitter as an input channel. In~\cite{liu2020dacgan}, the effect of this input is shown qualitatively on a single floor plan and the input is described as still under development, because only 15\% of the floor plans were affected by macro-cell interference; the quantitative results are reported without it. The targets there are designs by human experts, and placements are evaluated by their deviation from these designs. With exhaustive search references, we evaluate conditional placement by the objective value it attains. Score maps that predict the objective value of every candidate site were introduced for received power optimization by BSCSM-GAN~\cite{he2025bscsm}, and~\cite{yapar2026comcom} compared heatmap and score map formulations with dual coverage and power labels. With two transmitters, a heatmap formulation must recover two positions from predicted maps.

\paragraph{Source localization via intermediate radio maps.}
Multi-source localization from sparse received-signal-strength measurements is often solved in two stages: the measurements, together with the building layout, are first translated into an intermediate radio map, and the source positions are then extracted from this map, for example by thresholding and connected-component analysis followed by coordinate regression~\cite{zhang2026multiple}, by a detection network~\cite{zhen2025radiation}, or by other localization heads applied to super-resolved maps~\cite{zhang2026arbitrary}. The second stage addresses the same subproblem as the decoders of our map-based methods, which recover two sites from predicted maps by argmax or by thresholding and clustering. Here, however, the input is the city map alone, and the positions to be recovered are optimal transmitter sites rather than physical emitters.

\paragraph{Diffusion models for wireless optimization.}
Diffusion models~\cite{ho2020ddpm,song2021ddim} have been used to generate solutions of network optimization problems, for example offloading decisions~\cite{liang2025gdsg}, general network optimization~\cite{liang2025diffsg} and RIS deployments~\cite{wang2025ris}; reward-guided diffusion has been proposed for indoor multi-access-point deployment, generating coordinates directly~\cite{yuan2026planning}. Our diffusion models instead generate the two individual radio maps of an optimal pair, conditioned on the city map. Ranking the decoded candidates with the propagation model makes the number of samples an explicit quality--latency control.

\section{System Model and Objectives}
\label{sec:system_model}

This section defines the geometry, the propagation model, the objectives of the two settings and the normalized performance measure used throughout. The joint and Fixed-1Tx settings share geometry and propagation model but differ in their objective sets.

\subsection{Geometry and Candidate Sites}
\label{sec:geometry}

Each instance is a $256\times256$ binary city map with a resolution of 1\,m per pixel, the format of the RadioMapSeer maps~\cite{yapar2022dataset} on which the propagation model was trained (Section~\ref{sec:propagation}). The maps themselves are a subset of those of~\cite{yapar2026comcom} (Section~\ref{sec:dataset_generation}). As in~\cite{yapar2026comcom}, transmitters and evaluated receivers are restricted to the central $150\times150$ region (array indices $[53{:}203]$ in each dimension), and all coordinates $(y,x)$ refer to this crop. Let $\Omega$ denote the outdoor pixels of the crop, i.e., the pixels whose normalized city map value is below 0.5. The set $\Omega$ serves both as the set of candidate transmitter sites and as the set of receivers over which the objectives are evaluated. On the test maps, $L=|\Omega|$ is 16{,}781 on average.

\subsection{Propagation Model}
\label{sec:propagation}

As in~\cite{yapar2026comcom}, all radio maps are predicted by SAIPP-Net~\cite{feng2025saippnet}, a learned propagation model trained on the IRT4 subset of RadioMapSeer~\cite{yapar2022dataset}, which was generated by ray tracing with up to four ray--environment interactions. Given the full $256\times256$ city map and a one-hot transmitter map, SAIPP-Net predicts a normalized pathloss radio map, as in RadioMapSeer~\cite{yapar2022dataset} and~\cite{yapar2026comcom}: the encoded value is the negative of the pathloss in dB, so that it increases with the received power. In the IRT4 encoding, the gray level spans the 100\,dB from a pathloss of 147\,dB (gray level 0) to one of 47\,dB (gray level 1); during training, values below a truncation level $\tau$ are set to zero and the remaining range is rescaled to $[0,1]$. We use $\tau=0.2$, whereas~\cite{yapar2026comcom} used $\tau=0.4$, so that the radio map $f_i(r)\in[0,1]$ of transmitter~$i$ at receiver~$r$ covers the 80\,dB from a pathloss of 127\,dB ($f_i=0$) to one of 47\,dB ($f_i=1$). With a transmit power of $P_{\mathrm{tx}}=23$\,dBm for each transmitter, the received power is
\begin{equation}
  P_i(r)=10^{(80\,f_i(r)-104)/10}\;\text{mW},
  \label{eq:prx}
\end{equation}
which ranges from $-104$\,dBm at $f_i=0$ to $-24$\,dBm at $f_i=1$. Radio maps are clipped to $[0,1]$ before this conversion. The receiver noise power is $N_0=-84$\,dBm, corresponding to thermal noise in 10\,MHz with a 20\,dB noise figure, as in~\cite{yapar2026comcom}.

The lower truncation level is chosen for the interference terms. With $\tau=0.4$, the truncation floor of~\cite{yapar2026comcom} coincided with $N_0$, so that an interferer weaker than the noise would be represented at the noise level and could lower the computed SINR by up to 3\,dB. With $\tau=0.2$ the floor lies 20\,dB below $N_0$, and the corresponding error is at most 0.04\,dB. Appendix~\ref{app:numerics} bounds the effects of the truncation floor, of clipping and of 8-bit storage on every objective.

No network is trained through SAIPP-Net: its parameters are fixed, and no training loss is back-propagated through it. It is used to generate the reference deployments and the stored training targets (Section~\ref{sec:dataset_generation}), to compute the input radio maps of the existing transmitter in Fixed-1Tx and of the anchors of \ValueField{} (Section~\ref{sec:value_method}), to score validation predictions for checkpoint selection, to rank candidates when a method proposes several, and to score all placements at test time. All optimality statements in this paper are relative to this propagation model.

A learned propagation model makes exhaustive references feasible at this scale. They require the radio map of every candidate site of every map, about $10^{9}$ radio maps for the 60{,}000 city maps. The IRT4 ray tracer that generated the training data of SAIPP-Net takes on the order of 30--60\,s per radio map~\cite{yapar2026comcom}, i.e., 6--12 days for the radio maps of one city map and one to two thousand years of sequential computation for all maps, whereas SAIPP-Net computes the radio maps of one city map in about a minute (Section~\ref{sec:runtime}). Exhaustive references from measurements are impractical at this scale, since they would require a transmitter at every candidate site of every map. A propagation model trained on measurements, which can be more accurate than ray tracing~\cite{zhang2020plnet,bakirtzis2025differentiate}, could replace SAIPP-Net without changes to the pipeline.

\subsection{Joint-2Tx Objectives}
\label{sec:joint_obj}

Let the two transmitters, Tx1 and Tx2, have the radio maps $f_1$ and $f_2$ and the received powers $P_1$ and $P_2$~\eqref{eq:prx}. Each receiver is served by the transmitter that gives it the higher SINR, and the other transmitter acts as interference. The resulting best-server SINR is
\begin{equation}
  \gamma(r) = \max\!\left\{\frac{P_1(r)}{P_2(r)+N_0},\;\frac{P_2(r)}{P_1(r)+N_0}\right\}.
  \label{eq:sinr}
\end{equation}
The four joint objectives are
\begin{align}
  J_{\text{\SNRCov}} &= \sum_{r\in\Omega} \mathbf{1}\{f_1(r)>0.2 \lor f_2(r)>0.2\},  \label{eq:cc} \\
  J_{\text{\SINRCov}} &= \sum_{r\in\Omega} \mathbf{1}\{\gamma(r)\ge 1\},               \label{eq:sc} \\
  J_{\text{\SINRSum}} &= \sum_{r\in\Omega} \gamma(r),                                    \label{eq:ss} \\
  J_{\text{\SINRCap}} &= \sum_{r\in\Omega} \log_2\bigl(1+\gamma(r)\bigr).                 \label{eq:cs}
\end{align}
SNR coverage (\SNRCov) counts the receivers covered by at least one transmitter, i.e., the union of the two individual coverage regions, and ignores interference, as for transmitters on orthogonal channels. A receiver is covered by transmitter~$i$ if $f_i(r)>0.2$, i.e., if $P_i(r)>-88$\,dBm. This coverage threshold lies 4\,dB below the noise power, so that a receiver counts as covered if its SNR exceeds $-4$\,dB. Such SNRs are within the operating range of cellular links: the throughput model of 3GPP for LTE system studies, for instance, assigns a positive throughput down to an SINR of $-10$\,dB, for QPSK at code rate 1/8~\cite{3gpp36942}. The noise power is $N_0=-84$\,dBm in both settings and for all objectives; the Fixed-1Tx setting uses the \SNRCov{} threshold of~\cite{yapar2026comcom}, $-84$\,dBm, i.e., an SNR of 0\,dB (Section~\ref{sec:fixed_obj}).

The other three objectives assume co-channel operation. Each is a sum $\sum_{r\in\Omega} g(\gamma(r))$ over the receivers of a function~$g$ of the same best-server SINR~\eqref{eq:sinr}; they differ only in~$g$, i.e., in how much a receiver contributes at a given SINR. SINR coverage (\SINRCov) counts the receivers whose SINR reaches a threshold~$\Gamma$, here $\Gamma=0$\,dB ($\gamma(r)\ge1$ in~\eqref{eq:sc}): $g$ is a step, so that each of them contributes one, however high its SINR. Sum SINR (\SINRSum) adds the linear SINR, $g(\gamma)=\gamma$, so that a receiver contributes in proportion to its SINR. SINR capacity (\SINRCap) adds the best-server spectral efficiency, $g(\gamma)=\log_2(1+\gamma)$, which grows only logarithmically with the SINR: a higher SINR adds less and less, so that \SINRCap{} rewards serving many receivers well rather than a few very well.

In \SINRSum, by contrast, a few receivers dominate. Next to a transmitter, $\gamma$ reaches about 60\,dB, i.e., $10^6$, when interference is negligible (the limit set by clipping the radio maps at one), so that such a receiver counts as much as $10^4$ receivers at 20\,dB. On 50 validation maps, the receivers in the $5\times5$-pixel squares centered on the two sites of the \SINRSum{}-optimal pair, at most 50 of about 17{,}000, contribute 56--66\% of the optimum; for the \SINRCap{} optimum, the corresponding share is about 1\%. \SINRSum{} therefore depends mainly on the radio map within a few meters of the transmitters, which changes from one site to the next, for example next to buildings. As a consequence, its value maps vary more from site to site than those of the other objectives (Section~\ref{sec:value_maps}), and it is the objective most sensitive to displaced transmitters (Section~\ref{sec:sensitivity}). Figure~\ref{fig:example_map} shows the optimal pairs of the four objectives on one test map, each with the quantity that its objective sums over the receivers, and Section~\ref{sec:gt_cross} shows how these differences translate into conflicts between the optimal deployments.

\subsection{Fixed-1Tx Objectives}
\label{sec:fixed_obj}

In Fixed-1Tx, the city map, the location of an existing transmitter (Tx1) and its radio map $f_1$ are given, and only the second transmitter (Tx2) is placed. This models incremental roll-out and is the conditional building block of the greedy scheme outlined in Section~\ref{sec:introduction}. Seven objectives are used. \SNRCov{} uses the coverage threshold of~\cite{yapar2026comcom}: a receiver is covered if its received power exceeds the noise power $N_0=-84$\,dBm, i.e., if its SNR exceeds 0\,dB. SINR coverage is evaluated at three thresholds, $\Gamma=0$, 5 and 10\,dB, denoted \SINRCovG{0}, \SINRCovG{5} and \SINRCovG{10}; \SINRCovG{0} is the joint \SINRCov. \SINRSum{} and \SINRCap{} are defined as in Section~\ref{sec:joint_obj}. The seventh objective is the SNR capacity
\begin{equation}
  J_{\text{\SNRCap}} = \sum_{r\in\Omega}
    \log_2\!\Bigl(1 + \frac{P_1(r) + P_2(r)}{N_0}\Bigr),
  \label{eq:capc}
\end{equation}
which treats both received signals as useful power, as if the two transmitters jointly served every receiver (e.g., by cooperative joint transmission); it is the interference-free counterpart of \SINRCap. The joint setting uses one objective of each family. In the conditional setting, where an additional objective requires scoring only the $L$ candidate sites rather than all pairs, two stricter SINR thresholds and \SNRCap{} are added to show how the trade-offs depend on the threshold and on the interference model. A separate model is trained for each of the seven objectives.

\paragraph{More existing transmitters.}
Our conditional models receive the radio map of one existing transmitter. With $K$ existing transmitters, every objective of this paper depends on the existing network only through two receiver-wise quantities: the strongest received power $P_{\max}(r)$ and the total received power $T(r)$ of the existing transmitters. The best-server SINR of a receiver is that of its strongest transmitter, so that after a new transmitter with received power $P_a(r)$ is added, it is $P_a/(T+N_0)$ if $P_a\ge P_{\max}$ and $P_{\max}/(T-P_{\max}+P_a+N_0)$ otherwise. SNR coverage needs only $P_{\max}$ and $P_a$, and SNR capacity only $T$ and $P_a$. With one existing transmitter, $P_{\max}=T=P_1$, which our Fixed-1Tx models receive as their input radio map. A conditional model with the two input maps $P_{\max}$ and $T$ therefore covers any number of existing transmitters without a change of architecture, and so does the exhaustive search that labels its training data, whose cost hardly grows with $K$. A single power map, such as the macro-cell RSRP map of DA-cGAN~\cite{liu2020dacgan}, cannot represent both. Such a model has to be trained with several existing transmitters, and its accuracy is not shown here. In particular, our conditional models were trained with one existing transmitter at a random site, whereas in a greedy chain the existing transmitters are the sites chosen in the earlier steps, and from the third step on there are several.

\subsection{Performance Measure}
\label{sec:pctgt}

For map~$c$ and objective~$m$, let $p^{\text{ref}}_{c,m}$ denote the reference deployment for objective~$m$ (Section~\ref{sec:dataset_generation}) and $\hat p_c$ the deployment returned by a method. As in~\cite{yapar2026comcom}, we report the per-map normalized objective
\begin{equation}
  r_{c,m} = 100\,\frac{J_m(\hat{p}_c)}{J_m(p^{\text{ref}}_{c,m})}
  \label{eq:pctgt}
\end{equation}
as its mean $\pctgt_m=\frac{1}{C}\sum_{c=1}^{C} r_{c,m}$ over the $C$ evaluated maps, together with its sample standard deviation; $\pctgt$ stands for the percentage of the reference (``ground-truth'') value. Every map has equal weight, and the standard deviation describes how placement quality varies across maps; it does not capture variation across training runs, since each configuration is trained once.

The denominator always belongs to the \emph{evaluated} objective. A deployment evaluated on objective $m$ is thus divided by the optimum of $m$, whatever objective it was optimized for. The cross-metric tables of Section~\ref{sec:gt_cross} evaluate the reference deployment of each objective (row) on every objective (column): the entry in row \SNRCov{} and column \SINRSum, for instance, is the \SINRSum{} value of the \SNRCov{}-optimal pair in percent of the \SINRSum{} optimum. The diagonal entries are therefore 100\%.

\section{Dataset Generation by Exhaustive Search}
\label{sec:dataset_generation}

All models are trained and evaluated against reference deployments obtained by exhaustive enumeration. For each map and each objective, the search evaluates every feasible Tx2 site (Fixed-1Tx) or every feasible site pair (Joint-2Tx) with SAIPP-Net radio maps and records the deployment that maximizes the objective. This section describes the city maps, the search procedure and the stored training targets.

\subsection{City Maps and Feasible Deployments}

The dataset contains 60{,}000 city maps, a subset of the 167{,}525 city maps of~\cite{yapar2026comcom}, split at random with a fixed seed into 48{,}000 training, 6{,}000 validation and 6{,}000 test maps. Following~\cite{yapar2026comcom}, each map is paired with objective-specific optimal locations and their radio maps. The full $256\times256$ map supplies the propagation context, while candidate sites and receivers are the outdoor pixels $\Omega$ of the central region (Section~\ref{sec:geometry}).

Joint-2Tx considers every unordered pair of distinct sites of $\Omega$, i.e., $L(L-1)/2$ deployments. In Fixed-1Tx, Tx1 is given and all $L$ sites are considered for Tx2, including the Tx1 site. For dataset construction, one Tx1 site is drawn per map and used for all seven objectives of the map. We divide the central region into its inner $140\times140$ pixels and the five-pixel-wide frame around them. On 25{,}000 of the 60{,}000 maps, Tx1 is drawn uniformly from the outdoor pixels of the inner part, and on the other 35{,}000 uniformly from those of the frame. An interior Tx1 models an existing site inside the planning area. A Tx1 in the frame models a site at the edge of the area, for example one serving a neighboring area, so that Tx2 has to serve most of the region. The maps are assigned to the training, validation and test sets at random, so each set contains both kinds; the test set has 2{,}543 maps with an interior Tx1 and 3{,}457 with a Tx1 in the frame. More than one existing transmitter is not covered by the dataset (Section~\ref{sec:fixed_obj}). Table~\ref{tab:generation_configuration} summarizes the two settings.

\begin{table}[htbp]\centering
\caption{Exhaustive search settings for dataset generation. Both settings use
$P_{\mathrm{tx}}=23$\,dBm per transmitter, the noise power $N_0=-84$\,dBm for all
objectives and the same outdoor receiver set. Objectives are defined in
Sections~\ref{sec:joint_obj} and~\ref{sec:fixed_obj}.}
\label{tab:generation_configuration}
\small\setlength{\tabcolsep}{7pt}
\begin{tabular}{@{}lll@{}}
\toprule
Property & Fixed-1Tx & Joint-2Tx \\
\midrule
Optimized locations & Tx2, given Tx1 & Tx1 and Tx2 jointly \\
Feasible deployments & $L$ & $L(L-1)/2$ \\
Coincident transmitters & Permitted & Excluded \\
\SNRCov{} threshold & $-84$\,dBm (SNR 0\,dB) & $-88$\,dBm (SNR $-4$\,dB) \\
SINR coverage thresholds & $0$, $5$, $10$\,dB & $0$\,dB \\
Objectives & 7 (Section~\ref{sec:fixed_obj}) & 4 (Section~\ref{sec:joint_obj}) \\
\bottomrule
\end{tabular}
\end{table}

\subsection{Radio Maps and Exhaustive Objective Evaluation}
\label{sec:exhaustive_implementation}

\paragraph{Batched propagation and reuse of radio maps.}
SAIPP-Net receives the full city map and a one-hot transmitter-location
map. Inference uses batches of up to 64 transmitter sites from the same map, so Joint-2Tx obtains all $L$ radio maps in $\lceil L/64\rceil$ batched forward calls. For Fixed-1Tx dataset construction, the Tx1 radio map is computed in one additional single-site call. In the conditional placement task this radio map is supplied, so the timed exhaustive search evaluates only the $L$ Tx2 radio maps. Each radio map is clipped to $[0,1]$ before the conversion~\eqref{eq:prx}.
The radio map of a site is reused in every deployment that contains the site: interference and the two-transmitter objectives are computed from the two individual radio maps, without a SAIPP-Net call per pair. The same radio maps also serve all objectives during dataset construction.

For each objective $m$, the reference deployment is the maximizer over the
complete feasible set:
\begin{align}
 t^{\star}_{2,m} &\in \arg\max_{t_2\in\Omega} J_m(t_1,t_2)
       &&\text{(Fixed-1Tx)}, \\
 (t^{\star}_{1,m},t^{\star}_{2,m}) &\in
       \arg\max_{t_1,t_2\in\Omega,\;t_1<t_2} J_m(t_1,t_2)
       &&\text{(Joint-2Tx)},
\end{align}
where $t_1<t_2$ orders the site indices so that each unordered pair appears once. Optimality is relative to this discrete candidate set and to the SAIPP-Net propagation model.

\paragraph{Scoring.}
The implementation extracts the values of every candidate radio map at the $L$ receivers on the GPU and scores the deployments from these values block by block, without pruning any site or pair. Joint \SNRCov{} illustrates the idea. Define $B_{ir}=\mathbf 1\{f_i(r)>0.2\}$ and $c_i=\sum_r B_{ir}$. The union coverage of sites $i$ and $j$ is
\[
 J_{\text{\SNRCov}}(i,j)=c_i+c_j-(BB^{\mathsf T})_{ij},
\]
so that GPU matrix multiplication evaluates many pair scores at once. For the SINR-based objectives, compiled GPU kernels compute the best-server SINR of a block of pairs and reduce it over the receivers in the same operation. Since every deployment is scored over the $L$ receivers, the scoring work grows as $L^2$ in Fixed-1Tx and as $L^3$ in Joint-2Tx. Batching, data reuse and kernel fusion improve execution efficiency but do not change this difference between the search spaces.

\paragraph{Cost.}
On maps with a typical number of candidate sites, the complete search takes about a minute per objective in both settings (Section~\ref{sec:runtime}): computing the candidate radio maps takes 61--66\,s, and scoring all pairs adds 4--18\,s in Joint-2Tx. In~\cite{yapar2026comcom}, we had estimated two-transmitter labeling at about 25 times the cost of single-transmitter labeling under the pipeline used there. With the radio maps reused across pairs and the pair scoring fused on the GPU, the joint search takes 66--78\,s per objective, compared with 54--72\,s for the single-transmitter search of~\cite{yapar2026comcom}.

\subsection{Stored Training Targets}
\label{sec:stored_targets}

For each map and objective, the dataset records the selected coordinates,
their objective values and transmitter-location masks, together with the
individual radio maps of the selected sites. Individual radio maps are stored as 8-bit images for training. The combined pathloss image, the target of \SumField{} (Section~\ref{sec:field_predictors}), adds the two received powers linearly and maps the sum back to the logarithmic scale of the radio maps,
\begin{equation}
  f_{\mathrm{comb}}(r)=\frac{10\log_{10}\bigl(P_1(r)+P_2(r)\bigr)+104}{80},
  \label{eq:comb}
\end{equation}
with powers in mW, and is stored as an 8-bit image after division by $g_{\max}=1+10\log_{10}(2)/80\approx1.038$, the largest value attainable when both radio maps equal one. Depending on the objective, the generator also stores this combined image (\SNRCov{}) or the SINR map $\gamma(r)$ or capacity map $\log_2(1+\gamma(r))$ of the selected pair (\SINRCov{}, \SINRSum{}, \SINRCap{}); for \SINRCov{}, \SINRSum{} and \SINRCap{}, the combined image is derived from the stored 8-bit individual radio maps with the same encoding. The SINR map is stored in dB and the capacity map in bit/s/Hz, each as an 8-bit image with a linear map from $[-20.0,\,60.0]$\,dB and from $[0,\,19.9]$\,bit/s/Hz, respectively, and with building pixels set to zero. The SINR range is that of the radio maps: a radio map from 0 to 1 spans the 80\,dB from $-104$ to $-24$\,dBm, i.e., $-20$ to 60\,dB above the noise power of $-84$\,dBm. Where the weaker transmitter is received far below the noise, the SINR in dB is therefore the SNR of the stronger one, and the 8-bit SINR image matches its radio map to within a few levels; the combined image exceeds the stronger radio map by at most $10\log_{10}2\approx3$\,dB, where both are equal. The two images thus differ mainly near the boundary between the two cells, where both transmitters are received at similar powers and the SINR dips while the combined image rises: on the example map of Figure~\ref{fig:example_map}, the \SINRSum{} images differ by 4.1 of 255 levels on average, and 96\% of the pixels where they differ by more than 8 levels (7.3\% of the outdoor pixels) lie where the two radio maps are within 5\,dB of each other. Fixed-1Tx
also stores the Tx1 radio map and a dense Tx2 score map, i.e., the objective value of every Tx2 site, as a 16-bit image with per-map
scaling metadata. The search itself uses the floating-point
predictions and scores, before image encoding. Writing the dataset to disk is not part of the timed search in Section~\ref{sec:runtime}.

\textbf{Reproducibility.} The two-transmitter dataset is released on IEEE DataPort~\cite{yapar2026dataport}, and the code is made publicly available at \texttt{https://github.com/CagkanYapar/Deployment2Tx}.

\subsection{Value Maps}
\label{sec:value_maps}

The reference deployment states which pair is optimal. The value map states, for every site, how good the best pair that contains it is:
\begin{equation}
  V_m(t)=\max_{t'\in\Omega,\;t'\neq t} J_m(t,t'),\qquad t\in\Omega,
  \label{eq:value_map}
\end{equation}
with a maximizing partner $P_m(t)$. The maximum of $V_m$ over the sites is the joint optimum $J^\star_m$. It is attained at both sites of every optimal pair, and $(t^\star,P_m(t^\star))$ is an optimal pair for every maximizer $t^\star$ of $V_m$. The value map is thus a score map with one entry per site for joint placement (Section~\ref{sec:value_method}). Its two highest sites, however, need not form a good pair, because they can belong to different optimal pairs. On the 6{,}000 validation maps, the \SNRCov{} optimum is attained by more than one pair on 3{,}251 maps and the \SINRCov{} optimum on 1{,}878, whereas the \SINRSum{} optimum is unique on all of them and the \SINRCap{} optimum on all but three. Pairing the two highest sites of the exact value map, with ties broken in row-major order, reaches 91.1\% and 85.0\% of the optimum on average for the two coverage objectives, but at least 99.98\% for \SINRSum{} and \SINRCap. On a predicted value map, the two highest sites do not form a good pair for any objective. The prediction is a smooth hill around each optimal site, and the second-highest site lies on the same hill as the highest: on 2{,}811--4{,}096 of the 6{,}000 test maps, depending on the objective, the two are adjacent pixels. Pairing them reaches 2.6--68\% of the optimum on average, and 21--74\% if the second site must lie more than five pixels from the first, whereas \ValueField{} with one anchor and one partner reaches 95.5--99.0\% (Section~\ref{sec:value_results}). \ValueField{} therefore obtains the partner of each highest-ranked site from a conditional model.

We computed the value maps of the four Joint-2Tx objectives for all 60{,}000 maps with the exhaustive search of Section~\ref{sec:exhaustive_implementation}. While the search scores the $L(L-1)/2$ pairs of a map, it keeps for every site the best score of a pair that contains it, together with the partner in that pair. The value maps thus come from the same pass over all pairs as the optimum; the pair scores themselves, about $1.4\times10^8$ per map and objective, are not stored. For each map and objective, we also store $J^\star_m$ with an optimal pair, the single-transmitter objective $S_1(t)$ of every site, i.e., the objective of a transmitter at $t$ alone, which is the score map of~\cite{yapar2026comcom} for this objective, and one complete conditional row $J_m(a,\cdot)$, the objective of every partner of one anchor site $a$. The rows train the \SNRCov{} partner model and test the Fixed-1Tx partner models of \ValueField{} (Section~\ref{sec:value_method}). Since the Fixed-1Tx models were trained with uniformly drawn Tx1 sites, whereas \ValueField{} uses them at near-optimal anchors, the anchor of a row is drawn with probability $\frac12$ uniformly among the near-optimal sites, those with $V_m(a)\ge0.98\,J^\star_m$, and otherwise uniformly among all sites. The computation took about 2{,}600 GPU-hours, about 2.6 minutes per map for the four objectives together.

\begin{figure}[htbp]
\centering
\includegraphics[width=\textwidth]{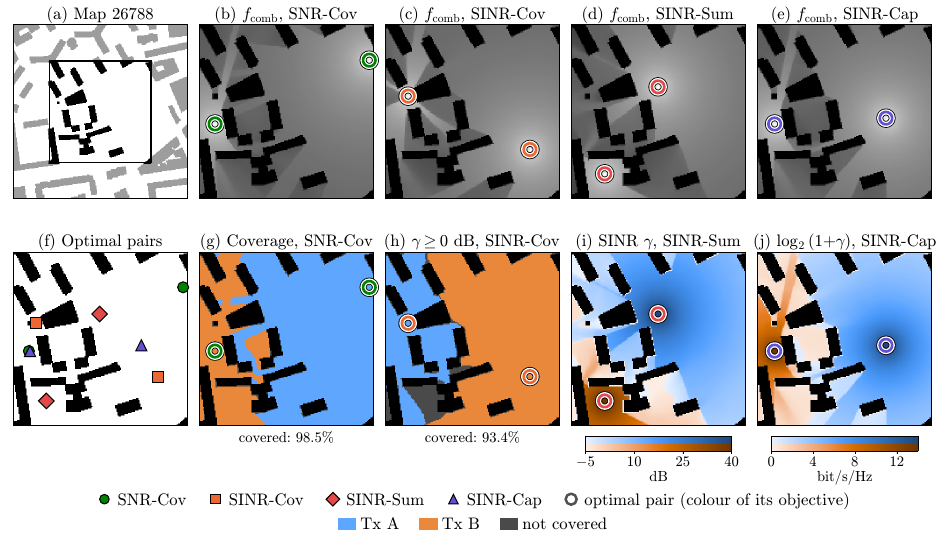}
\caption{Example test map 26788 and its reference deployments. (a) City map; the candidate sites are the 18{,}422 outdoor pixels of the central $150\times150$ region (not dimmed). (f) Optimal pairs of the four Joint-2Tx objectives. (b)--(e) Combined pathloss image~\eqref{eq:comb} of each optimal pair, the target of \SumField{}, from 0 (dark gray) to 1 (white). (g)--(j) The quantity that each objective sums over the receivers, for its optimal pair. The two transmitters of a pair are denoted A and B, and each receiver is coloured by the stronger of the two, which is also its best server. (g) \SNRCov{}: receivers covered by at least one transmitter ($f>0.2$); 98.5\% of the outdoor receivers are covered. (h) \SINRCov{}: receivers with $\gamma\ge0$\,dB (93.4\%). The \ObjField{} target of \SINRCov{} is the SINR map of this pair, which (h) thresholds at 0\,dB. (i) SINR $\gamma$ of the \SINRSum{}-optimal pair, the \ObjField{} target of \SINRSum{}, shaded from $-5$\,dB (pale) to 40\,dB (dark); the cell boundary is the pale seam between the two colours. (j) Capacity $\log_2(1+\gamma)$ of the \SINRCap{}-optimal pair, the \ObjField{} target of \SINRCap{}, shaded from 0 to 14\,bit/s/Hz; its mean over the receivers is 4.77\,bit/s/Hz. Dark gray: outdoor receivers that are not covered; black: buildings. Rings mark the optimal pair of the objective of each panel, in the colour of (f).}
\label{fig:example_map}
\end{figure}

\begin{figure}[htbp]
\centering
\includegraphics[width=\textwidth]{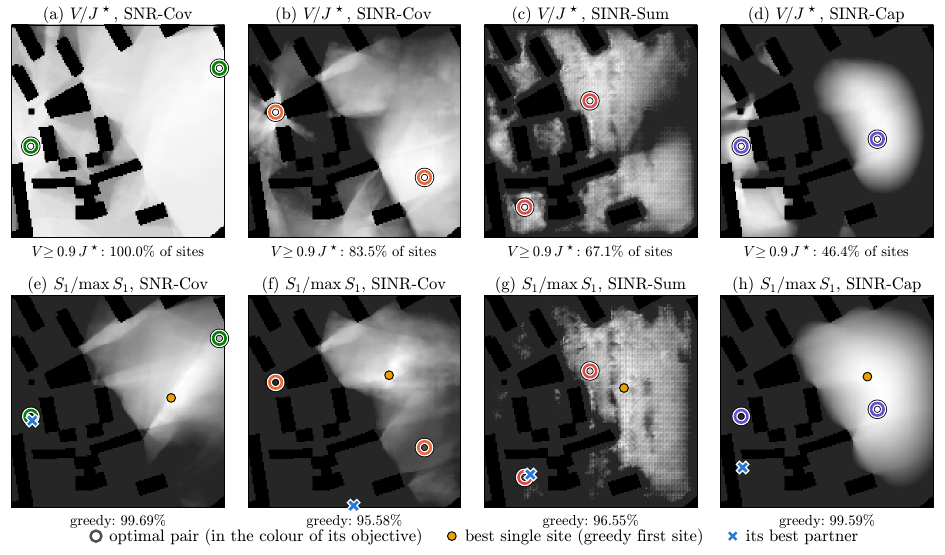}
\caption{Value maps and single-transmitter objectives of map 26788. (a)--(d) Value maps $V_m/J^\star_m$~\eqref{eq:value_map} of the four objectives, displayed from 0.9 (black) to 1 (white); below each map, the share of sites with $V_m\geq0.9\,J^\star_m$. Both sites of the optimal pair attain the maximum. (e)--(h) Single-transmitter objective $S_1$ of every site, the score map of~\cite{yapar2026comcom} for each objective, divided by its maximum and displayed from its median to 1. The dark sites of \SINRSum{} in (c) and (g) are explained in Section~\ref{sec:value_maps}. Greedy placement takes the best single site (yellow) and its best partner (blue cross); below each map, the objective value of this pair in percent of $J^\star_m$. Rings mark the optimal pair, in the colour of Figure~\ref{fig:example_map}(f).}
\label{fig:example_valuemaps}
\end{figure}

Figure~\ref{fig:example_map} shows the reference deployments of one test map, and Figure~\ref{fig:example_valuemaps} its value maps and single-transmitter objectives; the same map is the example in Figures~\ref{fig:example_valuefield}, \ref{fig:example_fixed}, \ref{fig:example_single} and~\ref{fig:example_ranking}. The single-transmitter objective also defines greedy placement of two transmitters: the best single site, the maximizer of $S_1$, followed by its best partner, $P_m$ of that site. Both steps are exact, but the best single site need not belong to an optimal pair (Figure~\ref{fig:example_valuemaps}(e)--(h)); on the 6{,}000 test maps, greedy placement stays 1.2--7.0\% below the joint optimum on average, depending on the objective. It is the two-transmitter case of the greedy scheme of Section~\ref{sec:introduction}, with both steps solved exactly.

The \SINRSum{} maps of Figure~\ref{fig:example_valuemaps}(c) and~(g) are speckled with dark sites, worth less than their neighbors. This follows from the linear SINR in \SINRSum{} (Section~\ref{sec:joint_obj}): about half of the single-transmitter value of a site comes from the receivers in the $5\times5$ pixels around it (median 56\% on 50 validation maps), so that the value changes with the immediate surroundings of the site. Next to a building, fewer of these pixels are receivers, and walls shadow some of them: of the sites adjacent to a building, 84\% lie more than 2\% below the median of their outdoor neighbors in the single-transmitter \SINRSum, against 7\% of the other sites. SAIPP-Net's prediction close to its transmitter also varies from site to site, slightly with the position of the site in its input grid (Section~\ref{sec:disc_limits}), and strongly at some sites next to walls, where the predicted radio map at the transmitter's own pixel lies far below its maximum. In the other objectives, the few receivers close to a site add little to its value: in the value maps of the 50 maps, 8.6\% of the sites are dark in this sense for \SINRSum, but at most 0.6\% for the other objectives.

\section{Properties of the Reference Deployments}
\label{sec:properties}

The reference deployments characterize the placement problem before any model is trained. This section uses them to answer two questions. How strongly do the objectives disagree about where the transmitters should be placed? And how much objective value is lost when a transmitter is displaced from its optimal site? The answers are the baseline against which the learned methods of Section~\ref{sec:results} should be read. Both analyses use the 6{,}000 test maps.

\subsection{Conflicts Between the Objectives}
\label{sec:gt_cross}

We evaluate each reference deployment under all objectives of its setting, with the normalization of Section~\ref{sec:pctgt} (Tables~\ref{tab:gt_cross_2tx} and~\ref{tab:gt_cross_1tx}). The tables show how much a deployment that is optimal for one objective loses on the others. Each entry evaluates the reference deployment stored by the search. For the coverage counts, the optimum is often attained by several deployments (Section~\ref{sec:value_maps}), and another of them can score differently on the other objectives; the off-diagonal entries of these rows therefore describe the stored deployments rather than every optimal one.

\begin{table}[H]\centering
\caption{Joint-2Tx ground-truth cross-metric $\pctgt$. Each row: reference pair optimized for the row objective, evaluated on all column objectives. Diagonal = 100\% by definition. Mean $\pm$ std of per-map ratios.}
\label{tab:gt_cross_2tx}
\small
\begin{tabular}{lcccc}
\toprule
Optimized for & \SNRCov{} & \SINRCov{} & \SINRSum{} & \SINRCap{} \\
\midrule
\SNRCov{}      & \best{100.00} & \ci{91.50}{9.53} & \ci{57.69}{26.18} & \ci{76.74}{14.10} \\
\SINRCov{}     & \ci{98.42}{2.13} & \best{100.00} & \ci{61.22}{24.06} & \ci{84.81}{10.13} \\
\SINRSum{}     & \ci{90.70}{10.65} & \ci{82.30}{12.84} & \best{100.00} & \ci{80.57}{11.09} \\
\SINRCap{}     & \ci{96.15}{4.70} & \ci{95.25}{4.51} & \ci{80.73}{12.26} & \best{100.00} \\
\bottomrule
\end{tabular}
\\[4pt]
{\footnotesize \SNRCov{} = SNR coverage ($-88$\,dBm), \SINRCov{} = SINR coverage (0\,dB), \SINRSum{} = sum SINR, \SINRCap{} = SINR capacity.}
\end{table}

\SNRCov{} and \SINRCov{} are largely compatible: the \SINRCov{}-optimal pair retains 98.42\% of the \SNRCov{} optimum, and the \SNRCov{}-optimal pair 91.50\% of the \SINRCov{} optimum. \SINRSum{} conflicts most with the other objectives. Pairs optimized for \SNRCov{} or \SINRCov{} retain only 57.69\% and 61.22\% of the \SINRSum{} optimum, and the \SINRSum{}-optimal pair gives up 9.30 and 17.70\,pp of \SNRCov{} and \SINRCov{}. The reason is the linear SINR in \SINRSum{} (Section~\ref{sec:joint_obj}): most of its value comes from the receivers within a few meters of the transmitters, whereas a receiver at the edge of a cell, at an SINR of about 0\,dB, adds about $10^{-6}$ of what a receiver next to a transmitter adds. The \SINRSum{}-optimal pair is therefore placed where its immediate surroundings are most favorable and gives up the coverage of distant receivers, which counts for little in \SINRSum{} but fully in the coverage objectives; conversely, the coverage-optimal pairs are placed to reach as many receivers as possible, whatever their immediate surroundings. Of the four stored optimal pairs, that of \SINRCap{} is the best compromise by this measure: it retains 80.73--96.15\% of the other optima, 90.7\% on average, whereas the optimal pairs of the other objectives retain at most 84.5\% on average.

\begin{table}[H]\centering
\caption{Fixed-1Tx ground-truth cross-metric $\pctgt$ for the seven objectives; diagonal = 100\%. Mean $\pm$ std of per-map ratios.}
\label{tab:gt_cross_1tx}
\footnotesize\setlength{\tabcolsep}{3pt}
\begin{tabular}{lccccccc}
\toprule
Opt.\ for & \SNRCov{} & \SINRCovG{0} & \SINRCovG{5} & \SINRCovG{10} & \SINRSum{} & \SNRCap{} & \SINRCap{} \\
\midrule
\SNRCov{}      & \best{100} & \ci{97.90}{3.58} & \ci{86.01}{12.92} & \ci{79.80}{16.09} & \ci{66.17}{27.48} & \ci{90.16}{7.85} & \ci{88.99}{9.95} \\
\SINRCovG{0}   & \ci{99.49}{0.94} & \best{100} & \ci{89.48}{12.31} & \ci{80.92}{18.10} & \ci{65.22}{29.01} & \ci{89.97}{8.80} & \ci{90.35}{9.86} \\
\SINRCovG{5}   & \ci{96.79}{3.95} & \ci{96.93}{3.58} & \best{100} & \ci{91.71}{8.23} & \ci{68.60}{25.56} & \ci{91.71}{9.30} & \ci{95.63}{4.59} \\
\SINRCovG{10}  & \ci{95.43}{5.51} & \ci{95.04}{5.25} & \ci{95.49}{4.64} & \best{100} & \ci{70.99}{24.25} & \ci{93.49}{8.37} & \ci{97.67}{2.97} \\
\SINRSum{}     & \ci{87.01}{13.93} & \ci{85.27}{13.65} & \ci{79.59}{16.11} & \ci{78.25}{16.93} & \best{100} & \ci{78.96}{12.16} & \ci{87.33}{11.79} \\
\SNRCap{}      & \ci{95.92}{4.94} & \ci{95.38}{4.88} & \ci{91.03}{10.17} & \ci{87.72}{15.78} & \ci{53.94}{33.60} & \best{100} & \ci{91.67}{12.01} \\
\SINRCap{}     & \ci{96.52}{4.45} & \ci{96.18}{4.33} & \ci{95.74}{4.79} & \ci{96.48}{4.43} & \ci{82.37}{16.80} & \ci{93.25}{9.62} & \best{100} \\
\bottomrule
\end{tabular}
\\[4pt]
{\footnotesize \SNRCov{} at $-84$\,dBm. \SINRCovG{$\Gamma$} = SINR coverage at threshold $\Gamma$\,dB. \SNRCap{} = SNR capacity, \SINRCap{} = SINR capacity.}
\end{table}

Table~\ref{tab:gt_cross_1tx} shows the same pattern at a finer threshold resolution. \SNRCov{} and \SINRCovG{0} are nearly interchangeable (99.49\% and 97.90\%), and a higher SINR threshold increases the conflict with coverage: the \SNRCov{}-optimal Tx2 site retains 97.90\%, 86.01\% and 79.80\% of the \SINRCovG{0}, \SINRCovG{5} and \SINRCovG{10} optima. \SINRSum{} again conflicts most; the \SNRCap{}-optimal site retains only 53.94\% of the \SINRSum{} optimum. The \SINRCap{}-optimal site again retains the most on average: 82.37--96.52\% of the other optima, 93.4\% on average. Section~\ref{sec:objective_comparison} returns to how the learned methods inherit these conflicts.

\subsection{Sensitivity to Transmitter-Location Errors}
\label{sec:sensitivity}

The second question concerns how sharply the optima are located. A site may not be available exactly where the optimum lies, and a learned model places transmitters near, but rarely exactly at, the reference sites. The following experiment displaces a transmitter of the reference deployment by a prescribed distance and measures the retained objective value.

\paragraph{Perturbation protocol.}
The displaced transmitter starts from its site in the objective-specific reference deployment. In Fixed-1Tx, Tx1 remains fixed and Tx2 is displaced. In Joint-2Tx, each member of the saved reference pair is displaced separately while the other stays fixed, and the two roles receive equal weight. For nominal radii $r\in\{1,2,3,5,10,15,20\}$ pixels, we enumerate every outdoor integer-pixel destination in the central $150\times150$ region whose distance from the reference position lies in $[r-0.5,r+0.5)$. Infeasible destinations are discarded without projection. Joint-2Tx excludes coincidence with the stationary transmitter, whereas Fixed-1Tx permits it, consistently with the respective feasible sets. Radius zero is the reference location itself. Nominal radius one includes the diagonal neighbours, so its mean actual distance is about 1.20 pixels.

Let $\mathcal A_{c,m,j}(r)$ be the feasible destinations for role $j$ in map $c$ and objective $m$, and let $p^{\mathrm{ref}}_{c,m;j\to q}$ denote the reference deployment with transmitter $j$ moved to $q$. The mean retained objective is
\begin{equation}
  \rho_m(r)=\frac{1}{|\mathcal C|}\sum_{c\in\mathcal C}
  \frac{1}{|\mathcal J|}\sum_{j\in\mathcal J}
  \frac{1}{|\mathcal A_{c,m,j}(r)|}
  \sum_{q\in\mathcal A_{c,m,j}(r)}
  100\,\frac{J_m(p^{\mathrm{ref}}_{c,m;j\to q})}
                 {J_m(p^{\mathrm{ref}}_{c,m})},
  \label{eq:sensitivity_retention}
\end{equation}
where $\mathcal J=\{2\}$ for Fixed-1Tx and $\mathcal J=\{1,2\}$ for Joint-2Tx. Destinations are thus weighted uniformly within each annulus, followed by equal weights for roles and maps. Like the placement quality measure~\eqref{eq:pctgt}, $\rho_m(r)$ gives each map equal weight.

Both studies process all 6{,}000 test maps. On 117 of them in Fixed-1Tx and 119 in Joint-2Tx, the annulus of at least one objective, radius and role contains no feasible destination, for example because every pixel at that distance from the reference site is a building or lies outside the central region. The cohort $\mathcal C$ leaves these maps out, so that every curve averages over the same 5{,}883 maps in Fixed-1Tx and 5{,}881 in Joint-2Tx.

The displaced deployments are scored as in the evaluation of the methods: Fixed-1Tx reads them from the stored score maps, and Joint-2Tx scores the displaced and the reference pairs with SAIPP-Net (Section~\ref{sec:setup}). Because the two settings differ in their \SNRCov{} thresholds and feasibility rules, their curves are not directly comparable.

\begin{figure}[htbp]
\centering
\begin{minipage}[t]{0.49\textwidth}
\centering
\begin{tikzpicture}
\begin{axis}[
    xlabel={Nominal radius $r$ (pixels)},
    ylabel={Mean retained objective (\%)},
    xmin=-0.6, xmax=20.6,
    ymin=69, ymax=100.6,
    xtick={0,5,10,15,20},
    ytick={70,75,80,85,90,95,100},
    legend style={at={(0.03,0.03)}, anchor=south west, font=\scriptsize, cells={anchor=west}},
    legend columns=2,
    grid=both,
    grid style={gray!30},
    width=\textwidth,
    height=0.85\textwidth,
    mark size=1.7pt,
    line width=0.8pt,
    tick label style={font=\small},
    label style={font=\small},
]
\addplot[oiblue, mark=*, mark options={solid, fill=oiblue}] coordinates {
    (0,100.00) (1,99.47) (2,98.91) (3,98.44) (5,97.49) (10,95.74) (15,94.05) (20,92.20)
};
\addlegendentry{\SNRCov{}}
\addplot[oigreen, mark=square*, mark options={solid, fill=oigreen}] coordinates {
    (0,100.00) (1,99.37) (2,98.72) (3,98.18) (5,97.07) (10,94.94) (15,92.87) (20,90.66)
};
\addlegendentry{\SINRCovG{0}}
\addplot[oiorange, dashed, mark=triangle*, mark options={solid, fill=oiorange}] coordinates {
    (0,100.00) (1,98.93) (2,97.84) (3,96.85) (5,94.83) (10,91.02) (15,87.47) (20,83.91)
};
\addlegendentry{\SINRCovG{5}}
\addplot[oipink, dashdotted, mark=triangle*, mark options={solid, fill=oipink, rotate=180}] coordinates {
    (0,100.00) (1,98.94) (2,97.82) (3,96.83) (5,94.70) (10,90.38) (15,86.17) (20,81.90)
};
\addlegendentry{\SINRCovG{10}}
\addplot[oiverm, line width=1.2pt, mark=diamond*, mark options={solid, fill=oiverm}] coordinates {
    (0,100.00) (1,97.64) (2,96.03) (3,94.44) (5,91.19) (10,86.26) (15,81.78) (20,76.95)
};
\addlegendentry{\SINRSum{}}
\addplot[oisky, dashed, mark=pentagon*, mark options={solid, fill=oisky}] coordinates {
    (0,100.00) (1,99.85) (2,99.64) (3,99.40) (5,98.71) (10,96.91) (15,95.07) (20,93.07)
};
\addlegendentry{\SNRCap{}}
\addplot[oidark, densely dotted, mark=x, mark options={solid}] coordinates {
    (0,100.00) (1,99.54) (2,99.04) (3,98.54) (5,97.32) (10,94.61) (15,91.98) (20,89.27)
};
\addlegendentry{\SINRCap{}}
\end{axis}
\end{tikzpicture}
\par\small (a) Fixed-1Tx ($n=5{,}883$)
\end{minipage}\hfill
\begin{minipage}[t]{0.49\textwidth}
\centering
\begin{tikzpicture}
\begin{axis}[
    xlabel={Nominal radius $r$ (pixels)},
    ylabel={Mean retained objective (\%)},
    xmin=-0.6, xmax=20.6,
    ymin=69, ymax=100.6,
    xtick={0,5,10,15,20},
    ytick={70,75,80,85,90,95,100},
    legend style={at={(0.03,0.03)}, anchor=south west, font=\scriptsize, cells={anchor=west}},
    legend columns=1,
    grid=both,
    grid style={gray!30},
    width=\textwidth,
    height=0.85\textwidth,
    mark size=1.7pt,
    line width=0.8pt,
    tick label style={font=\small},
    label style={font=\small},
]
\addplot[oiblue, mark=*, mark options={solid, fill=oiblue}] coordinates {
    (0,100.00) (1,99.73) (2,99.46) (3,99.24) (5,98.77) (10,97.85) (15,96.89) (20,95.79)
};
\addlegendentry{\SNRCov{}}
\addplot[oigreen, mark=square*, mark options={solid, fill=oigreen}] coordinates {
    (0,100.00) (1,99.55) (2,99.10) (3,98.71) (5,97.90) (10,96.24) (15,94.51) (20,92.61)
};
\addlegendentry{\SINRCov{}}
\addplot[oiverm, line width=1.2pt, mark=diamond*, mark options={solid, fill=oiverm}] coordinates {
    (0,100.00) (1,98.35) (2,97.33) (3,96.25) (5,94.03) (10,90.84) (15,87.89) (20,84.56)
};
\addlegendentry{\SINRSum{}}
\addplot[oidark, densely dotted, mark=x, mark options={solid}] coordinates {
    (0,100.00) (1,99.63) (2,99.24) (3,98.87) (5,97.98) (10,95.83) (15,93.54) (20,91.04)
};
\addlegendentry{\SINRCap{}}
\end{axis}
\end{tikzpicture}
\par\small (b) Joint-2Tx ($n=5{,}881$)
\end{minipage}
\caption{Sensitivity to transmitter-location errors: mean retained objective when a transmitter of the reference deployment is displaced by the nominal distance $r$. Fixed-1Tx moves Tx2; Joint-2Tx moves one transmitter at a time, with the other in place, and weights both roles equally. Each panel uses a constant map cohort and the normalization of Eq.~\eqref{eq:sensitivity_retention}. Markers identify the evaluated radii; connecting lines are visual guides. The common vertical scale aids reading, but the two settings differ in scoring and feasibility conventions.}
\label{fig:sensitivity}
\end{figure}
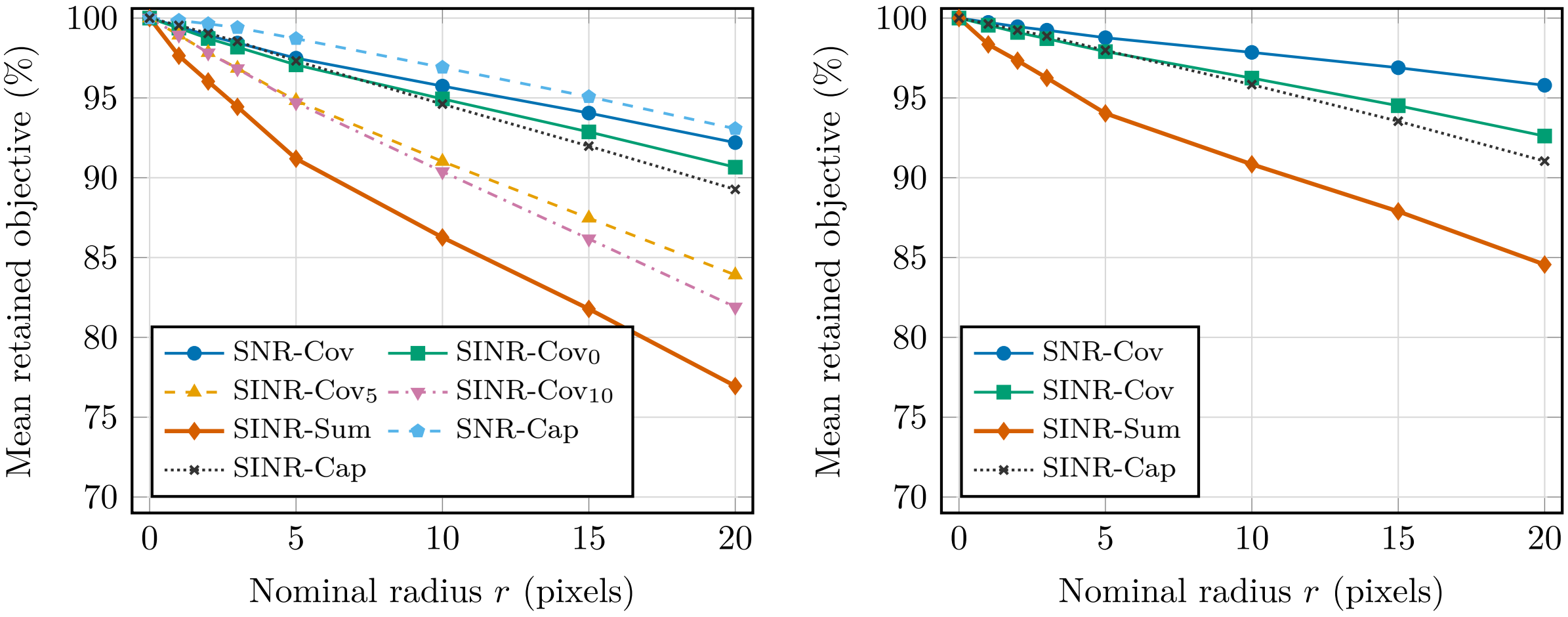

\begin{table}[htbp]\centering
\caption{Mean retained objective $\rho_m(r)$ (\%) at selected nominal displacements, averaged over each setting's common cohort. All 6{,}000 test maps were processed in each study.}
\label{tab:sensitivity}
\small\setlength{\tabcolsep}{12pt}
\begin{tabular}{@{}lrrrr@{}}
\toprule
Objective & $r=1$ & $r=5$ & $r=10$ & $r=20$ \\
\midrule
\multicolumn{5}{@{}l}{\textit{Fixed-1Tx, $n=5{,}883$}} \\
\SNRCov{} & 99.47 & 97.49 & 95.74 & 92.20 \\
\SINRCovG{0} & 99.37 & 97.07 & 94.94 & 90.66 \\
\SINRCovG{5} & 98.93 & 94.83 & 91.02 & 83.91 \\
\SINRCovG{10} & 98.94 & 94.70 & 90.38 & 81.90 \\
\SINRSum{} & 97.64 & 91.19 & 86.26 & 76.95 \\
\SNRCap{} & 99.85 & 98.71 & 96.91 & 93.07 \\
\SINRCap{} & 99.54 & 97.32 & 94.61 & 89.27 \\
\midrule
\multicolumn{5}{@{}l}{\textit{Joint-2Tx, $n=5{,}881$}} \\
\SNRCov{} & 99.73 & 98.77 & 97.85 & 95.79 \\
\SINRCov{} & 99.55 & 97.90 & 96.24 & 92.61 \\
\SINRSum{} & 98.35 & 94.03 & 90.84 & 84.56 \\
\SINRCap{} & 99.63 & 97.98 & 95.83 & 91.04 \\
\bottomrule
\end{tabular}
\end{table}

\paragraph{Objective-dependent losses.}
Figure~\ref{fig:sensitivity} and Table~\ref{tab:sensitivity} show that \SINRSum{} has the largest mean loss at every tested nonzero radius in both settings. At a nominal five-pixel displacement, Fixed-1Tx retains 91.19\% for \SINRSum{}, 97.49\% for \SNRCov{} and 98.71\% for \SNRCap{}, i.e., losses of 8.81, 2.51 and 1.29\,pp. \SINRCov{} at 5 and 10\,dB is more sensitive than \SINRCov{} at 0\,dB, and from two pixels onward \SINRCovG{10} retains less than \SINRCovG{5}. At twenty pixels, \SINRSum{} retention falls to 76.95\%.

For Joint-2Tx, five-pixel retention is 94.03\% for \SINRSum{}, 98.77\% for \SNRCov{}, 97.90\% for \SINRCov{} and 97.98\% for \SINRCap{}. At twenty pixels, \SINRSum{} retains 84.56\%, compared with 91.04--95.79\% for the other objectives. Variation between maps remains substantial: for Fixed-1Tx \SINRSum{} at five pixels, the 10th and 90th percentiles of map-mean retention are 84.42\% and 97.61\%. The mean curves therefore do not describe every map or every perturbation direction. \SINRSum{} loses most because its value varies most from one site to the next: most of it comes from the receivers within a few meters of the transmitters (Section~\ref{sec:joint_obj}), which change with every move, so that even a neighboring site can be worth several percent less (Section~\ref{sec:value_maps}). Under the other objectives, all receivers contribute alike or nearly so, and neighboring sites have nearly the same value.

The experiment quantifies the objective penalty of a prescribed location error around a reference deployment. It also explains part of the results of Section~\ref{sec:results}: a method that misses the optima by the same distance under every objective loses most under \SINRSum, so that a low $\pctgt$ on \SINRSum{} does not by itself show that \SINRSum{} is harder to learn. Section~\ref{sec:objective_comparison} separates the two effects by comparing the methods with a grid search, whose loss arises only from its restriction to grid sites.

\section{Methods}
\label{sec:methods}

In Fixed-1Tx, the objective of every Tx2 site forms a score map with one entry per site, an image like the city map, which a network can predict directly (Section~\ref{sec:fixed_methods}). In Joint-2Tx, a score map over all pairs has $L(L-1)/2$ entries and is not an image. Most joint networks studied here therefore predict maps from which two sites are recovered; \ValueField{} instead predicts the value map, which has one entry per site again. The joint methods differ in what they predict, in how the sites are decoded, and in whether one placement or several candidates are produced (Table~\ref{tab:methods_overview}). \TwinField{} predicts the two individual radio maps of the reference pair and decodes each by argmax. \SumField{} and \ObjField{} predict a single map---the combined pathloss map or an objective map---from which HDBSCAN clustering extracts two sites. \TwinDiff{} is a conditional diffusion model over the two radio maps that generates several candidate pairs, which are decoded and ranked with SAIPP-Net. \ValueField{} pairs the highest-ranked sites of its value map (Section~\ref{sec:value_maps}) with partners proposed by conditional score map models: for the three SINR objectives, the Fixed-1Tx score map models (\SINRCovG{0} for \SINRCov), whose objective with Tx1 at the anchor is the joint objective of the pair, and for \SNRCov, a model trained at the joint threshold of $-88$\,dBm (Section~\ref{sec:value_method}). Section~\ref{sec:fixed_methods} describes the Fixed-1Tx models, Sections~\ref{sec:model_i}--\ref{sec:value_method} the joint methods and Section~\ref{sec:grid_baseline} the grid search baseline. Unless stated otherwise, one model is trained per objective; training settings and checkpoint selection are given in Section~\ref{sec:setup}.

Generative AI tools (Anthropic Claude Opus 4.6 and 5.5, and OpenAI GPT-6 Astra) were used to assist with parts of the code implementation in this study. All such outputs were critically reviewed, tested, and revised by the author before use.

\begin{table}[htbp]\centering
\caption{Overview of the placement methods. ``SAIPP-Net calls'' counts the propagation model evaluations needed to return a placement: repeated sites are evaluated once, no call is needed when a single candidate is produced ($N{=}1$ or $K{=}1$), except that \ValueField{} with $k{=}K{=}1$ computes the radio map of its anchor, the Tx1 input of its partner model, and evaluations that only assess the returned placement are not counted.}
\label{tab:methods_overview}
\footnotesize\setlength{\tabcolsep}{5pt}
\begin{tabular}{@{}lllll@{}}
\toprule
Method (Section) & Network output & Decoder & Candidates & SAIPP-Net calls \\
\midrule
\multicolumn{5}{@{}l}{\textit{Fixed-1Tx (input: city map and Tx1 radio map)}} \\
Heatmap (\ref{sec:fixed_methods}) & Tx2 radio map & argmax & 1 & none \\
Score map (\ref{sec:fixed_methods}) & objective value of every Tx2 site & argmax or top-$K$ & $K$ sites & $K$ sites \\
Diffusion (\ref{sec:fixed_methods}) & Tx2 radio map (sampled) & argmax & $N$ sites & at most $N$ sites \\
\midrule
\multicolumn{5}{@{}l}{\textit{Joint-2Tx (input: city map)}} \\
\TwinField{} (\ref{sec:model_i}) & two radio maps & argmax per map & 1 & none \\
\SumField{} (\ref{sec:field_predictors}) & combined pathloss map & HDBSCAN & 1 & none \\
\ObjField{} (\ref{sec:field_predictors}) & SINR or capacity map & HDBSCAN & 1 & none \\
\TwinDiff{} (\ref{sec:diffusion}) & two radio maps (sampled) & argmax per map & $N$ pairs & at most $2N$ sites \\
\ValueField{} (\ref{sec:value_method}) & value map; partner score maps & top-$k$ and top-$K$ & $kK$ pairs & $\le k(K{+}1)$ sites \\
\midrule
\multicolumn{5}{@{}l}{\textit{Baseline (both settings, no network)}} \\
Grid search (\ref{sec:grid_baseline}) & --- & --- & grid sites (pairs) & $\le\lceil 150/s\rceil^2$ sites \\
\bottomrule
\end{tabular}
\end{table}

\subsection{Fixed-1Tx Placement Models}
\label{sec:fixed_methods}

All Fixed-1Tx models receive the city map and the Tx1 radio map as a two-channel input; the second channel plays the role of the macro-cell received power map in DA-cGAN~\cite{liu2020dacgan} (Section~\ref{sec:related}). A separate model is trained for each of the seven objectives. Following~\cite{yapar2026comcom}, we use an indirect and a direct formulation. The discriminative models use a DC-Net backbone~\cite{chen2024dcnet,yapar2026comcom} adapted to the two-channel input (14.07\,M parameters). DC-Net was the backbone of the strongest single-transmitter heatmap configuration in~\cite{yapar2026comcom}; there, with radio maps as targets, the four backbones compared, among them the DeepXL U-Net of the joint models (Section~\ref{sec:model_i}), differed by less than 0.4\,pp when trained with the same loss. DC-Net has about a quarter of the parameters of DeepXL.
\begin{itemize}[nosep]
  \item \emph{Heatmap model:} predicts the radio map of the reference Tx2 site and, like the score map model, is trained with the pixel-wise MSE; Tx2 is placed at its argmax over outdoor sites.
  \item \emph{Score map model~\cite{he2025bscsm,yapar2026comcom}:} predicts the stored Tx2 score map (Section~\ref{sec:stored_targets}). Tx2 is placed at its argmax over outdoor sites ($K{=}1$), or the $K$ highest-scoring outdoor sites are scored with SAIPP-Net and the best is returned ($K>1$). The model is trained with the pixel-wise MSE. Because Tx1 is given, the score map has one entry per site, as for a single transmitter~\cite{yapar2026comcom}: it is an image like the city map, which the network can predict directly.
  \item \emph{Diffusion model:} a conditional diffusion model generates the Tx2 radio map from the two input channels. Its denoiser is the diffusion U-Net of~\cite{yapar2026comcom} with the Tx1 radio map as an additional input channel (63.08\,M parameters). As in~\cite{yapar2026comcom}, it is trained to predict the added noise ($\varepsilon$-prediction), with 1{,}000 noise levels and $\beta_t$ increasing linearly from $10^{-4}$ to $0.02$, and its samples are drawn with 50 DDIM steps. Each of $N$ samples is decoded by its argmax over outdoor pixels, and the best sample under the training objective is returned after SAIPP-Net scoring.
\end{itemize}
Figure~\ref{fig:example_fixed} (Section~\ref{sec:fixed_results}) shows the input, the targets and the outputs of the heatmap and score map models on the example map.

\subsection{\texorpdfstring{\TwinField}{TwinField}: Two Individual Radio Maps with Argmax Decoding}
\label{sec:model_i}

\TwinField{} is a DeepXL U-Net~\cite{yapar2026comcom,ronneberger2015unet} (about 53\,M parameters) that maps the $150\times150$ city map to two output channels, each predicting the radio map of one transmitter of the reference pair. Because the two transmitters are exchangeable and the network sees only the city map, no fixed assignment of output channels to transmitters can be learned; the loss is therefore minimized over both assignments of output channels to target radio maps:
\begin{equation}\label{eq:model_i_loss}
  \mathcal{L} = \min_{\pi \in S_2} \sum_{k=1}^{2}
    \ell\bigl(\hat{f}_k, f_{\pi(k)}\bigr),
\end{equation}
where $S_2$ contains the two permutations of $\{1,2\}$ and $\ell$ is a per-channel loss. We train two variants: $\ell$ is the pixel-wise mean squared error over the whole crop (L2 loss), or the DA-cGAN Stage-2 loss of~\cite{yapar2026comcom}, a weighted sum of multi-scale SSIM, total-variation and focal terms adapted from~\cite{liu2020dacgan} (Stage-2 loss). No outdoor mask is applied in either loss. The Stage-2 loss gave the strongest single-transmitter heatmap models in~\cite{yapar2026comcom}, and \TwinField{} is their direct two-transmitter counterpart, with one radio map per transmitter and argmax decoding; we test the loss only for \TwinField. All other discriminative models, including the Fixed-1Tx heatmap model, are trained with the pixel-wise MSE, except the value networks (Section~\ref{sec:value_method}). Each transmitter is decoded as the argmax of its channel over the outdoor pixels, $(\hat{y}_k, \hat{x}_k) = \arg\max_{(y,x)\in\Omega} \hat{f}_k(y,x)$; if both maxima fall on the same pixel, the collision rule of \TwinDiff{} (Section~\ref{sec:diffusion}) moves one transmitter to the next-best outdoor pixel of its channel. The decoder adds no parameters.

\subsection{\texorpdfstring{\SumField{} and \ObjField}{SumField and ObjField}: Single-Map Predictors}
\label{sec:field_predictors}

\TwinField's decoder relies on its two-channel output. An alternative is to predict a single aggregate map and to recover the two sites with a classical clustering algorithm. \SumField{} and \ObjField{} follow this route. Both are DeepXL U-Nets with a single output channel, trained with pixel-wise MSE restricted to outdoor pixels; transmitter positions are extracted by the HDBSCAN pipeline described at the end of this section.

\paragraph{\SumField{} (combined pathloss)} predicts the combined pathloss image~\eqref{eq:comb} of the reference pair. One model is trained per objective; the objectives differ only in which pair provides the target. The combined image summarizes the radio environment in a single map but discards which transmitter contributes where.

\paragraph{\ObjField{} (objective maps)} predicts the map from which the objective is computed instead: the SINR map $\gamma(r)$ for \SINRCov{} and \SINRSum, and the capacity map $\log_2(1+\gamma(r))$ for \SINRCap. There is no \SNRCov{} variant: SNR coverage thresholds the stronger of the two individual radio maps~\eqref{eq:cc}, so that its objective map is a binary coverage map, which is constant over the covered region and has no distinct peak at the transmitters, and for \SNRCov, the dataset stores the combined image instead (Section~\ref{sec:stored_targets}), which \SumField{} predicts. \ObjField{} tests whether predicting the objective map directly gives HDBSCAN more useful spatial structure. For \SINRCov{} and \SINRSum, its target differs from that of \SumField{} mainly near the cell boundary, where the two transmitters are received at similar powers: there the SINR map dips, whereas the combined map rises (Section~\ref{sec:stored_targets}). The capacity map of \SINRCap{} is, in addition, a rescaled SINR map that is close to zero wherever the SINR is low.

\paragraph{HDBSCAN extraction.}\label{sec:hdbscan} Following the extraction used in DA-cGAN~\cite{liu2020dacgan}, the predicted map is thresholded at a percentile $\theta$ of its outdoor values, the remaining outdoor pixels are clustered by their coordinates with HDBSCAN~\cite{campello2013hdbscan} with minimum cluster size $c$, and the maximum within each of the two clusters with the largest summed value gives the two transmitter sites. If HDBSCAN finds only one cluster (or none), the single maximum is returned for both transmitters; this coincident pair is an extraction failure, since a joint deployment consists of two distinct sites. The map is not excluded: the pair is scored as returned, i.e., as two transmitters at the same site (Section~\ref{sec:setup}). The pipeline has no learned weights. Its two hyperparameters were set for each model on the 6{,}000 validation maps, by a rule fixed before the search: a model keeps $(\theta,c)=(90,5)$ unless another setting of the grid $\theta\in\{80,85,90,95\}$, $c\in\{5,10,25\}$ reaches at least 0.2\,pp more on its training objective. For the four models whose best threshold was the lowest of this grid, the search was extended once to $\theta\in\{70,75,80\}$, $c\in\{3,5\}$, with the same rule relative to $(80,5)$. \SumField{} keeps $(90,5)$ for \SNRCov{} and \SINRCov{} and uses $(80,5)$ for \SINRSum{} and \SINRCap; \ObjField{} uses $(85,5)$, $(75,5)$ and $(70,5)$ for \SINRCov, \SINRSum{} and \SINRCap. The setting $(70,5)$ lies at the lower edge of the extended grid, which we did not extend further. The test maps were used only with the chosen settings, which gain 0.58--3.01\,pp over $(90,5)$ there; a lower threshold clusters more pixels, so the extraction takes longer (Section~\ref{sec:runtime}).

To see how much objective value the extraction itself loses, we also apply it, with the setting of each model, to the exact targets of \SumField{} and \ObjField: the combined pathloss image~\eqref{eq:comb} and the SINR or capacity image of each reference pair, as stored with 8 bits (Section~\ref{sec:stored_targets}). This is a check of the extraction, not a placement method, since its input contains the solution; it reaches 98.6--99.9\% (Section~\ref{sec:joint_diag}).

\subsection{\texorpdfstring{\TwinDiff}{TwinDiff}: Diffusion over the Two-Map Representation}
\label{sec:diffusion}

\TwinField{} returns a single pair per map. To obtain several candidate pairs from the same representation, \TwinDiff{} uses conditional denoising diffusion models~\cite{ho2020ddpm} whose clean sample is the pair of individual radio maps $x_0=[f_1,f_2]\in[0,1]^{2\times150\times150}$ of the reference deployment, conditioned on the city map. The denoiser adapts the concatenation-conditioned diffusion U-Net of~\cite{yapar2026comcom}, a six-level encoder--decoder with skip connections and timestep-conditioned residual blocks (63.08\,M parameters): it receives the city map together with the noisy pair of radio maps and predicts two channels. Its conditioning vector concatenates a 512-dimensional sinusoidal timestep embedding with a learned 128-dimensional embedding of the placement objective. A separate network is trained for each objective and each prediction target ($\varepsilon$ or $x_0$, see below), so each network uses a single objective index throughout training and sampling, and its objective embedding is constant. The forward process uses 1{,}000 steps with a linear noise schedule ($\beta_t$ from $10^{-4}$ to $0.02$): at step $t$, the noisy sample is $x_t=\sqrt{\bar\alpha_t}\,x_0+\sqrt{1-\bar\alpha_t}\,\varepsilon$, with $\bar\alpha_t=\prod_{s=1}^{t}(1-\beta_s)$ and standard Gaussian noise $\varepsilon$~\cite{ho2020ddpm}.

\paragraph{Training.}
We train separate models for the two common parameterizations: predicting the added noise $\varepsilon$, as in~\cite{ho2020ddpm}, and predicting the clean radio maps $x_0$ directly~\cite{salimans2022progressive}, which has recently been advocated for high-dimensional data~\cite{li2026back}. Before noising, the two channels of each training example are exchanged with probability~$\frac{1}{2}$, which represents the exchangeability of the transmitters. The loss is the mean squared error between prediction and target, $\|\hat{\varepsilon} - \varepsilon\|^2$ or $\|\hat{x}_0 - x_0\|^2$, with uniform timestep sampling and uniform weighting; each predicted channel is compared with the same channel of the target. Symmetry is thus represented by the augmented training distribution rather than by a minimum over the two channel assignments as in~\eqref{eq:model_i_loss}. The two parameterizations are separately trained models, not two inference modes of one network. They also weight the timesteps differently: for corresponding predictions, $\|\hat x_0-x_0\|^2=\frac{1-\bar\alpha_t}{\bar\alpha_t}\|\hat\varepsilon-\varepsilon\|^2$, so uniform weighting in one parameterization is non-uniform in the other. We use $x_0$-prediction as the main variant, because it has the higher average at every budget at about the same latency (Sections~\ref{sec:budget_scaling} and~\ref{sec:runtime}); $\varepsilon$-prediction is reported for comparison.

\paragraph{Sampling and decoding.}
Each candidate starts from independent Gaussian noise and is denoised with 50 deterministic DDIM steps~\cite{song2021ddim}; the predicted clean radio maps are clipped to $[0,1]$ at every step. Each transmitter is decoded as the argmax of its channel over outdoor pixels. If both maxima fall on the same pixel, one transmitter is moved to the next-best outdoor pixel of its channel (whichever choice gives the larger summed value), so that every candidate consists of two distinct outdoor sites.

\paragraph{Selection.}
SAIPP-Net scores the $N$ decoded candidates, and the candidate that is best under the training objective is returned.

\subsection{\texorpdfstring{\ValueField}{ValueField}: Value Maps with Partner Proposals}
\label{sec:value_method}

\begin{figure}[htbp]
\centering
\includegraphics[width=\textwidth]{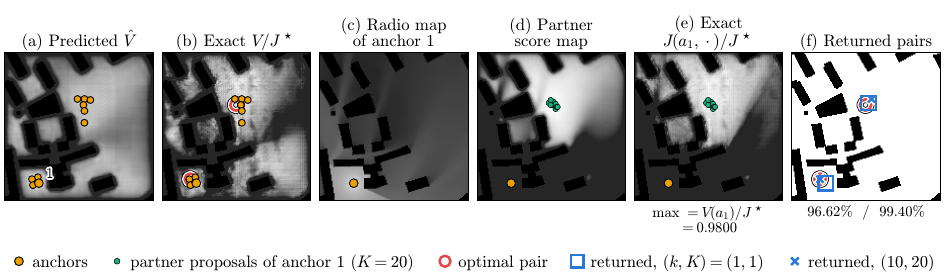}
\caption{\ValueField{} on map 26788 for \SINRSum{} (per-objective value network). (a) Predicted value map $\hat V$ with the $k=10$ anchors, taken in decreasing order of $\hat V$ and skipping sites in the $11\times11$ square centered on an anchor already taken; anchor 1 has the largest prediction. (b) Exact value map, the target of the value network, with the same anchors and the optimal pair. (c) SAIPP-Net radio map of anchor 1, the Tx1 input of the partner model. (d) Output of the partner model, the Fixed-1Tx score map model of \SINRSum{}, with its $K=20$ highest-scoring partner sites. (e) Exact objective of every partner of anchor 1, $J(a_1,\cdot)/J^\star$, which the target of (d) equals up to a constant factor; its maximum is $V(a_1)/J^\star=0.9800$. Panels (a) and (b) are displayed from 0.9 to 1, (d) and (e) from their median over the outdoor sites to their maximum. (f) Returned pairs: $(k,K)=(1,1)$ returns anchor 1 with its first proposal (squares, 96.62\%); $(10,20)$ scores the $200$ anchor--partner pairs, with 74 SAIPP-Net evaluations in total, and returns anchor 4 with its tenth proposal (crosses, 99.40\%).}
\label{fig:example_valuefield}
\end{figure}

The value map~\eqref{eq:value_map} has one entry per site, like the score map of a single transmitter, but it ranks a site by the best pair that contains it rather than by what the site achieves alone. In the terminology of structured prediction, it is a max-marginal of the pair objective; max-marginals have been used to prune structured searches~\cite{weiss2010cascades}. Ranking sites by their single-transmitter objective instead leads to greedy placement, which stays 1.2--7.0\% below the joint optimum on average even when both steps are exact (Section~\ref{sec:value_maps}). Figure~\ref{fig:example_valuemaps} shows both rankings on the example map. \ValueField{} predicts the value map, takes its highest-ranked sites as anchors and obtains partners for them from conditional score map models. A request for one map and objective $m$ has four steps:
\begin{enumerate}[nosep]
  \item \emph{Value prediction.} The value network maps the $150\times150$ city map to a prediction of $V_m/J^\star_m$ at every site.
  \item \emph{Anchors.} The $k$ anchors are taken in decreasing order of the predicted value; a site is skipped if it lies in the $11\times11$ square centered on an anchor already selected, i.e., within five pixels of it in both coordinates. The anchors thus lie in separate near-optimal regions rather than next to one maximum.
  \item \emph{Partner proposals.} SAIPP-Net computes the radio maps of the anchors in one batch. Each radio map, encoded with 8 bits like the Tx1 radio maps of the Fixed-1Tx dataset, is the Tx1 input of the score map model of objective $m$, which predicts the score map of the partner sites; the $K$ highest-scoring outdoor sites other than the anchor are its partner proposals.
  \item \emph{Ranking.} SAIPP-Net computes the radio maps of the proposed sites that are not anchors, in batches of up to 64; all $kK$ anchor--partner pairs are scored under objective $m$, and the best pair is returned. With $k=K=1$, the single pair is returned without this step.
\end{enumerate}
A request therefore evaluates at most $k(K+1)$ distinct sites with SAIPP-Net. The partner step is the Fixed-1Tx score map method of Section~\ref{sec:fixed_methods} with the anchor as Tx1: its argmax for $K=1$ and its $K$-site shortlist for $K>1$. The ranking step re-ranks the shortlists of all $k$ anchors together, as the Fixed-1Tx shortlist re-ranks its $K$ sites; unlike grid search (Section~\ref{sec:grid_baseline}), \ValueField{} evaluates only the anchors and their proposed partners. We evaluate the budgets $(k,K)\in\{(1,1),(2,2),(3,5),(5,10),(10,20)\}$. Figure~\ref{fig:example_valuefield} shows the four steps on the example map of Figure~\ref{fig:example_map} for \SINRSum.

\paragraph{Value networks.} The value network is the DC-Net of the Fixed-1Tx models (Section~\ref{sec:fixed_methods}) with the city map as its only input channel and a sigmoid output (14.06\,M parameters). Its target is $V_m(t)/J^\star_m$ at the outdoor sites, which lies in $[0,1]$ and equals one at both sites of every optimal pair. Because the anchors depend only on the order of the highest-valued sites, the loss emphasizes these sites: a Huber loss~\cite{huber1964robust} over the outdoor sites, $\rho(e)=e^2/2$ for $|e|\le\delta$ and $\rho(e)=\delta\,(|e|-\delta/2)$ otherwise, where $e$ is the difference between prediction and target and $\delta=0.01$; sites with a target of at least $0.99$ have five times the weight of the others, and the loss is normalized per map and objective. One network is trained per objective. To test whether the objectives can share one network, we also train a network with four outputs, one per objective.

\paragraph{Partner models.} We use the score map models as partner models because, in Fixed-1Tx, they are more accurate on average than the heatmap and diffusion models at every measured latency (Section~\ref{sec:fixed_results} and Table~\ref{tab:runtime_learned}). The heatmap and diffusion models were not tested as partner models. For \SINRCov, \SINRSum{} and \SINRCap, the partner model is the Fixed-1Tx score map model of the same objective: with Tx1 at the anchor, its objective is the joint objective with one site fixed. These models were trained with Tx1 drawn uniformly from the interior or the frame of the region (Section~\ref{sec:dataset_generation}), whereas the anchors are near-optimal sites. We checked them on the stored conditional rows of the 6{,}000 validation maps (Section~\ref{sec:value_maps}): the best of their ten highest-scoring proposals reached 98.6--99.8\% of the anchor's value $V_m(a)$ on average, and for shortlists of 1, 2, 5, 10 and 50 proposals, anchors with $V_m(a)\ge0.98\,J^\star_m$ and uniformly drawn anchors differed by at most 0.36\,pp. The Fixed-1Tx \SNRCov{} model uses the coverage threshold of $-84$\,dBm instead of the $-88$\,dBm of joint \SNRCov{} (Table~\ref{tab:generation_configuration}). For \SNRCov, we therefore trained a score map model at $-88$\,dBm, with the architecture, script and settings of the Fixed-1Tx score map models, on the stored \SNRCov{} conditional rows (Section~\ref{sec:value_maps}): the radio map of the anchor serves as the Tx1 input and its row as the target score map.

The loss, the anchor rule, the partner models and the budgets were fixed before the test evaluation, partly on validation maps with a pilot value network trained on 10{,}000 training maps; the test maps were used only in Section~\ref{sec:value_results}.

\subsection{Grid Search Baseline}
\label{sec:grid_baseline}

A cheaper alternative to learned placement is to evaluate fewer candidate sites. Grid search divides the $150\times150$ central region into cells of $s\times s$ pixels, starting at one corner (at the opposite edges, the cells are cut off by the border), and keeps from each cell the outdoor pixel closest to the cell centre, the first in row-major order among equally close ones; cells without outdoor pixels contribute no site. The exhaustive search of Section~\ref{sec:exhaustive_implementation} is then run over these sites only: in Fixed-1Tx, every grid site is a Tx2 candidate, and in Joint-2Tx, every pair of distinct grid sites is scored, so that $n$ SAIPP-Net evaluations yield $n(n-1)/2$ candidate pairs. A stride $s$ thus keeps one site per cell that contains an outdoor pixel, at most $\lceil150/s\rceil^2$ sites, for example 431 on average for $s=7$ (Table~\ref{tab:grid}). We use odd strides. With an even stride, the cell centre lies between pixels, so that most grid sites share the same position modulo 2 in the $256\times256$ input of SAIPP-Net, and SAIPP-Net's radio map close to its transmitter, on which \SINRSum{} depends most (Section~\ref{sec:joint_obj}), varies slightly with this position: in the stored Fixed-1Tx score maps, the \SINRSum{} scores of sites at different positions modulo 2 differ by up to 0.18\,pp of the optimum on average, and grid searches with even strides lose up to 0.7\,pp on \SINRSum. For comparison, random search draws a given number of sites uniformly from the outdoor pixels and then proceeds like grid search: in Joint-2Tx, it scores all pairs of the drawn sites, and in Fixed-1Tx, all drawn sites as Tx2 candidates. With two sites, it returns a single random pair. Tables~\ref{tab:fixed_disc} (Fixed-1Tx) and~\ref{tab:joint_diagonal} (Joint-2Tx) list both searches next to the learned methods, and Tables~\ref{tab:grid_fixed} and~\ref{tab:grid} all strides.

\section{Experimental Setup}
\label{sec:setup}

\paragraph{Data.} All models of a setting use the split of Section~\ref{sec:dataset_generation}, and placement quality is reported on the 6{,}000 test maps. The runtime study uses three maps selected by their number of feasible sites (Section~\ref{sec:runtime}).

\paragraph{Training.} Table~\ref{tab:training} summarizes the training settings. The joint discriminative models (\TwinField, \SumField{} and \ObjField) use the DeepXL U-Net (about 53\,M parameters), the Fixed-1Tx heatmap and score map models and the value networks use DC-Net (about 14\,M), and all diffusion models use the diffusion U-Net of~\cite{yapar2026comcom} (63.08\,M). All models are trained on the 48{,}000 training maps with augmentation by the eight symmetries of the square (rotations by multiples of $90^\circ$ combined with reflections); \TwinDiff{} also swaps the two transmitters with probability 0.5 (Section~\ref{sec:diffusion}). All models are trained with Adam; the diffusion models and the value networks add decoupled weight decay (AdamW) of $10^{-5}$ and $10^{-4}$, the other models none, and \TwinDiff{} clips the gradient norm at 1.0. The learning rate decreases by cosine annealing over the whole training. The Stage-2 loss of \TwinField{} weights the multi-scale SSIM, total-variation and focal terms by $8.4\times10^{6}$, $10^{3}$ and $10^{7}$.

\paragraph{Checkpoint selection.} Every model is selected by its placement quality on validation maps, the quantity that this paper reports, and not by its training loss. During training, each model places transmitters on validation maps at the intervals of Table~\ref{tab:training}, and the checkpoint with the best result so far is kept. \TwinField, \SumField{} and \ObjField{} are evaluated on all 6{,}000 validation maps by the per-map normalized objective~\eqref{eq:pctgt} of their training objective, \SumField{} and \ObjField{} after HDBSCAN extraction. The value networks are evaluated on the same maps by the value $V_m(a_1)/J^\star_m$ of their first anchor, averaged over the objectives for the four-output network. \TwinDiff{} and the Fixed-1Tx models are evaluated on 1{,}000 validation maps by the summed objective value of one placement per map, divided by that of the reference deployments; the diffusion models draw one 50-step DDIM sample per map. For the Fixed-1Tx diffusion models, the best and the final weights of a 400- and an 800-epoch run are then compared once more on all 6{,}000 validation maps, with one sample per map, and the weights with the highest mean of~\eqref{eq:pctgt} are used. \TwinField{} L2 on \SINRCap{} uses its 800-epoch run, whose selected checkpoint is 0.54\,pp better on the validation maps than that of the 400-epoch run (96.37\% against 95.84\%). The $-88$\,dBm \SNRCov{} partner is trained like the Fixed-1Tx score map models, with the coverage evaluated at $-88$\,dBm; we use its checkpoint of epoch 200; its validation result has varied by less than 0.1\,pp since epoch 100 (Figure~\ref{fig:validation_curves}(h)).

\paragraph{Training budgets.} The budgets in Table~\ref{tab:training} differ between the model families because the families converge at different rates. Each family was trained until its validation curve no longer rose over the last quarter of the schedule: a model whose curve still rose was trained again from scratch with a longer schedule, up to a cap of 800 epochs set in advance. \TwinDiff{} is the exception: it already had as many optimizer steps (2.4\,M) as the 800-epoch Fixed-1Tx diffusion models and was not retrained, although three of its eight models still rose by about 0.3\,pp over the last quarter. Appendix~\ref{app:curves} shows all validation curves and what the longer schedules gained. Two cases remain. At the cap, four of the seven Fixed-1Tx diffusion models still rise by 0.22--0.64\,pp over the last quarter. The Stage-2 \TwinField{} model of \SNRCov{} rises by 0.50\,pp over the last quarter of its 400 epochs, back to the level of its best checkpoint at epoch 285. It was not trained again, because a run of 800 epochs with the Stage-2 loss would take about 18 GPU-days; its average over the four objectives would exceed that of the L2 variant only if a longer run gained more than 1.4\,pp on \SNRCov.

\begin{table}[htbp]\centering
\caption{Training settings. All models are trained with Adam, with decoupled weight decay (AdamW) where the weight decay is not zero. A range of learning rates gives the initial and final value of the cosine schedule. The epochs are followed by the number of optimizer steps. Validation: number of validation maps and interval in epochs at which placement quality is evaluated during training. Selected: epochs of the checkpoints used. \TwinField{} L2 on \SINRCap{} was also trained for 800 epochs, and this run is used (epoch 650); the Fixed-1Tx diffusion models were trained for 400 and for 800 epochs, and the four candidates of each were compared on all 6{,}000 validation maps. The \ValueField{} partners of \SINRCov, \SINRSum{} and \SINRCap{} are the Fixed-1Tx score map models of these objectives; only the \SNRCov{} partner, at the joint threshold of $-88$\,dBm, is trained separately (Section~\ref{sec:value_method}).}
\label{tab:training}
\small\setlength{\tabcolsep}{3pt}
\begin{tabular}{@{}llccccc@{}}
\toprule
Model & Learning & Weight & Batch & Epochs & Validation & Selected \\
 & rate & decay & & (steps) & & \\
\midrule
\TwinField{} (L2, Stage-2) & $10^{-2}$--0 & 0 & 16 & 400/800 (1.2/2.4\,M) & 6{,}000/5 & 285--650 \\
\SumField, \ObjField & $10^{-3}$--$10^{-6}$ & 0 & 16 & 400 (1.2\,M) & 6{,}000/10 & 240--360 \\
\TwinDiff{} ($x_0$, $\varepsilon$) & $10^{-4}$--$10^{-6}$ & $10^{-5}$ & 8 & 400 (2.4\,M) & 1{,}000/10 & 290--390 \\
Fixed-1Tx heatmap, score map & $10^{-2}$--$10^{-6}$ & 0 & 16 & 200 (0.6\,M) & 1{,}000/5 & 35--200 \\
Fixed-1Tx diffusion & $10^{-4}$--$10^{-6}$ & $10^{-5}$ & 16 & 400/800 (1.2/2.4\,M) & 1{,}000/5 & 690--800 \\
Value networks & $10^{-3}$--$10^{-6}$ & $10^{-4}$ & 16 & 400 (1.2\,M) & 6{,}000/5 & 70--170 \\
\SNRCov{} partner ($-88$\,dBm) & $10^{-2}$--$10^{-6}$ & 0 & 16 & 200 (0.6\,M) & 1{,}000/5 & 200 \\
\bottomrule
\end{tabular}
\end{table}

\paragraph{Evaluation.} Unless stated otherwise, each model is evaluated on the objective it was trained for. The tables give the mean $\pm$ the standard deviation, over the 6{,}000 test maps, of the per-map normalized objective~\eqref{eq:pctgt} (Section~\ref{sec:pctgt}), with each column normalized by the reference of the evaluated objective. Each configuration is trained once, so differences of a few tenths of a percentage point between methods should be interpreted with caution.

\paragraph{Decoding and scoring.} Every evaluated placement consists of outdoor sites. \TwinField{} and \TwinDiff{} decode each channel by its argmax over the outdoor pixels and resolve coincident maxima with the collision rule of Section~\ref{sec:diffusion}, which acts on 13 of the 48{,}000 \TwinField{} placements and on about 0.05\% of the \TwinDiff{} proposals; their placements thus consist of two distinct sites. \ValueField{} returns two distinct outdoor sites by construction, and the value maps of the test maps play no part in it. HDBSCAN extraction returns a coincident pair when it finds fewer than two clusters, for one of the 42{,}000 \SumField{} and \ObjField{} placements (\SumField, \SINRCov). Such a pair is not a feasible joint deployment; we count it as an extraction failure, keep the map in the evaluation and score the pair as two transmitters at the same site, which changes the mean of its model and objective by at most $100/6{,}000\approx0.02$\,pp. In Fixed-1Tx, the heatmap and score map models select outdoor sites, and every diffusion sample is decoded by its argmax over outdoor pixels.

A placement is scored exactly like the reference deployment of its map, so that a placement equal to the reference scores 100\%. In Joint-2Tx, both are scored with SAIPP-Net radio maps clipped to $[0,1]$, as in the search (Section~\ref{sec:exhaustive_implementation}). In Fixed-1Tx, the value of a Tx2 site is read from the score map that the search stored for the map and objective (Section~\ref{sec:stored_targets}), whose maximum is the reference value; the shortlists and the diffusion model also rank their candidates by these stored values. The timed implementations of Section~\ref{sec:runtime} rank candidates with freshly computed SAIPP-Net radio maps instead, as a deployment would, which changes the means of the heatmap and score map models by at most 0.16\,pp.

\paragraph{Runtime hardware and software.} Timing jobs use one NVIDIA Quadro RTX~6000 GPU and four allocated cores of an AMD EPYC 7262 CPU, with PyTorch~2.8.0, CUDA~12.8 and FP32 neural-network inference. Models are loaded and warmed up before the measured requests. All methods except \TwinField{} were timed in one job on one GPU, which no other compute process used during the job (Appendix~\ref{app:timing}).

\section{Results}
\label{sec:results}

The evaluation has seven parts. The Fixed-1Tx setting comes first, with its seven objectives (Section~\ref{sec:fixed_results}). All joint methods are then compared on their training objectives (Section~\ref{sec:joint_diag}), and the budgets of \TwinDiff{} and \ValueField{} and the grid stride are varied (Sections~\ref{sec:budget_scaling}--\ref{sec:grid_results}). Section~\ref{sec:objective_comparison} compares the objectives, and Section~\ref{sec:runtime} reports the time per placement. Because a per-map value cannot exceed 100\%, a method with a higher mean also varies less from map to map: for 85\% of the entries of Tables~\ref{tab:fixed_disc}--\ref{tab:value_results}, the standard deviation lies between 0.5 and 2.5 times the distance of the mean from 100\%. We therefore discuss the standard deviation only where it departs from this pattern, i.e., where a method fails badly on a few maps.

\subsection{Fixed-1Tx Results}
\label{sec:fixed_results}

In the conditional setting, one transmitter is already deployed and only the second is placed. Because a single site is chosen and the existing transmitter's radio map is supplied as input, the task is easier than joint placement, and higher $\pctgt$ values are expected. Results cover the seven objectives of Section~\ref{sec:fixed_obj}.

The heatmap model (Table~\ref{tab:fixed_disc}) reaches 97.17\% on average; a uniformly random Tx2 site reaches 66.70\% in expectation. The same table lists grid and random search for comparison (Section~\ref{sec:grid_baseline}). As for a single transmitter~\cite{yapar2026comcom}, the direct formulation is stronger: the score map model (Table~\ref{tab:fixed_disc}) surpasses the heatmap model already at $K{=}1$, i.e., without any re-ranking (98.63\%), and improves further when its top-$K$ sites are re-ranked with SAIPP-Net, to 99.25\% at $K{=}10$ and 99.79\% at $K{=}200$.

\begin{figure}[htbp]
\centering
\includegraphics[width=\textwidth]{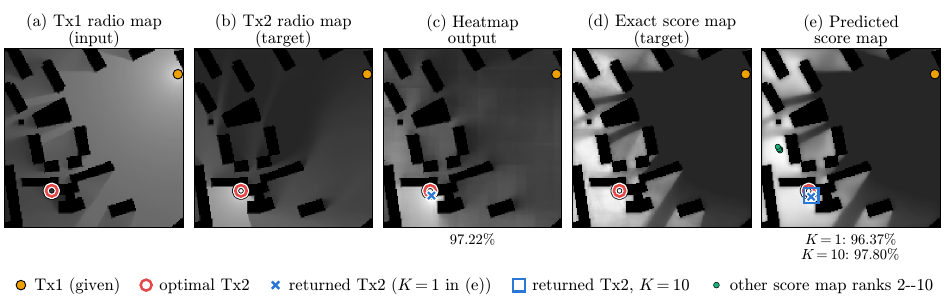}
\caption{Fixed-1Tx on map 26788 for \SINRSum{} with the Tx1 of the Fixed-1Tx dataset (yellow); rings mark the optimal Tx2 site. (a) Tx1 radio map, input of the models together with the city map. (b) Radio map of the optimal Tx2 site, the target of the heatmap model, and (c) the heatmap output, whose argmax (cross) reaches 97.22\%. (d) Exact Tx2 score map, the target of the score map model: the objective of every Tx2 site divided by its maximum, displayed from its median to 1. (e) Predicted score map with its ten highest-scoring sites: the first (cross) reaches 96.37\% ($K=1$), and the best of the ten after SAIPP-Net scoring (square, rank 4) reaches 97.80\% ($K=10$).}
\label{fig:example_fixed}
\end{figure}

Figure~\ref{fig:example_fixed} shows the heatmap and score map models for \SINRSum{} on the example map: the argmax of the heatmap output reaches 97.22\%, the first site of the score map 96.37\%, and the best of its ten highest-scoring sites 97.80\%.

\begin{table}[H]\centering
\caption{Fixed-1Tx heatmap and score map models (Section~\ref{sec:fixed_methods}): $\pctgt$. Heatmap: Tx2 pathloss target, argmax decoding. Score map: the $K$ highest-scoring sites are re-ranked with SAIPP-Net ($K{=}1$: argmax, no re-ranking). For comparison, the lower block gives grid search and random search (Section~\ref{sec:grid_baseline}), which evaluate their sites as Tx2 candidates; mean number of sites per map in parentheses. For random search, each map contributes the expected value over the random draws.}
\label{tab:fixed_disc}
\footnotesize\setlength{\tabcolsep}{2.2pt}
\begin{tabular}{l ccccccc c}
\toprule
 & \SNRCov{} & \SINRCovG{0} & \SINRCovG{5} & \SINRCovG{10} & \SINRSum{} & \SNRCap{} & \SINRCap{} & Avg.\\
\midrule
Heatmap  & \ci{97.93}{3.18} & \ci{96.90}{3.86} & \ci{95.45}{6.13} & \ci{96.24}{6.20} & \ci{95.83}{5.86} & \ci{99.53}{1.38} & \ci{98.33}{3.18} & 97.17 \\
\midrule
\multicolumn{9}{l}{\textit{Score map: the $K$ highest-scoring sites re-ranked with SAIPP-Net}} \\
$K{=}1$   & \ci{98.52}{2.09} & \ci{98.37}{2.03} & \ci{98.24}{2.04} & \ci{98.79}{1.57} & \ci{97.37}{2.75} & \ci{99.77}{0.39} & \ci{99.38}{0.84} & 98.63 \\
$K{=}5$   & \ci{98.93}{1.72} & \ci{98.80}{1.73} & \ci{98.80}{1.73} & \ci{99.28}{1.20} & \ci{98.33}{2.27} & \ci{99.87}{0.29} & \ci{99.65}{0.63} & 99.09 \\
$K{=}10$  & \ci{99.08}{1.58} & \ci{98.97}{1.61} & \ci{99.01}{1.59} & \ci{99.44}{1.10} & \ci{98.65}{2.13} & \ci{99.90}{0.27} & \ci{99.74}{0.57} & 99.25 \\
$K{=}50$  & \ci{99.43}{1.23} & \ci{99.36}{1.24} & \ci{99.44}{1.23} & \ci{99.74}{0.86} & \ci{99.24}{1.85} & \ci{99.97}{0.17} & \ci{99.89}{0.44} & 99.58 \\
$K{=}200$ & \best{\ci{99.71}{0.83}} & \best{\ci{99.68}{0.83}} & \best{\ci{99.73}{0.91}} & \best{\ci{99.91}{0.51}} & \best{\ci{99.58}{1.69}} & \best{\ci{99.99}{0.07}} & \best{\ci{99.96}{0.36}} & \best{99.79} \\
\midrule
\multicolumn{9}{l}{\textit{Search without learning: SAIPP-Net scores every site as Tx2 (Section~\ref{sec:grid_baseline})}} \\
Grid, $s{=}31$ (25)   & \ci{97.05}{4.01} & \ci{96.68}{4.04} & \ci{94.47}{5.70} & \ci{93.85}{6.80} & \ci{90.90}{11.97} & \ci{97.36}{3.67} & \ci{96.08}{4.61} & 95.20 \\
Grid, $s{=}15$ (97)   & \ci{98.64}{2.10} & \ci{98.45}{2.12} & \ci{97.49}{3.31} & \ci{97.15}{4.05} & \ci{95.30}{6.73} & \ci{99.12}{1.57} & \ci{98.40}{2.63} & 97.79 \\
Grid, $s{=}7$ (431)   & \ci{99.42}{1.04} & \ci{99.33}{1.06} & \ci{99.02}{1.52} & \ci{98.97}{1.66} & \ci{97.77}{2.74} & \ci{99.74}{0.46} & \ci{99.45}{1.00} & 99.10 \\
Grid, $s{=}5$ (766)   & \ci{99.61}{0.77} & \ci{99.55}{0.78} & \ci{99.31}{1.19} & \ci{99.30}{1.21} & \ci{98.30}{2.33} & \ci{99.84}{0.27} & \ci{99.64}{0.73} & 99.37 \\[2pt]
Random Tx2            & \ci{80.57}{13.82} & \ci{77.41}{11.97} & \ci{62.88}{7.23} & \ci{55.08}{7.68} & \ci{45.69}{19.98} & \ci{78.31}{10.28} & \ci{66.99}{6.98} & 66.70 \\
Random (100)          & \ci{98.63}{1.71} & \ci{98.42}{1.69} & \ci{96.96}{3.31} & \ci{96.45}{4.28} & \ci{94.01}{8.48} & \ci{99.13}{0.93} & \ci{97.95}{2.84} & 97.36 \\
\bottomrule
\end{tabular}
\end{table}

Table~\ref{tab:fixed_diffusion} gives the Fixed-1Tx diffusion model, which generates the radio map of the optimal Tx2 site and returns the best of $N$ samples (Section~\ref{sec:fixed_methods}). The diffusion average rises from 96.75\% at $N{=}1$ to 99.32\% at $N{=}10$ and 99.82\% at $N{=}100$; $N{=}10$ captures 84\% of the improvement from $N{=}1$ to $N{=}100$. A single sample stays below the heatmap model (96.75\% vs.\ 97.17\%), but from $N{=}5$ on, the diffusion average exceeds it (98.98\% at $N{=}5$). With ten candidates, diffusion is slightly ahead of the score map shortlist (99.32\% vs.\ 99.25\% at $K{=}10$) but takes about 45 times longer (Section~\ref{sec:runtime}). With 50 candidates, it is ahead (99.73\% vs.\ 99.58\%), and at the largest budgets the two are on par (99.82\% at $N{=}100$, 99.79\% at $K{=}200$).

\begin{table}[H]\centering
\caption{Fixed-1Tx diffusion model (Section~\ref{sec:fixed_methods}): $\pctgt$ versus the number of samples $N$. The model generates the radio map of the optimal Tx2 site, the target of the heatmap model; each sample gives the site of its argmax over the outdoor pixels, and the best of the $N$ sites is returned. Grid and random search: Table~\ref{tab:fixed_disc}.}
\label{tab:fixed_diffusion}
\footnotesize\setlength{\tabcolsep}{3pt}
\begin{tabular}{l ccccccc c}
\toprule
$N$ & \SNRCov{} & \SINRCovG{0} & \SINRCovG{5} & \SINRCovG{10} & \SINRSum{} & \SNRCap{} & \SINRCap{} & Avg.\\
\midrule
1   & \ci{97.27}{4.37} & \ci{96.59}{4.37} & \ci{95.77}{5.74} & \ci{95.75}{8.52} & \ci{93.89}{8.61} & \ci{99.53}{1.60} & \ci{98.49}{3.62} & 96.75 \\
5   & \ci{99.12}{1.40} & \ci{98.89}{1.51} & \ci{98.72}{1.82} & \ci{98.97}{1.93} & \ci{97.69}{3.02} & \ci{99.88}{0.27} & \ci{99.61}{1.06} & 98.98 \\
10  & \ci{99.42}{0.99} & \ci{99.27}{1.07} & \ci{99.18}{1.32} & \ci{99.37}{1.40} & \ci{98.31}{2.43} & \ci{99.93}{0.17} & \ci{99.75}{0.90} & 99.32 \\
20  & \ci{99.61}{0.71} & \ci{99.51}{0.78} & \ci{99.46}{1.06} & \ci{99.59}{1.14} & \ci{98.77}{2.12} & \ci{99.96}{0.12} & \ci{99.84}{0.81} & 99.54 \\
50  & \ci{99.77}{0.51} & \ci{99.71}{0.52} & \ci{99.70}{0.83} & \ci{99.78}{0.95} & \ci{99.23}{1.77} & \ci{99.98}{0.07} & \ci{99.92}{0.74} & 99.73 \\
100 & \best{\ci{99.85}{0.37}} & \best{\ci{99.81}{0.39}} & \best{\ci{99.81}{0.59}} & \best{\ci{99.86}{0.84}} & \best{\ci{99.47}{1.59}} & \best{\ci{99.99}{0.06}} & \best{\ci{99.95}{0.65}} & \best{99.82} \\
\bottomrule
\end{tabular}
\\[4pt]
\begin{minipage}{\textwidth}\footnotesize
Each sample is decoded by its argmax over outdoor pixels; candidates are ranked and scored with the stored Tx2 score maps (Section~\ref{sec:setup}).
\end{minipage}
\end{table}

Grid search, which scores every grid site as Tx2 (Section~\ref{sec:grid_baseline}), gives 95.20\% on average with the 25 sites of the coarsest grid ($s=31$) and 99.37\% with the 766 sites of $s=5$ (Table~\ref{tab:grid_fixed}). Its loss grows with the stride on every objective and is largest on \SINRSum{} (98.30\% at $s=5$, 90.90\% at $s=31$). A regular grid is better than the same number of random sites: the 97 sites of $s=15$ give 97.79\%, and the best of 100 random sites gives 97.36\% in expectation. Section~\ref{sec:runtime} compares the learned methods with grid searches of similar latency.

\begin{table}[htbp]\centering
\caption{Fixed-1Tx grid search: $\pctgt$, mean over the 6{,}000 test maps. One site per $s\times s$ cell (Section~\ref{sec:grid_baseline}), every grid site scored as Tx2. Sites: mean number per map. Table~\ref{tab:fixed_disc} gives four of the strides with standard deviations, and Table~\ref{tab:runtime_learned} the times of $s=15$ and 5.}
\label{tab:grid_fixed}
\footnotesize\setlength{\tabcolsep}{3pt}
\begin{tabular}{rr ccccccc c}
\toprule
$s$ & Sites & \SNRCov{} & \SINRCovG{0} & \SINRCovG{5} & \SINRCovG{10} & \SINRSum{} & \SNRCap{} & \SINRCap{} & Avg.\\
\midrule
5  & 766 & 99.61 & 99.55 & 99.31 & 99.30 & 98.30 & 99.84 & 99.64 & 99.37 \\
7  & 431 & 99.42 & 99.33 & 99.02 & 98.97 & 97.77 & 99.74 & 99.45 & 99.10 \\
9  & 267 & 99.22 & 99.12 & 98.66 & 98.56 & 97.13 & 99.61 & 99.23 & 98.79 \\
11 & 186 & 99.04 & 98.90 & 98.34 & 98.17 & 96.61 & 99.48 & 99.02 & 98.51 \\
13 & 138 & 98.84 & 98.68 & 97.97 & 97.76 & 96.21 & 99.30 & 98.76 & 98.22 \\
15 & 97  & 98.64 & 98.45 & 97.49 & 97.15 & 95.30 & 99.12 & 98.40 & 97.79 \\
17 & 79  & 98.43 & 98.24 & 97.12 & 96.79 & 94.87 & 98.92 & 98.14 & 97.50 \\
21 & 62  & 98.14 & 97.91 & 96.64 & 96.08 & 94.12 & 98.49 & 97.66 & 97.00 \\
25 & 36  & 97.60 & 97.30 & 95.44 & 94.45 & 92.10 & 98.01 & 96.80 & 95.96 \\
31 & 25  & 97.05 & 96.68 & 94.47 & 93.85 & 90.90 & 97.36 & 96.08 & 95.20 \\
\bottomrule
\end{tabular}
\end{table}

\subsection{Joint-2Tx: Overview of the Methods}
\label{sec:joint_diag}

\begin{table}[H]\centering
\caption{Joint-2Tx: $\pctgt$ of the methods of Section~\ref{sec:methods}, each model on the objective it was trained for.}
\label{tab:joint_diagonal}
\footnotesize\setlength{\tabcolsep}{4pt}
\begin{tabular}{l cccc c}
\toprule
Method & \SNRCov & \SINRCov & \SINRSum & \SINRCap & Avg.\\
\midrule
\multicolumn{6}{l}{\textit{Discriminative single-proposal methods (no propagation model evaluation)}} \\
\TwinField{} (L2 loss)        & \ci{97.12}{4.08} & \ci{95.03}{5.05} & \ci{88.31}{12.46} & \ci{96.54}{4.80} & 94.25 \\
\TwinField{} (Stage-2 loss)   & \ci{96.20}{7.28} & \ci{95.20}{6.25} & \ci{87.08}{18.92} & \ci{97.12}{6.83} & 93.90 \\
\ObjField{} + HDBSCAN         & --- & \ci{94.76}{7.32} & \ci{88.08}{16.72} & \ci{96.94}{7.35} & --- \\
\SumField{} + HDBSCAN         & \ci{96.66}{5.44} & \ci{93.32}{11.22} & \ci{85.76}{20.86} & \ci{96.00}{9.90} & 92.93 \\
\midrule
\multicolumn{6}{l}{\textit{Check: HDBSCAN on the exact targets (input contains the solution)}} \\
Exact \ObjField{} target + HDBSCAN & --- & \ci{99.58}{2.40} & \ci{99.76}{3.54} & \ci{99.18}{5.56} & --- \\
Exact \SumField{} target + HDBSCAN & \ci{99.86}{1.09} & \ci{98.77}{7.06} & \ci{98.60}{10.64} & \ci{99.10}{6.15} & 99.08 \\
\midrule
\multicolumn{6}{l}{\textit{\TwinDiff{} ($N$ candidates, SAIPP-Net selection)}} \\
$x_0$, $N{=}1$        & \ci{95.88}{5.44} & \ci{92.73}{8.63} & \ci{89.40}{8.99} & \ci{96.74}{4.66} & 93.69 \\
$x_0$, $N{=}10$       & \ci{98.80}{1.65} & \ci{97.76}{2.36} & \ci{95.38}{3.30} & \ci{98.88}{2.05} & 97.71 \\
$x_0$, $N{=}100$      & \ci{99.44}{0.83} & \ci{98.95}{1.21} & \ci{97.26}{2.45} & \ci{99.43}{1.52} & 98.77 \\[2pt]
$\varepsilon$, $N{=}1$   & \ci{94.32}{7.32} & \ci{89.92}{9.50} & \ci{85.08}{13.65} & \ci{93.75}{8.02} & 90.77 \\
$\varepsilon$, $N{=}10$  & \ci{98.40}{2.14} & \ci{97.07}{2.92} & \ci{94.57}{3.61}  & \ci{98.73}{2.09} & 97.19 \\
$\varepsilon$, $N{=}100$ & \ci{99.35}{0.93} & \ci{98.74}{1.38} & \ci{97.03}{1.61} & \ci{99.59}{0.98} & 98.68 \\
\midrule
\multicolumn{6}{l}{\textit{\ValueField{} (per-objective networks; $k$ anchors, $K$ partner proposals each)}} \\
$k{=}1$, $K{=}1$ & \ci{98.29}{2.14} & \ci{97.61}{2.37} & \ci{95.38}{2.68} & \ci{98.94}{1.40} & 97.56 \\
$k{=}5$, $K{=}10$ & \ci{99.16}{1.27} & \ci{98.79}{1.43} & \ci{97.51}{1.71} & \ci{99.64}{0.60} & 98.78 \\
$k{=}10$, $K{=}20$ & \ci{99.36}{1.03} & \ci{99.09}{1.16} & \ci{98.02}{1.51} & \ci{99.75}{0.48} & 99.06 \\
\midrule
\multicolumn{6}{l}{\textit{Search without learning: SAIPP-Net scores all pairs of the sites (Section~\ref{sec:grid_baseline})}} \\
Grid, $s{=}31$ (25)           & \ci{97.49}{3.56} & \ci{96.00}{4.34} & \ci{90.68}{8.90} & \ci{93.74}{6.05} & 94.48 \\
Grid, $s{=}15$ (97)           & \ci{98.84}{1.80} & \ci{98.13}{2.21} & \ci{94.70}{4.66} & \ci{97.41}{3.81} & 97.27 \\
Grid, $s{=}7$ (431)           & \ci{99.52}{0.80} & \ci{99.20}{1.05} & \ci{97.23}{1.95} & \ci{99.18}{1.54} & 98.78 \\
Grid, $s{=}5$ (766)           & \ci{99.67}{0.59} & \ci{99.46}{0.71} & \ci{97.87}{1.62} & \ci{99.42}{1.39} & 99.11 \\[2pt]
Random pair                   & \ci{82.34}{18.66} & \ci{73.60}{20.30} & \ci{36.81}{31.33} & \ci{56.98}{19.55} & 62.43 \\
Random (100)                  & \ci{98.84}{1.83} & \ci{98.09}{2.27} & \ci{94.20}{6.43} & \ci{96.43}{5.32} & 96.89 \\
\bottomrule
\end{tabular}
\\[4pt]
{\footnotesize \SumField, \ObjField{} and their checks use the HDBSCAN settings of Section~\ref{sec:hdbscan}. \ObjField{} has no \SNRCov{} variant; its average over the other three objectives is 93.26, that of its check 99.51. Over the same three objectives, \TwinField{} averages 93.29 (L2) and 93.13 (Stage-2), and \SumField{} 91.69.
Search rows: mean number of sites per map in parentheses. See Table~\ref{tab:diffusion_scaling} for all \TwinDiff{} budgets, Table~\ref{tab:value_results} for all \ValueField{} budgets and Table~\ref{tab:grid} for all strides.}
\end{table}

Table~\ref{tab:joint_diagonal} gives an overview of the joint methods on their training objectives, each at representative budgets, together with grid and random search; Sections~\ref{sec:budget_scaling}--\ref{sec:grid_results} vary the budgets of \TwinDiff{} and \ValueField{} and the grid stride. For reference, one uniformly random pair reaches 62.43\% on average and only 36.81\% on \SINRSum; a single forward pass of \TwinField{} (94.25\%) thus closes most of the gap between a random and an optimal deployment. Among the discriminative methods, which return a placement without evaluating the propagation model, \TwinField{} is strongest, with averages of 94.25\% (L2 loss) and 93.90\% (Stage-2 loss), ahead of HDBSCAN extraction from a single predicted map (\SumField: 92.93\%). On the three objectives of \ObjField, however, extraction from the predicted objective map is level with \TwinField: \ObjField{} averages 93.26\%, the two \TwinField{} variants 93.29\% and 93.13\%; \ObjField{} is below both on \SINRCov{} and between them on \SINRSum{} and \SINRCap. A single \TwinDiff{} sample needs no propagation model evaluation either, but it takes about 49 times as long as \TwinField{} (50 denoising steps; Section~\ref{sec:runtime}) and is below it on average (Section~\ref{sec:budget_scaling}). \ValueField{} with $k=K=1$ also returns a single placement, but it evaluates the radio map of its anchor and reaches 97.56\% (Section~\ref{sec:value_results}). The L2 variant of \TwinField{} is 0.35\,pp better on average than the Stage-2 variant and has smaller standard deviations on all four objectives; those of the Stage-2 variant are 1.2--1.8 times as large. \SINRSum{} has the lowest $\pctgt$ for every single-proposal method, in line with the larger cost of location errors under this objective (Section~\ref{sec:sensitivity}); Section~\ref{sec:objective_comparison} compares the objectives relative to a random placement.

To see how much of the loss of \SumField{} and \ObjField{} is due to the extraction, we applied the HDBSCAN extraction with the setting of each model (Section~\ref{sec:hdbscan}) to its exact target, the combined pathloss map or the SINR or capacity map of the reference pair. It reaches 98.60--99.86\% on the \SumField{} targets and 99.18--99.76\% on the \ObjField{} targets (Table~\ref{tab:joint_diagonal}), so the extraction loses little when the map is exact, and most of the 3.10--12.84\,pp and 2.23--11.69\,pp by which the two models fall below these checks comes from the prediction of the map. Even with the exact target, the extraction fails badly on a few maps: with the \SumField{} targets, 43, 73 and 62 of the 6{,}000 maps fall below 50\% on \SINRCov, \SINRSum{} and \SINRCap{} (none on \SNRCov), and with the \ObjField{} targets 1, 9 and 55, which explains the large standard deviations of these rows.

Predicting the objective map (\ObjField) instead of the combined pathloss (\SumField) improves \SINRCov{} by 1.44\,pp, \SINRSum{} by 2.32\,pp and \SINRCap{} by 0.95\,pp, although for \SINRCov{} and \SINRSum{} the two targets differ mainly near the cell boundary (Section~\ref{sec:stored_targets}). This is, however, where the extraction has to separate the two transmitters, and the difference matters when they are close. In the quarter of the test maps whose optimal sites are closest, up to about 67 pixels apart for \SINRCov{} and 88 for \SINRSum, the extraction with the settings of \SumField{} reaches 95.53\% and 95.23\% on the exact combined maps, against 98.81\% and 99.79\% on the exact SINR maps with those of \ObjField; on the other maps, both targets reach 99.7--99.9\%. For \SINRSum, most of this loss is due to the lower threshold of \SumField: with $(90,5)$, the extraction reaches 98.97\% on these combined maps. On \SINRCov, the predictions follow the same pattern: \ObjField{} leads by 4.57\,pp on the closest quarter (94.73\% against 90.16\%) and by 0.39\,pp on the other maps, so that four fifths of its lead come from the closest quarter. On \SINRSum, it leads by 3.34\,pp on the closest quarter and by 1.98\,pp on the others, where the exact targets are extracted equally well; most of this lead thus comes from the predicted maps, not from the targets. On \SINRCap, the capacity and combined targets are extracted equally well at every distance between the optimal sites, and \ObjField{} leads by 0.27\,pp on the closest quarter and by 1.17\,pp on the others. Each model was trained once, so we cannot tell whether a second training run would reproduce the part of the lead that the targets do not explain.

\begin{figure}[htbp]
\centering
\includegraphics[width=\textwidth]{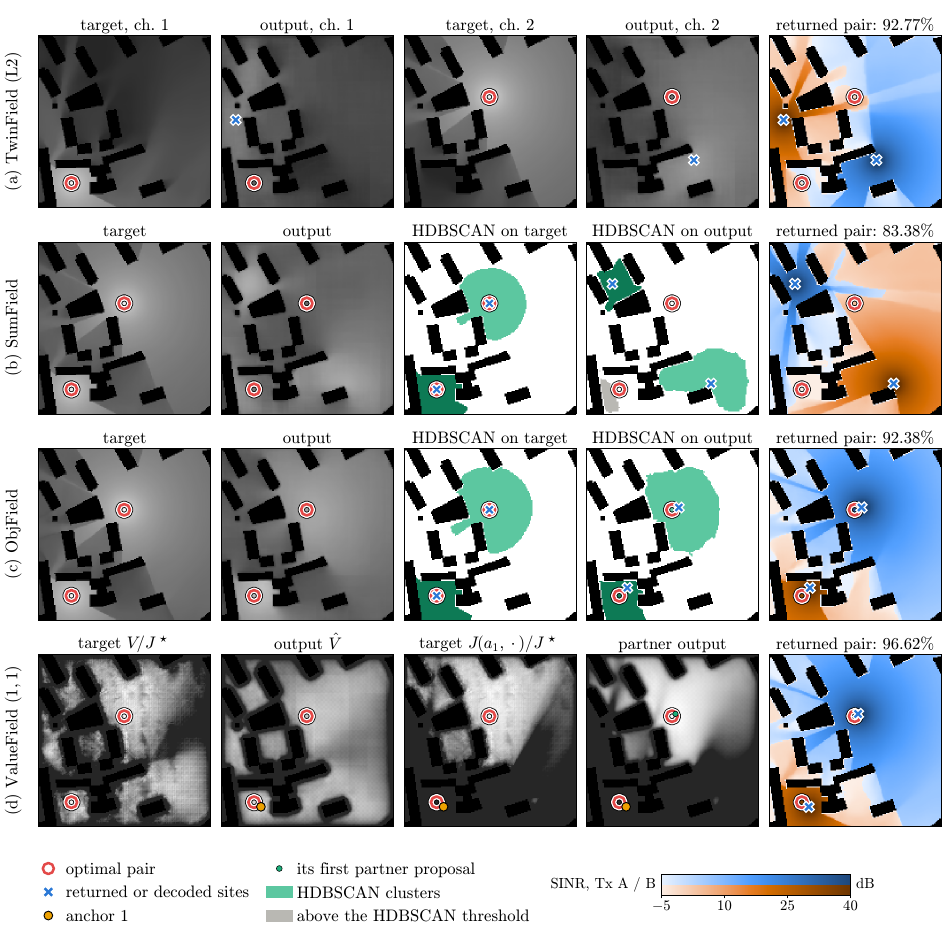}
\caption{Single-proposal joint methods on map 26788 for \SINRSum{}, one row per method; every network output is shown next to its target, and rings mark the optimal pair. (a) \TwinField{} (L2): for each channel, its target, the radio map of the optimal site that the symmetric loss assigns to it, and the channel with its argmax over the outdoor pixels (cross); all displayed from 0 to 1. (b) \SumField{} and (c) \ObjField{}: the target, i.e., the combined pathloss and the SINR map of the optimal pair as 8-bit images (they nearly coincide; Section~\ref{sec:stored_targets}), the predicted map, both from 0 to 1, and the HDBSCAN extraction of the target and of the prediction with the model's setting, $(80,5)$ and $(75,5)$ (Section~\ref{sec:hdbscan}): pixels above the threshold (gray), the two clusters with the largest summed value (green) and their maxima (crosses). On the targets, the extraction returns the optimal pair. (d) \ValueField{} with $(k,K)=(1,1)$: the exact value map $V/J^\star$, the target of the value network, and its prediction with anchor 1 (yellow), both from 0.9 to 1; the exact objective $J(a_1,\cdot)/J^\star$ of every partner of anchor 1, which the target of the partner model equals up to a constant factor, and the output of the partner model with its first proposal (green), both from their median over the outdoor sites to their maximum. Right: SINR induced by the returned pair, coloured as in Figure~\ref{fig:example_map}(i), and its $\pctgt$.}
\label{fig:example_single}
\end{figure}

\begin{figure}[htbp]
\centering
\includegraphics[width=\textwidth]{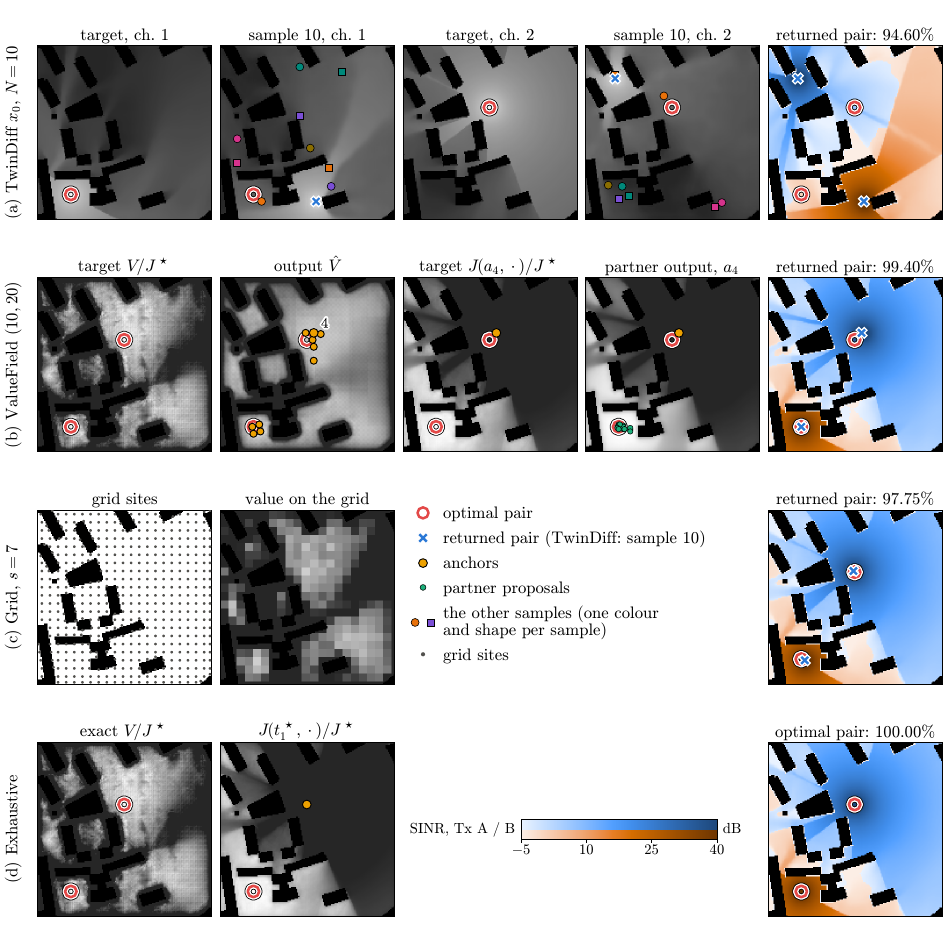}
\caption{Joint methods that rank candidates with SAIPP-Net, on map 26788 for \SINRSum{}, one row per method, displayed as in Figure~\ref{fig:example_single}. (a) \TwinDiff{}-$x_0$ with $N=10$: the targets of the two channels and the channels of the returned sample, the tenth drawn, with their argmaxes (crosses); the decoded sites of the other nine samples are marked with one colour and shape per sample, channel~1 in the second and channel~2 in the fourth panel. SAIPP-Net scores the ten pairs and returns the best. (b) \ValueField{} with $(k,K)=(10,20)$: the exact value map (target) and the predicted value map with the ten anchors; of the 200 anchor--partner pairs that SAIPP-Net scores, anchor~4 with its tenth proposal is the best and is returned. Third and fourth panels: the exact objective of every partner of anchor~4, and the output of the partner model for anchor~4 with its 20 proposals. (c) Grid search with stride 7 (Section~\ref{sec:grid_baseline}): its 466 sites, and the value map restricted to the grid, in which each $7\times7$ cell shows the best objective value, divided by $J^\star$, of the pairs of grid sites that contain its site; SAIPP-Net scores all pairs of these sites and returns the best. (d) Exhaustive search over all 18{,}422 sites: the exact value map and the objective $J(t^\star_1,\cdot)/J^\star$ of every partner of the first optimal site (yellow), which is maximal at the second. Right: SINR induced by the returned pair and its $\pctgt$.}
\label{fig:example_ranking}
\end{figure}

Figures~\ref{fig:example_single} and~\ref{fig:example_ranking} show the joint methods for \SINRSum{} on the example map, each network output next to its target. The single-proposal methods \TwinField{} (L2), \SumField{} and \ObjField{} reach 92.77\%, 83.38\% and 92.38\%, and \ValueField{} with $(k,K)=(1,1)$ 96.62\%. The two \TwinField{} channels are smooth, with maxima of 0.43 and 0.53, whereas their targets are close to 1 at the transmitter, and their argmaxes lie 57 and 58 pixels from the optimal sites to which the loss assigns them. HDBSCAN recovers the optimal pair from the exact \SumField{} and \ObjField{} targets. The \ObjField{} prediction yields two clusters around the optimal sites, with maxima 6 and 10 pixels from them; the \SumField{} prediction is brightest in two regions away from them, whose clusters are the largest, and the cluster near an optimal site is only the third. Among the methods that rank candidates, \TwinDiff{}-$x_0$ with $N{=}10$ reaches 94.60\% and grid search with stride 7 97.75\% with 466 sites. \ValueField{} with $(10,20)$ reaches 99.40\%: it returns anchor~4 with its tenth proposal, which is the second optimal site itself, and the remaining 0.60\,pp are due to anchor~4, 8.5 pixels from the first optimal site. Anchor~3, one pixel from the second optimal site, is worth less (99.37\%): under \SINRSum, moving a transmitter by one pixel changes the receivers right next to it, which carry most of the objective (Section~\ref{sec:joint_obj}). Given anchor~4, the partner model places all 20 proposals within ten pixels of the second optimal site.

\subsection{Joint-2Tx: Diffusion Sample Budget}
\label{sec:budget_scaling}

Table~\ref{tab:diffusion_scaling} gives \TwinDiff{} for all evaluated budgets.

\begin{table}[H]\centering
\caption{\TwinDiff{} (Section~\ref{sec:diffusion}): $\pctgt$ versus the number of candidates $N$. Both parameterizations use 50-step DDIM sampling and SAIPP-Net selection of the best candidate under the training objective.}
\label{tab:diffusion_scaling}
\footnotesize\setlength{\tabcolsep}{3pt}
\begin{tabular}{ll cccc c}
\toprule
Type & $N$ & \SNRCov{} & \SINRCov{} & \SINRSum{} & \SINRCap{} & Avg.\\
\midrule
\multirow{6}{*}{$x_0$}
& 1   & \ci{95.88}{5.44} & \ci{92.73}{8.63} & \ci{89.40}{8.99} & \ci{96.74}{4.66} & 93.69 \\
& 5   & \ci{98.38}{2.16} & \ci{97.07}{3.02} & \ci{94.39}{4.30} & \ci{98.56}{2.41} & 97.10 \\
& 10  & \ci{98.80}{1.65} & \ci{97.76}{2.36} & \ci{95.38}{3.30} & \ci{98.88}{2.05} & 97.71 \\
& 25  & \ci{99.14}{1.22} & \ci{98.38}{1.78} & \ci{96.29}{2.83} & \ci{99.16}{1.79} & 98.24 \\
& 50  & \ci{99.32}{1.00} & \ci{98.70}{1.44} & \ci{96.81}{2.66} & \ci{99.31}{1.63} & 98.54 \\
& 100 & \ci{99.44}{0.83} & \ci{98.95}{1.21} & \ci{97.26}{2.45} & \ci{99.43}{1.52} & 98.77 \\
\midrule
\multirow{6}{*}{$\varepsilon$}
& 1   & \ci{94.32}{7.32} & \ci{89.92}{9.50} & \ci{85.08}{13.65} & \ci{93.75}{8.02} & 90.77 \\
& 5   & \ci{97.76}{3.00} & \ci{96.02}{3.82} & \ci{93.16}{4.95} & \ci{98.12}{2.87} & 96.27 \\
& 10  & \ci{98.40}{2.14} & \ci{97.07}{2.92} & \ci{94.57}{3.61} & \ci{98.73}{2.09} & 97.19 \\
& 25  & \ci{98.92}{1.47} & \ci{97.94}{2.14} & \ci{95.81}{2.43} & \ci{99.20}{1.48} & 97.97 \\
& 50  & \ci{99.17}{1.15} & \ci{98.39}{1.70} & \ci{96.50}{1.88} & \ci{99.42}{1.19} & 98.37 \\
& 100 & \ci{99.35}{0.93} & \ci{98.74}{1.38} & \ci{97.03}{1.61} & \ci{99.59}{0.98} & 98.68 \\
\bottomrule
\end{tabular}
\\[4pt]
{\footnotesize $x_0$ has the higher average at every $N$; the gap is largest at $N{=}1$ (93.69 vs.\ 90.77).}
\end{table}

\TwinDiff{} narrows the gap to the reference. With a single sample, both parameterizations stay below \TwinField{} (94.25\%): $x_0$-prediction by 0.56\,pp (93.69\%) and $\varepsilon$-prediction by 3.48\,pp (90.77\%); the timed models take about 0.42\,s per map at $N{=}1$, about 49 times longer than \TwinField{} (Section~\ref{sec:runtime}). With $N{=}10$ candidates, the averages rise to 97.71\% ($x_0$) and 97.19\% ($\varepsilon$), and both timed implementations need about 2.7\,s per map. At $N{=}100$, $x_0$-prediction reaches 98.77\% on average and 97.26--99.44\% per objective ($\varepsilon$: 98.68\% and 97.03--99.59\%); \SINRSum{} remains the objective with the lowest $\pctgt$.

$x_0$-prediction is better than $\varepsilon$-prediction at every budget on \SNRCov{}, \SINRCov{} and \SINRSum{}; on \SINRCap{}, $\varepsilon$ leads from $N{=}25$ on, by at most 0.16\,pp. Gains diminish quickly with $N$. Of the improvement in average $\pctgt$ from $N{=}1$ to $N{=}100$, $N{=}10$ already captures about 80\% (76--85\% per objective) and $N{=}25$ about 90\% (88--93\%). For both timed implementations, these budgets cost about 12\% and 26--27\% of the $N{=}100$ latency (Table~\ref{tab:runtime_learned}). Each additional percentage point of average $\pctgt$ costs about 0.6\,s ($x_0$) or 0.4\,s ($\varepsilon$) up to $N{=}10$, about 6 or 4\,s between $N{=}10$ and $N{=}25$, and about 30 or 23\,s between $N{=}25$ and $N{=}100$. Among the diffusion budgets, $N{=}10$ is therefore the practical operating point when a latency of seconds is acceptable; Section~\ref{sec:runtime} compares it with grid search.

\subsection{Joint-2Tx: Value Maps with Partner Proposals}
\label{sec:value_results}

Table~\ref{tab:value_results} reports \ValueField{} on its training objectives for the five budgets, with the per-objective value networks and with the four-output network. The last column isolates the anchors: it gives the value of the best of the $k$ anchors relative to the optimum, $\max_a V_m(a)/J^\star_m$ from the value maps of the test maps, i.e., the quality that exact partner proposals would reach.

\begin{table}[H]\centering
\caption{\ValueField{} (Section~\ref{sec:value_method}) with $k$ anchors and $K$ partner proposals per anchor: $\pctgt$. Sites: mean number of distinct sites evaluated with SAIPP-Net per request. Anchors: mean of $\max_a V_m(a)/J^\star_m$ over the $k$ anchors (\%), averaged over the objectives, i.e., the $\pctgt$ that exact partner proposals would reach. Reference rows: a site drawn uniformly at random from the candidate sites, and the first anchor of the per-objective value networks, each with its best partner; the objective columns give the mean of $V_m(a)/J^\star_m$ (\%).}
\label{tab:value_results}
\footnotesize\setlength{\tabcolsep}{3.5pt}
\begin{tabular}{ll ccccc cc}
\toprule
Network & $(k,K)$ & \SNRCov & \SINRCov & \SINRSum & \SINRCap & Avg. & Sites & Anchors \\
\midrule
\multirow{5}{*}{Per objective} & $(1,1)$ & \ci{98.29}{2.14} & \ci{97.61}{2.37} & \ci{95.38}{2.68} & \ci{98.94}{1.40} & 97.56 & 1 & 98.85 \\
 & $(2,2)$ & \ci{98.70}{1.75} & \ci{98.16}{1.95} & \ci{96.32}{2.24} & \ci{99.29}{0.89} & 98.12 & 5.2 & 99.12 \\
 & $(3,5)$ & \ci{98.97}{1.47} & \ci{98.50}{1.68} & \ci{96.98}{1.98} & \ci{99.50}{0.70} & 98.49 & 13.2 & 99.24 \\
 & $(5,10)$ & \ci{99.16}{1.27} & \ci{98.79}{1.43} & \ci{97.51}{1.71} & \ci{99.64}{0.60} & 98.78 & 32.0 & 99.36 \\
 & $(10,20)$ & \ci{99.36}{1.03} & \ci{99.09}{1.16} & \ci{98.02}{1.51} & \ci{99.75}{0.48} & 99.06 & 86.0 & 99.50 \\
\midrule
\multirow{5}{*}{Four outputs} & $(1,1)$ & \ci{98.20}{2.22} & \ci{97.48}{2.49} & \ci{95.26}{2.76} & \ci{98.85}{1.32} & 97.45 & 1 & 98.76 \\
 & $(2,2)$ & \ci{98.63}{1.83} & \ci{98.07}{2.02} & \ci{96.22}{2.30} & \ci{99.23}{0.97} & 98.04 & 5.2 & 99.04 \\
 & $(3,5)$ & \ci{98.88}{1.58} & \ci{98.42}{1.76} & \ci{96.90}{2.03} & \ci{99.45}{0.76} & 98.41 & 13.1 & 99.17 \\
 & $(5,10)$ & \ci{99.09}{1.38} & \ci{98.73}{1.51} & \ci{97.42}{1.73} & \ci{99.60}{0.63} & 98.71 & 31.6 & 99.30 \\
 & $(10,20)$ & \ci{99.31}{1.12} & \ci{99.06}{1.19} & \ci{97.93}{1.52} & \ci{99.73}{0.49} & 99.01 & 85.6 & 99.45 \\
\midrule
\multicolumn{9}{@{}l}{\textit{Reference: one site with its best partner (exact partner; means only)}} \\
\multicolumn{2}{@{}l}{Random site} & 95.85 & 93.23 & 87.62 & 86.88 & 90.90 & --- & 90.90 \\
\multicolumn{2}{@{}l}{First anchor (per objective)} & 99.32 & 98.91 & 97.56 & 99.63 & 98.85 & --- & 98.85 \\
\bottomrule
\end{tabular}
\end{table}

With one anchor and one partner proposal, \ValueField{} reaches 97.56\% on average, from 95.38\% on \SINRSum{} to 98.94\% on \SINRCap, with a single SAIPP-Net evaluation: the radio map of the anchor, which the partner model takes as its Tx1 input. Every larger budget raises every per-objective mean, and the average grows to 98.12, 98.49, 98.78 and 99.06\%. From $(1,1)$ to $(10,20)$, \SINRSum, on which the single pair is weakest, gains most (2.64\,pp) and \SINRCap{} least (0.81\,pp). The number of evaluated sites grows more slowly than its bound $k(K+1)$, because the partner proposals of different anchors overlap: at $k=10$, $K=20$, a request evaluates 86.0 distinct sites on average instead of up to 210.

The last column separates the two sources of loss. At $k=K=1$, the anchor is worth 98.85\% of the optimum on average, i.e., paired with its best partner it would reach 98.85\%: the anchor thus costs 1.15\,pp, and the proposed partner another 1.29\,pp. The reference rows of Table~\ref{tab:value_results} show what the value network contributes. A site drawn uniformly at random from the candidate sites, paired with its best partner, reaches 90.90\% on average (86.88--95.85\% per objective), against 98.85\% (97.56--99.63\%) for the first anchor of the value network. Of the gap between a random site and an optimal one, the first anchor thus closes 80--97\% per objective, most on \SINRCap. With more anchors, the best anchor is worth 99.50\% at $k=10$, and with more proposals per anchor, the returned pair comes within 0.44\,pp of it. At every budget, the two losses are of similar size, and exact partner proposals would close about half of the remaining gap.

A single network with four outputs is almost as good as the four per-objective networks. Its average is about 0.1\,pp lower at $k=K=1$ and about 0.05\,pp lower at $k=10$, $K=20$, and its per-objective means are lower by at most 0.13\,pp. Since both use the same partner models, the difference arises in the anchors: at $k=K=1$, the anchor column is 0.09\,pp lower. One value network can thus serve all four objectives.

With fewer SAIPP-Net evaluations than \TwinDiff, \ValueField{} reaches higher quality. With $k=3$, $K=5$, it evaluates 13.2 distinct sites on average (8--18 on the three timing maps of Section~\ref{sec:runtime}) and reaches 98.49\%, 0.78\,pp more than \TwinDiff{} with $x_0$-prediction and $N{=}10$, which evaluates 17--20 sites on the same maps. With $k=10$, $K=20$, it evaluates 86.0 sites (43--130 on the timing maps) and reaches 99.06\%, 0.29\,pp more than \TwinDiff{} with $N{=}100$ (91--186 sites). The advantage comes mainly from \SINRSum{} (98.02\% versus 97.26\%); on \SNRCov, \TwinDiff{} is 0.08\,pp better. Already the single pair of $k=K=1$ comes within 0.15\,pp of \TwinDiff{} with $N{=}10$. Because \ValueField{} draws no samples, it is 31--102 times faster than \TwinDiff{} in these comparisons (Section~\ref{sec:runtime}).

\subsection{Joint-2Tx: Grid Search Baseline}
\label{sec:grid_results}

Table~\ref{tab:grid} lists the placement quality of grid search on the 6{,}000 test maps, and Table~\ref{tab:joint_diagonal} gives four of the strides with standard deviations. The 25 sites of the coarsest grid ($s=31$) give 94.48\% on average, more than \TwinField, and the 766 sites of $s=5$ give 99.11\%. The loss grows with the stride on every objective and is largest on \SINRSum{} (97.87\% at $s=5$, 90.68\% at $s=31$), the objective that is also most sensitive to transmitter displacement (Section~\ref{sec:sensitivity}) and on which every learned joint method has its lowest $\pctgt$ (Table~\ref{tab:joint_diagonal}). A regular grid is better than the same number of random sites: all pairs among the 97 sites of $s=15$ give 97.27\%, and all pairs among about 100 random sites 96.89\%. Scoring every pair of its sites is what makes the joint grid search strong: one hundred uniformly random pairs, each scored on its own, reach only 93.80\% (ten pairs 86.06\%, a single pair 62.43\%), whereas all pairs among the same sites, 199 distinct sites on average, reach 97.80\%.

\begin{table}[htbp]\centering
\caption{Joint-2Tx grid search: $\pctgt$, mean over the 6{,}000 test maps. One site per $s\times s$ cell (Section~\ref{sec:grid_baseline}), all pairs of grid sites scored. Sites: mean number per map. Table~\ref{tab:joint_diagonal} gives four of the strides with standard deviations, and Table~\ref{tab:runtime_learned} their times.}
\label{tab:grid}
\footnotesize\setlength{\tabcolsep}{4pt}
\begin{tabular}{rr ccccc}
\toprule
$s$ & Sites & \SNRCov{} & \SINRCov{} & \SINRSum{} & \SINRCap{} & Avg. \\
\midrule
5  & 766 & 99.67 & 99.46 & 97.87 & 99.42 & 99.11 \\
7  & 431 & 99.52 & 99.20 & 97.23 & 99.18 & 98.78 \\
9  & 267 & 99.36 & 98.95 & 96.52 & 98.80 & 98.41 \\
11 & 186 & 99.20 & 98.70 & 95.91 & 98.44 & 98.06 \\
13 & 138 & 99.05 & 98.44 & 95.48 & 98.05 & 97.76 \\
15 & 97  & 98.84 & 98.13 & 94.70 & 97.41 & 97.27 \\
17 & 79  & 98.71 & 97.88 & 94.31 & 97.04 & 96.99 \\
21 & 62  & 98.48 & 97.47 & 93.55 & 96.37 & 96.47 \\
25 & 36  & 97.97 & 96.77 & 91.81 & 94.94 & 95.37 \\
31 & 25  & 97.49 & 96.00 & 90.68 & 93.74 & 94.48 \\
\bottomrule
\end{tabular}
\end{table}

\subsection{Comparison Across Objectives}
\label{sec:objective_comparison}

This section compares the objectives: how their optimal deployments conflict, how the learned methods inherit these conflicts, and where learning falls short once the objectives are put on a common scale.

\paragraph{The objectives conflict, and the learned methods inherit the conflicts.}
The ground-truth cross-metric tables (Tables~\ref{tab:gt_cross_2tx} and~\ref{tab:gt_cross_1tx}) show that, on average, the stored optimal deployment of each objective gives up part of every other objective. \SINRSum{} stands apart in three respects: it conflicts most with the other objectives (Section~\ref{sec:gt_cross}), it loses most objective value under a given transmitter displacement (Section~\ref{sec:sensitivity}), and it is the objective on which every joint method is furthest from the reference, which by itself does not show that learning falls furthest short on it (next paragraph). Of the stored optimal deployments, those of \SINRCap{} retain the most of the other objectives on average in both settings. The learned methods inherit this structure. Evaluated under all four joint objectives, the placements of \TwinDiff{} with $N{=}100$ retain between 0.5\,pp less and 2.9\,pp more of the other objectives than the reference pair of their training objective (Table~\ref{tab:gt_cross_2tx}); a placement that is slightly suboptimal for its own objective can thus retain more of another objective than the stored optimum does. The single-proposal methods (\TwinField, \SumField{} and \ObjField) follow the same pattern with a wider spread, between 9.7\,pp less and 3.3\,pp more than the reference entries. Their losses on the other objectives therefore mostly reflect the objectives rather than prediction errors, and we do not tabulate them. When a single training objective must be chosen, \SINRCap{} is the natural default. Alternatively, a pool of candidates can be re-ranked under the objective of interest: among the 100 candidates of the \SNRCov{}-trained \TwinDiff{} ($x_0$), the best under \SINRSum{} reaches 89.81\% of the \SINRSum{} optimum, whereas the candidate selected under \SNRCov{} reaches 60.54\%.

\paragraph{Where the learned methods fall short.}
\SINRSum{} has the lowest $\pctgt$ of the joint objectives for every method, learned or not. This alone does not show that learning falls furthest short on it, because the objectives differ in what a placement without learning attains and in how much a small displacement costs (Table~\ref{tab:objective_difficulty}). A uniformly random pair reaches only 36.81\% of the \SINRSum{} optimum but 56.98--82.34\% of the other optima, and displacing a transmitter of the reference deployment by one pixel costs 1.65\,pp under \SINRSum{} but at most 0.45\,pp under the other objectives; in Fixed-1Tx, a random site reaches 45.69\% and 55.08--80.57\%, and one pixel costs 2.36 and at most 1.07\,pp. Table~\ref{tab:objective_difficulty} therefore puts the objectives on a common scale: the share of the gap between a random placement and the optimum that a method closes. On this scale, the two grid searches of the table, which involve no learning, close their smallest share on \SINRSum. The low $\pctgt$ on \SINRSum{} is thus largely a property of the objective, which penalizes any displacement from the optimum most.

Compared with grid search, the learned methods have a different profile. The score map at $K=1$ and the grid with $s=11$ both close 95.7\% of the gap on average, but the score map closes 2.7 and 2.3\,pp less on \SNRCov{} and \SINRCovG{0} and 1.1--1.4\,pp more on \SINRCovG{10}, \SINRSum{} and the capacity objectives. \ValueField{} with $k=K=1$ and the grid with $s=15$ (92.9\% and 93.0\% on average) differ in the same way: \ValueField{} closes 3.1 and 2.0\,pp less on the coverage objectives and 1.1 and 3.6\,pp more on \SINRSum{} and \SINRCap. The same holds for every other learned model and budget whose average share lies within the range of the grid strides of Tables~\ref{tab:grid_fixed} and~\ref{tab:grid}: compared with a grid of the same average share, interpolated between the two strides that enclose it, it closes a smaller share on \SNRCov{} and \SINRCovG{0} (in Joint-2Tx, \SINRCov) and a larger one on \SINRSum{} and the capacity objectives. Relative to grid search, the learned methods thus fall furthest short on the coverage counts at low thresholds, not on \SINRSum.

\begin{table}[htbp]\centering
\caption{Placement quality relative to a random placement. Random: $\pctgt$ of one uniformly random site (Fixed-1Tx, expected value; Table~\ref{tab:fixed_disc}) or pair (Joint-2Tx; Table~\ref{tab:joint_diagonal}). 1-px loss: mean loss, in pp of the optimum, when a transmitter of the reference deployment is displaced by one pixel, $100-\rho_m(1)$ (Table~\ref{tab:sensitivity}). The other columns give the share of the gap between the random placement and the optimum that a method closes, $100\,(\overline{\pctgt}-\overline{\pctgt}_{\mathrm{rand}})/(100-\overline{\pctgt}_{\mathrm{rand}})$ in \%, computed from the mean $\pctgt$ of the method (Tables~\ref{tab:fixed_disc}--\ref{tab:fixed_diffusion}, \ref{tab:grid_fixed}, \ref{tab:joint_diagonal} and~\ref{tab:grid}) and of the random placement over the 6{,}000 test maps. Grid: the stride whose average share over the objectives is closest to that of the score map at $K=1$ (Fixed-1Tx; Table~\ref{tab:grid_fixed}) and of \ValueField{} with $(k,K)=(1,1)$ (Joint-2Tx).}
\label{tab:objective_difficulty}
\footnotesize\setlength{\tabcolsep}{4pt}
\begin{tabular}{@{}l rr cccc@{}}
\toprule
 & & & \multicolumn{4}{c}{Share of the gap closed (\%)} \\
\cmidrule(l){4-7}
Fixed-1Tx & Random & 1-px loss & Heatmap & Score map & Diffusion & Grid \\
 & (\%) & (pp) & & $K{=}1$ & $N{=}1$ & $s{=}11$ \\
\midrule
\SNRCov{}     & 80.57 & 0.53 & 89.3 & 92.4 & 85.9 & 95.0 \\
\SINRCovG{0}  & 77.41 & 0.63 & 86.3 & 92.8 & 84.9 & 95.1 \\
\SINRCovG{5}  & 62.88 & 1.07 & 87.7 & 95.3 & 88.6 & 95.5 \\
\SINRCovG{10} & 55.08 & 1.06 & 91.6 & 97.3 & 90.5 & 95.9 \\
\SINRSum{}    & 45.69 & 2.36 & 92.3 & 95.2 & 88.7 & 93.8 \\
\SNRCap{}     & 78.31 & 0.15 & 97.8 & 98.9 & 97.8 & 97.6 \\
\SINRCap{}    & 66.99 & 0.46 & 94.9 & 98.1 & 95.4 & 97.0 \\
\bottomrule
\end{tabular}

\vspace{8pt}
\begin{tabular}{@{}l rr cccc@{}}
\toprule
 & & & \multicolumn{4}{c}{Share of the gap closed (\%)} \\
\cmidrule(l){4-7}
Joint-2Tx & Random & 1-px loss & \TwinField{} & \TwinDiff{} & \ValueField{} & Grid \\
 & (\%) & (pp) & L2 loss & $x_0$, $N{=}10$ & $(k,K){=}(1,1)$ & $s{=}15$ \\
\midrule
\SNRCov{}  & 82.34 & 0.27 & 83.7 & 93.2 & 90.3 & 93.4 \\
\SINRCov{} & 73.60 & 0.45 & 81.2 & 91.5 & 90.9 & 92.9 \\
\SINRSum{} & 36.81 & 1.65 & 81.5 & 92.7 & 92.7 & 91.6 \\
\SINRCap{} & 56.98 & 0.37 & 92.0 & 97.4 & 97.5 & 94.0 \\
\bottomrule
\end{tabular}
\end{table}

\subsection{Computational Cost of Transmitter Placement}
\label{sec:runtime}

The preceding sections establish how close each method comes to the reference; this section measures how long a placement takes. Section~\ref{sec:disc_candidates} combines the two.

\paragraph{Protocol.}
We measure the time to return transmitter coordinates for one city map and one objective, including every propagation model evaluation that the method needs to produce its answer; SAIPP-Net calls used solely to assess placement quality are outside this interval. Fixed-1Tx receives the location and radio map of Tx1 and returns the location of Tx2; Joint-2Tx receives the city map and returns both locations. We time three test maps whose numbers of feasible sites (16{,}781, 16{,}946 and 16{,}947 for maps 34584, 5808 and 9569) match the mean and median over the 6{,}000 test maps (16{,}780.61 and 16{,}946.5). Each objective is timed three times per map on the hardware of Section~\ref{sec:setup}; we take the median over repetitions for each map and then average the three map medians. The maps represent typical candidate set sizes; the resulting times are not estimates of the mean latency over the test set. Appendix~\ref{app:timing} specifies the timing boundary and lists the checks that the timed implementations return the evaluated placements. Grid search is timed in the same way for the strides listed in Table~\ref{tab:runtime_learned}; its placement quality is that of Table~\ref{tab:grid}.

\paragraph{Exhaustive search.}
The first two rows of Table~\ref{tab:runtime_learned} report the exhaustive search of Section~\ref{sec:dataset_generation}, the baseline of all speedups: for each learned method and objective $m$, the speedup is $T_{\mathrm{exh},m}/T_{\mathrm{method},m}$ within the same setting. Joint-2Tx scores all 140.8--143.6 million distinct pairs of the three maps and takes 65.70\,s for \SNRCov{}, 73.13\,s for \SINRCov{}, 72.83\,s for \SINRSum{} and 78.25\,s for \SINRCap{}. Fixed-1Tx computes the same candidate radio maps, in 64.12--66.25\,s for one objective, the range spanning the seven objectives, and this stage is its exhaustive time in Table~\ref{tab:runtime_learned}. Our Fixed-1Tx implementation then extracts and scores the receiver values on the CPU, with the arithmetic of the dataset generator, which takes another 18.64--24.99\,s (Table~\ref{tab:runtime_components}). The joint search prepares the receiver values on the GPU in 0.04--0.07\,s and scores about 8{,}400 times as many deployments in 3.93--17.90\,s, so that scoring the $L$ candidates of Fixed-1Tx on the GPU would take well under 0.1\,s; with the full time of our implementation as the baseline, the Fixed-1Tx speedups would be 26--39\% larger. Each timing solves one objective with freshly computed candidate radio maps.

\begin{table}[htbp]\centering
\caption{Time and placement quality for one objective and one map, including
all required SAIPP-Net evaluations. Fixed-1Tx starts with the Tx1 radio map supplied.
The exhaustive baselines have speedup $1\times$;
the other speedups use the corresponding setting and objective.
Ranges span separately measured objectives and, where grouped, models.
Avg.\ $\pctgt$ is the average over the objectives, from
Tables~\ref{tab:joint_diagonal}--\ref{tab:grid}.}
\label{tab:runtime_learned}
\small\setlength{\tabcolsep}{4pt}
\begin{tabular}{@{}llrrr@{}}
\toprule
Method / setting & Search budget & Time per map & Speedup ($\times$) & Avg.\ $\pctgt$ \\
\midrule
\multicolumn{5}{@{}l}{\textit{Exhaustive search baselines: one objective per run}} \\
Fixed-1Tx & All $L$ sites & 64.12--66.25\,s$^\ddagger$ & 1 & 100.00 \\
Joint-2Tx & All distinct pairs & 65.70--78.25\,s & 1 & 100.00 \\
\midrule
\multicolumn{5}{@{}l}{\textit{Fixed-1Tx: ranges across seven objectives}} \\
Single-proposal predictors$^\dagger$ & 1 & 8.86--9.52\,ms & 6{,}737--7{,}378 & 97.17--98.63 \\
Score map shortlist & $K=10$ & 57.59--61.91\,ms & 1{,}046--1{,}146 & 99.25 \\
Score map shortlist & $K=50$ & 264.8--277.1\,ms & 231--249 & 99.58 \\
Score map shortlist & $K=200$ & 1.317--1.346\,s & 47.6--50.3 & 99.79 \\
Diffusion & $N=1$ & 436.6--442.2\,ms & 146--151 & 96.75 \\
Diffusion & $N=10$ & 2.688--2.697\,s & 23.8--24.6 & 99.32 \\
Diffusion & $N=100$ & 21.76--22.05\,s & 2.91--3.04 & 99.82 \\
Grid search & $s=15$, 97 sites & 353.3--375.0\,ms & 174--183 & 97.79 \\
Grid search & $s=5$, 766 sites & 2.698--2.879\,s & 22.8--24.0 & 99.37 \\
\midrule
\multicolumn{5}{@{}l}{\textit{Joint-2Tx}} \\
\TwinField{} (L2 loss) & 1 & 8.68--8.70\,ms$^\S$ & 7{,}566--9{,}000 & 94.25 \\
\SumField{} + HDBSCAN & 1 & 53.55--158.2\,ms & 460--1{,}227 & 92.93 \\
\ObjField{} + HDBSCAN & 1 & 94.71--299.1\,ms & 262--772 & 93.26 \\
\TwinDiff{} ($x_0$) & $N=1$ & 422.6--425.2\,ms & 154--185 & 93.69 \\
\TwinDiff{} ($x_0$) & $N=10$ & 2.731--2.735\,s & 24.0--28.7 & 97.71 \\
\TwinDiff{} ($x_0$) & $N=25$ & 5.823--5.865\,s & 11.2--13.4 & 98.24 \\
\TwinDiff{} ($x_0$) & $N=100$ & 21.78--22.07\,s & 2.99--3.59 & 98.77 \\
\TwinDiff{} ($\varepsilon$) & $N=1$ & 423.1--426.5\,ms & 154--184 & 90.77 \\
\TwinDiff{} ($\varepsilon$) & $N=10$ & 2.735--2.740\,s & 24.0--28.6 & 97.19 \\
\TwinDiff{} ($\varepsilon$) & $N=25$ & 5.837--5.892\,s & 11.1--13.4 & 97.97 \\
\TwinDiff{} ($\varepsilon$) & $N=100$ & 21.97--22.32\,s & 2.94--3.56 & 98.68 \\
\ValueField{} & $k=1$, $K=1$ & 26.54--26.87\,ms & 2{,}454--2{,}949 & 97.56 \\
\ValueField{} & $k=2$, $K=2$ & 49.89--56.04\,ms & 1{,}252--1{,}568 & 98.12 \\
\ValueField{} & $k=3$, $K=5$ & 79.86--97.88\,ms & 744--948 & 98.49 \\
\ValueField{} & $k=5$, $K=10$ & 137.7--194.1\,ms & 356--543 & 98.78 \\
\ValueField{} & $k=10$, $K=20$ & 272.4--416.7\,ms & 175--287 & 99.06 \\
Grid search & $s=31$, 25 sites & 98.55--99.82\,ms & 666--792 & 94.48 \\
Grid search & $s=15$, 97 sites & 355.6--362.9\,ms & 182--216 & 97.27 \\
Grid search & $s=7$, 431 sites & 1.563--1.600\,s & 42.0--49.5 & 98.78 \\
Grid search & $s=5$, 766 sites & 2.768--2.844\,s & 23.7--27.9 & 99.11 \\
\bottomrule
\end{tabular}
\\[4pt]
\begin{minipage}{\textwidth}\footnotesize
$\ddagger$~SAIPP-Net radio maps of all candidate sites; the scoring stage of our implementation, on the CPU, is not counted (Section~\ref{sec:runtime} and Table~\ref{tab:runtime_components}).
$\dagger$~Heatmap model (97.17\%) and score map with $K{=}1$ (98.63\%).
$\S$~Timed in an earlier run with the same protocol on a GPU of the same type (Appendix~\ref{app:timing}).
\ObjField: average over its three objectives.
Grid search: stride and mean number of sites on the test maps (Table~\ref{tab:grid}); on the three timing maps, the grids have 741--805 ($s=5$), 413--458 ($s=7$), 96--100 ($s=15$) and 25 sites ($s=31$).
\ValueField: per-objective value networks.
Quality: the 6{,}000 test maps; times: three timing maps (Section~\ref{sec:runtime}). The Fixed-1Tx quality entries read the stored score maps, whereas the timed implementations score candidates with SAIPP-Net, which changes these means by at most 0.16\,pp (Section~\ref{sec:setup}). The timed \TwinField{} decoder takes the argmax over the whole crop; the outdoor mask and the collision rule of the evaluated decoder were not timed (Appendix~\ref{app:timing}).
Figure~\ref{fig:runtime_quality} visualizes this table.
\end{minipage}
\end{table}

\begin{table}[htbp]\centering
\caption{Exhaustive deployment stages for one objective and one map (seconds). The full request is the end-to-end time of our implementation; the stage columns come from separate synchronized trials, so their sum can differ slightly from it. Within a setting, the radio map stage performs the same computation for every objective, so the spread of its entries is run-to-run variation; in Fixed-1Tx, it also moves the radio maps to the CPU. Receiver preparation is the extraction and conversion of the receiver values; in Joint-2Tx, \SNRCov{} stores Boolean coverage masks and the other objectives FP32 powers. In Fixed-1Tx, our implementation prepares and scores the receiver values in one stage on the CPU, with the arithmetic of the dataset generator; Table~\ref{tab:runtime_learned} counts only its radio map stage (Section~\ref{sec:runtime}). Coordinate return takes less than 0.1\,ms.}
\label{tab:runtime_components}
\small\setlength{\tabcolsep}{6pt}
\begin{tabular}{@{}llrrrr@{}}
\toprule
Setting & Objective & \shortstack{Full\\request} & \shortstack{SAIPP-Net\\radio maps} &
\shortstack{Receiver\\preparation} & \shortstack{Scoring and\\selection} \\
\midrule
Fixed-1Tx & \SNRCov{}        & 86.22 & 64.12 & \multicolumn{2}{c}{20.83} \\
          & \SINRCovG{0}     & 88.40 & 65.99 & \multicolumn{2}{c}{23.16} \\
          & \SINRCovG{5}     & 89.01 & 64.12 & \multicolumn{2}{c}{23.77} \\
          & \SINRCovG{10}    & 89.45 & 64.37 & \multicolumn{2}{c}{24.99} \\
          & \SINRSum{}       & 88.08 & 66.25 & \multicolumn{2}{c}{24.86} \\
          & \SNRCap{}        & 89.38 & 65.38 & \multicolumn{2}{c}{20.87} \\
          & \SINRCap{}       & 83.63 & 66.21 & \multicolumn{2}{c}{18.64} \\
\midrule
Joint-2Tx & \SNRCov{}        & 65.70 & 61.32 & 0.04 & 3.93 \\
          & \SINRCov{}       & 73.13 & 61.78 & 0.07 & 10.74 \\
          & \SINRSum{}       & 72.83 & 62.02 & 0.07 & 11.82 \\
          & \SINRCap{}       & 78.25 & 62.92 & 0.07 & 17.90 \\
\bottomrule
\end{tabular}
\end{table}

Table~\ref{tab:runtime_components} decomposes the search into its stages. Joint-2Tx considers about 8{,}400 times as many deployments as Fixed-1Tx, but both searches compute the same candidate radio maps with the same number of batched SAIPP-Net calls, and in Joint-2Tx, this stage dominates (61.32--62.92\,s). Scoring all pairs is cheap by comparison: it takes 3.93\,s under \SNRCov, which obtains the pairwise intersection counts by matrix multiplication (Section~\ref{sec:exhaustive_implementation}), and 10.74--17.90\,s under the SINR-based objectives. The radio map stage performs the same computation for every objective of a setting, so the spread of its entries within a setting is run-to-run variation. All speedups refer to our implementation of the exhaustive search.

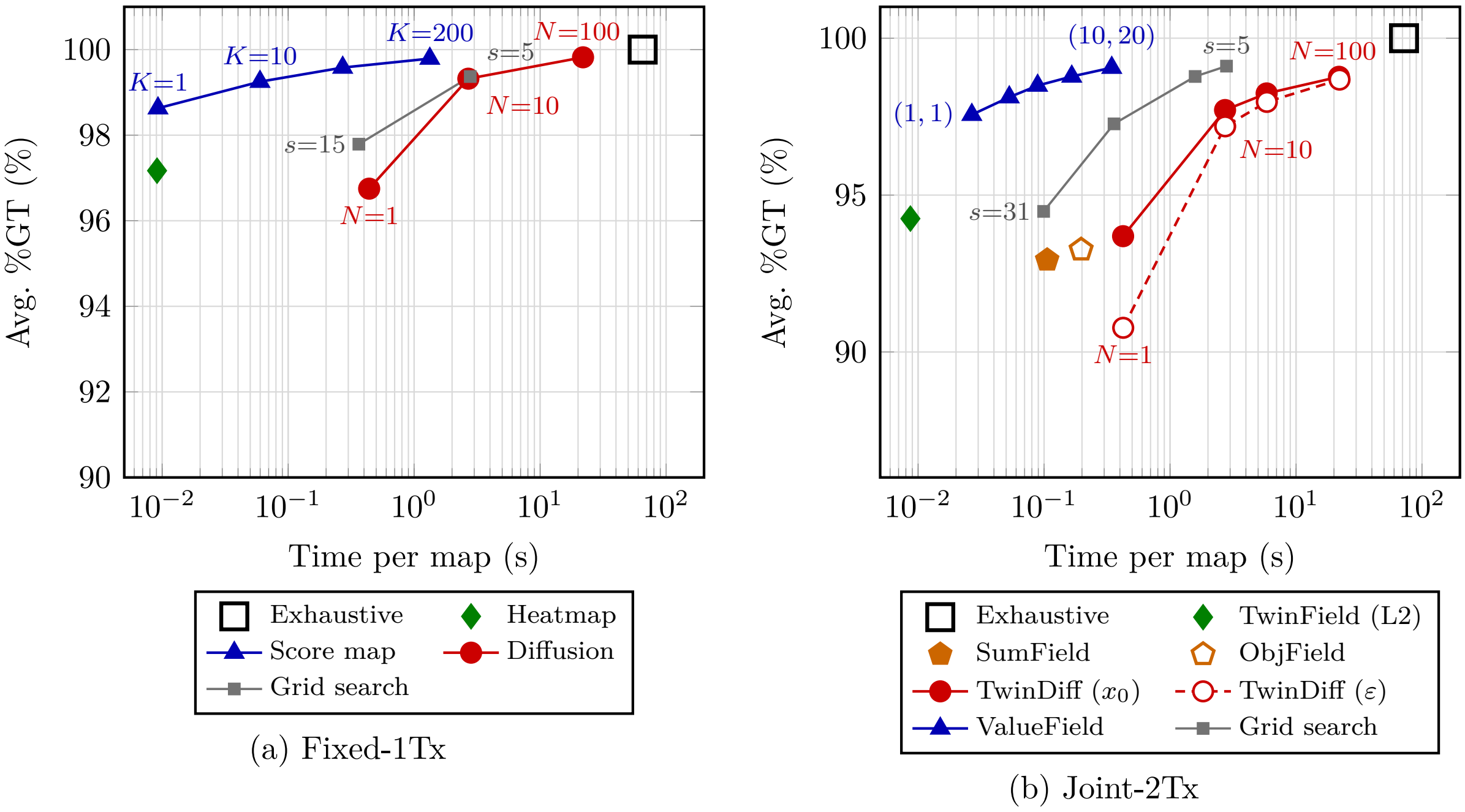
\begin{figure}[htbp]
\centering
\begin{minipage}[t]{0.49\textwidth}
\centering
\begin{tikzpicture}[baseline=(current axis.north)]
\begin{semilogxaxis}[
    xlabel={Time per map (s)},
    ylabel={Avg.\ $\pctgt$ (\%)},
    xmin=0.005, xmax=200,
    ymin=90, ymax=101,
    legend style={at={(0.5,-0.24)}, anchor=north, font=\scriptsize, legend columns=2,
                  cells={anchor=west}, /tikz/every even column/.append style={column sep=8pt}},
    clip=false,
    grid=both,
    grid style={gray!30},
    width=\textwidth,
    height=0.85\textwidth,
    mark size=3pt,
    line width=0.8pt,
    tick label style={font=\small},
    label style={font=\small},
]
\addplot[black, only marks, mark=square, mark size=4pt, mark options={solid, line width=1.2pt}]
    coordinates {(65.19, 100.00)};
\addlegendentry{Exhaustive}
\addplot[green!50!black, only marks, mark=diamond*, mark size=3.5pt]
    coordinates {(0.00910591, 97.17)};
\addlegendentry{Heatmap}
\addplot[blue!70!black, mark=triangle*, mark options={solid, fill=blue!70!black}]
    coordinates {
    (0.0092626, 98.63)
    (0.0597491, 99.25)
    (0.270952, 99.58)
    (1.33167, 99.79)
};
\addlegendentry{Score map}
\addplot[red!80!black, mark=*, mark options={solid, fill=red!80!black}]
    coordinates {
    (0.439447, 96.75)
    (2.69232, 99.32)
    (21.9087, 99.82)
};
\addlegendentry{Diffusion}
\addplot[black!55, mark=square*, mark size=1.6pt, line width=0.7pt]
    coordinates {(0.364153, 97.79) (2.78881, 99.37)};
\addlegendentry{Grid search}
\node[anchor=south, font=\scriptsize, inner sep=1pt, text=blue!70!black, xshift=0.0pt, yshift=4.0pt] at (axis cs:0.0092626,98.63) {$K{=}1$};
\node[anchor=south, font=\scriptsize, inner sep=1pt, text=blue!70!black, xshift=0.0pt, yshift=4.0pt] at (axis cs:0.0597491,99.25) {$K{=}10$};
\node[anchor=south, font=\scriptsize, inner sep=1pt, text=blue!70!black, xshift=0.0pt, yshift=4.0pt] at (axis cs:1.33167,99.79) {$K{=}200$};
\node[anchor=north, font=\scriptsize, inner sep=1pt, text=red!80!black, xshift=0.0pt, yshift=-4.0pt] at (axis cs:0.439447,96.75) {$N{=}1$};
\node[anchor=north west, font=\scriptsize, inner sep=1pt, text=red!80!black, xshift=3.9pt, yshift=-3.9pt] at (axis cs:2.69232,99.32) {$N{=}10$};
\node[anchor=south, font=\scriptsize, inner sep=1pt, text=red!80!black, xshift=-2.0pt, yshift=4.0pt] at (axis cs:21.9087,99.82) {$N{=}100$};
\node[anchor=east, font=\scriptsize, inner sep=1pt, text=black!70, xshift=-2.6pt, yshift=0.0pt] at (axis cs:0.364153,97.79) {$s{=}15$};
\node[anchor=south west, font=\scriptsize, inner sep=1pt, text=black!70, xshift=3.6pt, yshift=3.6pt] at (axis cs:2.78881,99.37) {$s{=}5$};
\end{semilogxaxis}
\end{tikzpicture}
\par\vspace{5pt}\small (a) Fixed-1Tx
\end{minipage}\hfill
\begin{minipage}[t]{0.49\textwidth}
\centering
\begin{tikzpicture}[baseline=(current axis.north)]
\begin{semilogxaxis}[
    xlabel={Time per map (s)},
    ylabel={Avg.\ $\pctgt$ (\%)},
    xmin=0.005, xmax=200,
    ymin=86, ymax=101,
    legend style={at={(0.5,-0.24)}, anchor=north, font=\scriptsize, legend columns=2,
                  cells={anchor=west}, /tikz/every even column/.append style={column sep=8pt}},
    clip=false,
    grid=both,
    grid style={gray!30},
    width=\textwidth,
    height=0.85\textwidth,
    mark size=3pt,
    line width=0.8pt,
    tick label style={font=\small},
    label style={font=\small},
]
\addplot[black, only marks, mark=square, mark size=4pt, mark options={solid, line width=1.2pt}]
    coordinates {(71.97, 100.00)};
\addlegendentry{Exhaustive}
\addplot[green!50!black, only marks, mark=diamond*, mark size=3.5pt]
    coordinates {(0.00869, 94.25)};
\addlegendentry{\TwinField{} (L2)}
\addplot[orange!80!black, only marks, mark=pentagon*, mark size=3.5pt]
    coordinates {(0.105854, 92.93)};
\addlegendentry{\SumField}
\addplot[orange!80!black, only marks, mark=pentagon, mark size=3.5pt, mark options={solid, line width=1pt}]
    coordinates {(0.196901, 93.26)};
\addlegendentry{\ObjField}
\addplot[red!80!black, mark=*, mark options={solid, fill=red!80!black}]
    coordinates {
    (0.423925, 93.69)
    (2.73309, 97.71)
    (5.84431, 98.24)
    (21.925, 98.77)
};
\addlegendentry{\TwinDiff{} ($x_0$)}
\addplot[red!80!black, densely dashed, mark=*, mark options={solid, fill=white}]
    coordinates {
    (0.424779, 90.77)
    (2.73742, 97.19)
    (5.86478, 97.97)
    (22.1465, 98.68)
};
\addlegendentry{\TwinDiff{} ($\varepsilon$)}
\addplot[blue!70!black, mark=triangle*, mark options={solid, fill=blue!70!black}]
    coordinates {
    (0.0267003, 97.56)
    (0.052965, 98.12)
    (0.0888675, 98.49)
    (0.165889, 98.78)
    (0.344501, 99.06)
};
\addlegendentry{\ValueField}
\addplot[black!55, mark=square*, mark size=1.6pt, line width=0.7pt]
    coordinates {(0.0991865, 94.48) (0.359259, 97.27) (1.58173, 98.78) (2.80591, 99.11)};
\addlegendentry{Grid search}
\node[anchor=east, font=\scriptsize, inner sep=1pt, text=blue!70!black, xshift=-4.0pt, yshift=0.0pt] at (axis cs:0.0267003,97.56) {$(1,1)$};
\node[anchor=south, font=\scriptsize, inner sep=1pt, text=blue!70!black, xshift=0.0pt, yshift=4.0pt] at (axis cs:0.344501,99.06) {$(10,20)$};
\node[anchor=east, font=\scriptsize, inner sep=1pt, text=black!70, xshift=-2.6pt, yshift=0.0pt] at (axis cs:0.0991865,94.48) {$s{=}31$};
\node[anchor=south, font=\scriptsize, inner sep=1pt, text=black!70, xshift=0.0pt, yshift=2.6pt] at (axis cs:2.80591,99.11) {$s{=}5$};
\node[anchor=north, font=\scriptsize, inner sep=1pt, text=red!80!black, xshift=0.0pt, yshift=-4.0pt] at (axis cs:0.424779,90.77) {$N{=}1$};
\node[anchor=north west, font=\scriptsize, inner sep=1pt, text=red!80!black, xshift=2.8pt, yshift=-2.8pt] at (axis cs:2.73742,97.19) {$N{=}10$};
\node[anchor=south, font=\scriptsize, inner sep=1pt, text=red!80!black, xshift=-2.0pt, yshift=4.0pt] at (axis cs:21.925,98.77) {$N{=}100$};
\end{semilogxaxis}
\end{tikzpicture}
\par\vspace{5pt}\small (b) Joint-2Tx
\end{minipage}
\caption{Runtime--quality trade-off. Markers show the learned
methods (\SumField{} and \ObjField: map prediction and HDBSCAN extraction; \ObjField{} averaged over its three objectives); connected lines trace the diffusion $N$-scaling, the
score map $K$-scaling, the \ValueField{} budgets $(k,K)$ (per-objective networks) and grid search (grey; Fixed-1Tx $s=15$ and 5, Joint-2Tx $s=31$, 15, 7 and 5).
The exhaustive baseline ($1\times$ speedup) sits in the upper right; for Fixed-1Tx, it is the radio map stage of the search. Each decade on the logarithmic time axis is a factor of
10 in computation. Points use the midpoints of the ranges in Table~\ref{tab:runtime_learned}.}
\label{fig:runtime_quality}
\end{figure}

\paragraph{Learned methods.}
With the Tx1 radio map supplied, the Fixed-1Tx single-proposal methods return Tx2 in 8.86--9.52\,ms. They need one forward pass of the placement network and no candidate SAIPP-Net evaluation; shortlists with $K>1$ additionally evaluate and rank the proposed Tx2 sites with batched SAIPP-Net calls. Joint \TwinField{} returns both coordinates in about 8.7\,ms, a $7{,}566$--$9{,}000\times$ speedup over our exhaustive search. Map prediction followed by HDBSCAN takes 53.55--158.2\,ms for \SumField{} and 94.71--299.1\,ms for \ObjField. The time depends on the HDBSCAN setting: with $(90,5)$, all seven models take 53.5--61.6\,ms, and the lower thresholds of the tuned settings (Section~\ref{sec:hdbscan}), which leave more pixels to cluster, raise it to 94.7--299.1\,ms. Both diffusion settings use 50 DDIM steps, generate the samples of a map in batches and evaluate the distinct proposed sites with batched SAIPP-Net calls. At $N = 100$, Fixed-1Tx takes 21.76--22.05\,s and Joint-2Tx 21.78--22.32\,s, i.e., speedups of $2.91$--$3.04\times$ and $2.94$--$3.59\times$, respectively. The two joint parameterizations take the same time to within 2\%. Sampling dominates: the joint request time grows almost linearly with $N$, from 0.42\,s at $N{=}1$, which evaluates no site, to 2.73--2.74\,s at $N{=}10$, which evaluates the 17--20 distinct proposed sites in one SAIPP-Net batch. For the joint $x_0$ model, $N = 25$ takes 5.823--5.865\,s, or about 27\% of the corresponding $N = 100$ time, while its average $\pctgt$ on the full test set is 98.24\% at $N = 25$ versus 98.77\% at $N = 100$ (Table~\ref{tab:diffusion_scaling}). \ValueField{} needs one pass of the value network, the radio map of each anchor, one batched pass of the partner model and, for $kK>1$, the radio maps of the proposed partners. It takes 26.54--26.87\,ms at $k=K=1$, about 8.2\,ms each for the value network and the radio map of the anchor, 9.1\,ms for the partner model and 1.3\,ms for the anchor selection, and 0.27--0.42\,s at $k=10$, $K=20$, of which the radio maps of the proposed partners take about 0.22\,s (43--130 distinct sites per request on the timing maps, the ten anchors included). The four-output network takes about as long (26.55--26.87\,ms and 0.31--0.38\,s).

\paragraph{Grid search.}
The timed grid searches take 98.55--99.82\,ms ($s=31$), 355.6--362.9\,ms ($s=15$), 1.563--1.600\,s ($s=7$) and 2.768--2.844\,s ($s=5$) in Joint-2Tx, and 353.3--375.0\,ms ($s=15$) and 2.698--2.879\,s ($s=5$) in Fixed-1Tx. Computing the radio maps dominates in both settings: over all ten timed strides from 5 to 31, the joint times are described to within 9\% by about 3\,ms plus 3.6\,ms per grid site, about the cost of a radio map in the exhaustive search.

Figure~\ref{fig:runtime_quality} visualizes the runtime--quality trade-off, and Table~\ref{tab:grid_vs_learned} compares each learned method with timed grid searches of similar latency or quality. In Fixed-1Tx, the score map is ahead of grid search at every budget. Its $K{=}10$ shortlist is 1.46\,pp better than the grid with $s=15$, which takes about 6.1 times longer, and the coarsest grid that exceeds it, with $s=5$ (99.37\%), takes about 47 times longer. Diffusion is not ahead: with $N{=}1$, it is 1.04\,pp below the grid with $s=15$, which is 1.2 times faster, and with $N{=}10$, it is level with the grid with $s=5$ ($-0.05$\,pp), which takes about as long. In Joint-2Tx, \TwinField{} is the fastest method. The coarsest grid ($s=31$) is 0.23\,pp better on average but takes 11 times longer; it is better on \SNRCov, \SINRCov{} and \SINRSum, by 0.37--2.37\,pp, and 2.80\,pp behind \TwinField{} on \SINRCap. \SumField{} takes about as long as this grid and is 1.55\,pp below it; \ObjField{} takes about twice as long and is, on its three objectives, 0.22\,pp below it. \TwinDiff{} is behind grid search at every budget and with both parameterizations. With $x_0$-prediction, it is 3.59\,pp below the grid with $s=15$ at $N{=}1$, which is 1.2 times faster; at $N{=}10$ and 25, it is 1.08 and 0.54\,pp below the grid with $s=7$, which is 1.7 and 3.7 times faster; and at $N{=}100$, it is 0.34\,pp below the grid with $s=5$, which is 7.8 times faster, and level with the grid with $s=7$ ($-0.02$\,pp), which is 13.9 times faster. \ValueField{} is ahead of grid search. With $k=K=1$, it is 3.07\,pp better than the coarsest grid ($s=31$), which takes 3.7 times longer, and 0.28\,pp better than the grid with $s=15$, which takes 13.5 times longer. With $k=5$, $K=10$, it is level with the grid with $s=7$ ($-0.01$\,pp), which takes 9.5 times longer, and with $k=10$, $K=20$, it is 1.78\,pp better than the grid with $s=15$, which takes about as long, and 0.05\,pp below the grid with $s=5$, which takes 8.1 times longer. Averaged over the objectives, every timed grid search that is better than \ValueField{} at one of its five budgets takes at least 8.1 times as long. Per objective, the grids keep their advantage on the coverage counts: on \SNRCov{} and \SINRCov, the grid with $s=7$ is 0.16 and 0.11\,pp ahead of \ValueField{} with $k=10$, $K=20$, which is 4.2 and 5.3 times faster on these objectives, whereas on \SINRSum{} and \SINRCap{} it is 0.78 and 0.57\,pp behind.

\begin{table}[htbp]\centering
\caption{Learned methods against timed grid searches of similar latency or quality; for \ValueField, the grids closest to it in latency and in quality. Difference: average $\pctgt$ of the learned method minus that of the grid, over the 6{,}000 test maps, computed from unrounded values; for \ObjField, over its three objectives. Time ratio: learned time over grid time (midpoints of the ranges in Table~\ref{tab:runtime_learned}); values above 1 mean that the grid search is faster.}
\label{tab:grid_vs_learned}
\footnotesize\setlength{\tabcolsep}{4pt}
\begin{tabular}{@{}llrrrr@{}}
\toprule
Learned method & Budget & Avg.\ $\pctgt$ & Grid & Difference (pp) & Time ratio \\
\midrule
\multicolumn{6}{@{}l}{\textit{Fixed-1Tx}} \\
Score map & $K=10$ & 99.25 & $s=15$ & $+1.46$ & 0.16 \\
Score map & $K=10$ & 99.25 & $s=5$ & $-0.11$ & 0.02 \\
Score map & $K=50$ & 99.58 & $s=15$ & $+1.79$ & 0.74 \\
Score map & $K=200$ & 99.79 & $s=5$ & $+0.43$ & 0.48 \\
Diffusion & $N=1$ & 96.75 & $s=15$ & $-1.04$ & 1.21 \\
Diffusion & $N=10$ & 99.32 & $s=5$ & $-0.05$ & 0.97 \\
\midrule
\multicolumn{6}{@{}l}{\textit{Joint-2Tx}} \\
\TwinField{} (L2 loss) & 1 & 94.25 & $s=31$ & $-0.23$ & 0.09 \\
\SumField{} + HDBSCAN & 1 & 92.93 & $s=31$ & $-1.55$ & 1.07 \\
\ObjField{} + HDBSCAN & 1 & 93.26 & $s=31$ & $-0.22$ & 1.99 \\
\TwinDiff{} ($x_0$) & $N=1$ & 93.69 & $s=15$ & $-3.59$ & 1.18 \\
\TwinDiff{} ($x_0$) & $N=10$ & 97.71 & $s=7$ & $-1.08$ & 1.73 \\
\TwinDiff{} ($x_0$) & $N=25$ & 98.24 & $s=7$ & $-0.54$ & 3.69 \\
\TwinDiff{} ($x_0$) & $N=100$ & 98.77 & $s=7$ & $-0.02$ & 13.86 \\
\TwinDiff{} ($x_0$) & $N=100$ & 98.77 & $s=5$ & $-0.34$ & 7.81 \\
\TwinDiff{} ($\varepsilon$) & $N=1$ & 90.77 & $s=15$ & $-6.50$ & 1.18 \\
\TwinDiff{} ($\varepsilon$) & $N=10$ & 97.19 & $s=7$ & $-1.59$ & 1.73 \\
\TwinDiff{} ($\varepsilon$) & $N=25$ & 97.97 & $s=5$ & $-1.14$ & 2.09 \\
\TwinDiff{} ($\varepsilon$) & $N=100$ & 98.68 & $s=7$ & $-0.11$ & 14.00 \\
\ValueField{} & $k=1$, $K=1$ & 97.56 & $s=31$ & $+3.07$ & 0.27 \\
\ValueField{} & $k=1$, $K=1$ & 97.56 & $s=15$ & $+0.28$ & 0.07 \\
\ValueField{} & $k=5$, $K=10$ & 98.78 & $s=31$ & $+4.30$ & 1.67 \\
\ValueField{} & $k=5$, $K=10$ & 98.78 & $s=7$ & $-0.01$ & 0.10 \\
\ValueField{} & $k=10$, $K=20$ & 99.06 & $s=15$ & $+1.78$ & 0.96 \\
\ValueField{} & $k=10$, $K=20$ & 99.06 & $s=5$ & $-0.05$ & 0.12 \\
\bottomrule
\end{tabular}
\end{table}

\section{Discussion}
\label{sec:discussion}

We return to the questions of the introduction: whether the score map formulation carries over to conditional placement and, for joint placement, where a score map over all pairs is out of reach, what a network should predict instead, how close the result comes to the optimum, and at what cost.

\subsection{What to Predict}
\label{sec:disc_predict}

\paragraph{In conditional placement, the score map carries over.}
When one transmitter is given, the score map has one entry per site again and, as for a single transmitter~\cite{yapar2026comcom}, it is the strongest formulation: its argmax is better than the heatmap model and a single diffusion sample, and up to $N=10$, a score map shortlist is at least as good as each timed diffusion budget on average across the seven objectives, in a fraction of the time; with $N=100$, diffusion is level with the 200-site shortlist (99.82\% vs.\ 99.79\%), which takes about a sixteenth of its time (Sections~\ref{sec:fixed_results} and~\ref{sec:runtime}). The existing transmitter enters these models only through its radio map, as an input channel next to the city map; several existing transmitters are discussed in Section~\ref{sec:fixed_obj}.

\paragraph{Two predicted radio maps are easier to decode than one combined map.}
Among the discriminative representations from which a joint placement is decoded directly, predicting the two individual radio maps of the optimal pair is the most effective on average over the four objectives (Section~\ref{sec:joint_diag}). Applied to the exact targets of \SumField{} and \ObjField, HDBSCAN extraction is nearly lossless, so both are limited by the prediction of their maps, not by the clustering as such. A two-channel output assigns one maximum to each transmitter by construction, whereas a single aggregate map leaves this separation to a threshold and a clustering step that have to cope with the prediction errors. The SINR map makes this separation easier when the two transmitters are close, because it dips between their cells where the combined pathloss rises (Section~\ref{sec:joint_diag}). With this target, \ObjField{} is level with \TwinField{} on its three objectives, so the clear advantage of the two-channel output is over the combined pathloss map of \SumField.

\paragraph{For joint placement, the value map restores a target with one entry per site.}
A joint score map would need one entry per pair, but the value map, the best objective value of any pair that contains a site, has one entry per site again, and its maximum is the joint optimum (Section~\ref{sec:value_maps}). It does not determine the pair by itself: its two highest sites can belong to different optimal pairs, and on a predicted value map, they often lie on the same hill. \ValueField{} therefore takes the partners of its highest-ranked sites from the conditional score map models. In this way, the value map connects the two settings, and the score map formulation, the strongest in conditional placement, carries over to joint placement as well.

\subsection{Candidates, Search and Time}
\label{sec:disc_candidates}

\paragraph{Ranking candidates converts latency into placement quality.}
Every method that ranks candidates with the propagation model trades latency for placement quality; the methods differ in where the candidates come from. A score map ranks the sites by their predicted objective, and its highest-ranked sites are the candidates. In Fixed-1Tx, its $K=10$ shortlist evaluates ten sites in about 60\,ms and is about as good on average as diffusion with $N=10$ (99.25\% vs.\ 99.32\%), which takes about 45 times longer, and the coarsest grid that exceeds it takes about 47 times longer (Sections~\ref{sec:fixed_results} and~\ref{sec:runtime}). A value map ranks the sites in the same way for joint placement, and the partner models complete the highest-ranked ones to pairs: \ValueField{} evaluates at most $k(K+1)$ sites, the $k$ anchors, whose radio maps the partner models receive as input, and, for $kK>1$, the proposed partners, to rank the $kK$ pairs. This makes it the best source of candidates in the joint setting: its single pair nearly matches \TwinDiff{} with ten candidates in about 1\% of the time, and on average, its largest budget exceeds \TwinDiff{} with one hundred candidates and every timed grid search except the finest, which takes about eight times longer (Sections~\ref{sec:value_results} and~\ref{sec:runtime}). Its losses split about evenly between the anchors and the partner proposals (Section~\ref{sec:value_results}), so both the value network and the partner models are possible targets for improvement. \TwinDiff{} samples candidate pairs instead. They are much better than uniformly random pairs (Sections~\ref{sec:joint_diag} and~\ref{sec:grid_results}), but with a propagation model as fast as SAIPP-Net, a grid search of the same or lower latency is better at every budget (Table~\ref{tab:grid_vs_learned}): it evaluates more sites but needs no network, and every pair of its sites is a candidate, about 93{,}000 pairs for the 431 sites of $s=7$. The diffusion model saves propagation model evaluations rather than time: with $x_0$-prediction at $N{=}10$, it takes about as long as the grid search with $s=5$ (2.73 against 2.77--2.84\,s), which evaluates 741--805 sites on the timing maps against its 17--20. Where a score map or a value map is available, it is therefore the better source of candidates.

\paragraph{Which method when.}
Exhaustive search took 64--66\,s per objective in Fixed-1Tx, counting its radio maps only (Section~\ref{sec:runtime}), and 66--78\,s in Joint-2Tx, most of it spent on computing the candidate radio maps rather than on scoring (Table~\ref{tab:runtime_components}), and it returns the optimum under the propagation model. For a single map and objective it remains the method of choice whenever a latency of a minute is acceptable, and a grid search with $s=5$ returns 99.1--99.4\% of the optimum in about 3\,s. The learned methods matter when an answer is needed faster, or when many maps have to be processed. Direct predictors reduce the latency to milliseconds, more than three orders of magnitude below the exhaustive search, at about 94\% of the optimum in the joint and 97--99\% in the conditional setting; no grid search comes close to this latency. In the conditional setting, score map shortlists also lead at larger budgets, with 99.3--99.8\% within 1.4\,s. In the joint setting, \ValueField{} leads from about 27\,ms on, with 97.6--99.1\% within 0.42\,s: averaged over the objectives, a grid search that is better takes at least eight times as long, and \TwinDiff{} is behind grid search at every budget. These comparisons refer to the stated hardware, maps and implementations. The search times scale with the cost of one propagation model evaluation, 3.6--3.9\,ms per site here, including data movement. \TwinField{} needs no evaluation and \TwinDiff{} at most $2N$; with $x_0$-prediction at $N{=}10$, it evaluates 17--20 distinct sites on the timing maps, whereas the grid of at least the same quality ($s=13$) evaluates 138. \ValueField{} evaluates one site at $k=K=1$, where the grid of at least its quality is again $s=13$, and 86 on average at $k=10$, $K=20$, against 766 for $s=5$. A more expensive propagation model, for example one with a higher resolution or three-dimensional geometry, would therefore shift the time comparison toward the learned methods. Extrapolated from the measured times, \TwinDiff{} would be as fast as the grid search of at least its quality if a propagation model evaluation took about 4.6 ($N{=}1$) to 6.2 ($N{=}10$) times longer than with SAIPP-Net. The training labels, however, would become more expensive as well, since each requires an exhaustive search. We did not test such a model.

\subsection{Scaling and Limitations}
\label{sec:disc_limits}

\paragraph{Scaling to larger areas and more transmitters.}
On our 150\,m maps, the exhaustive Joint-2Tx search costs only slightly more than the conditional one, because both are dominated by computing the radio maps of all $L\approx1.7\times10^4$ candidate sites (61--66\,s, or 3.6--3.9\,ms per site including data movement); scoring all $1.4\times10^8$ pairs adds only 4--18\,s on the GPU. With more transmitters, the scoring takes over. The radio maps are still computed once per site, but there are $\binom{L}{K}$ deployments of $K$ transmitters: about $L/3\approx5{,}700$ times as many as pairs for $K=3$, and again about $L/4$ times as many for $K=4$. Scored at the rate measured for the pairs of our maps, all deployments of one of our maps would take 6--28 GPU-hours for $K=3$ and 3--14 years for $K=4$; a search that prunes deployments could be faster. A grid of $n$ sites reduces the number of deployments by a factor of about $(L/n)^K$, about $22^K$ for $s=5$: on one of our maps, the search over the grid sites would take 5--16\,s for $K=3$ and 6--45\,min for $K=4$, but its quality for $K>2$ is unknown. Larger areas raise the share of the scoring as well. At the same resolution, the numbers of candidate sites and of receivers both grow with the area; if the time for one radio map grows in proportion to the area, computing all radio maps takes a time proportional to $L^2$, but scoring all pairs one proportional to $L^3$, so the scoring eventually dominates even for two transmitters.

\paragraph{Greedy placement of more transmitters.}
A practical exhaustive baseline for $K$ transmitters is greedy: compute the radio maps of all candidate sites once, in 61--66\,s per map here or about 3\,s for a grid with $s=5$, and add the transmitters one at a time, each by a conditional search over the candidate sites given those already placed. Each step only scores the $L$ candidates, so the cost remains dominated by the radio maps. Greedy placement is not exact, however: already for $K=2$, it stays 1.2--7.0\% below the joint optimum on average, depending on the objective (Section~\ref{sec:value_maps}). A learned conditional model replaces each conditional search by one network pass, 8.9--9.5\,ms on one of our maps (Table~\ref{tab:runtime_learned}), and needs no radio maps of candidate sites. Its input, however, contains the radio maps of the transmitters already placed: after every placement except the last, the radio map of the new transmitter has to be computed for the next step, about 8.2\,ms (Appendix~\ref{app:timing}), and added to the two input maps $P_{\max}$ and $T$ (Section~\ref{sec:fixed_obj}); after the last placement, no further step needs it. A step would thus take about 17--18\,ms, an estimate from the timed components rather than a measured latency of a model trained with several existing transmitters. The learned approach therefore avoids the radio maps of all candidate sites, not a combinatorial search, and because its cost grows with the number of transmitters, whereas the exhaustive greedy search computes its radio maps only once, its speedup depends on how many transmitters are placed.

\paragraph{Limitations.}
All references, scores and conclusions are relative to the SAIPP-Net propagation model and to the discrete set of candidate sites. SAIPP-Net was trained on ray-traced data; models trained on measurements are expected to be more accurate~\cite{zhang2020plnet,bakirtzis2025differentiate}, but such data were not available to us at the required scale. The methods use the propagation model for their training labels, for the input radio maps of the existing transmitter and of the \ValueField{} anchors, and to rank candidates, so a measurement-trained model could take its place without changes to the methods. We expect the comparisons of placement quality between the methods to carry over to such a model, whereas the time comparisons scale with the cost of one propagation model evaluation (Section~\ref{sec:disc_candidates}). SAIPP-Net's radio maps also contain a small component that is periodic in the pixel position, which slightly favours some sites in the reference deployments (Section~\ref{sec:grid_baseline}). The study assumes equal transmit powers, a single noise level and two-dimensional city maps restricted to a $150\times150$ region, and its conditional dataset contains one existing transmitter per map; conditional placement with several existing transmitters and the greedy scheme above are not evaluated. Training, validation and test maps are drawn from the same collection of city maps, so the results describe performance within this distribution, and each configuration was trained once.

\section{Conclusion}
\label{sec:conclusion}

We studied learned placement of interacting transmitters in two tasks of network planning: conditional placement, which adds a transmitter to a network whose existing transmitter is known through its radio map, and joint placement of two transmitters. Both were evaluated against exhaustive search reference deployments computed with a learned propagation model for 60{,}000 maps. In conditional placement, the score map of a single transmitter carries over and remains the strongest formulation: its argmax reaches 98.6\% of the optimum on average, and a ten-site shortlist 99.3\% in about 60\,ms, about 47 times faster than the coarsest tested grid search that is better on average. Because all objectives depend on the existing transmitters only through the strongest and the total received power at each receiver, the same formulation extends to more existing transmitters with two input maps.

In joint placement, where a score map over all pairs of sites is out of reach, predicting the two individual radio maps of the optimal pair and taking the maximum of each (\TwinField) is the fastest approach and the strongest discriminative one, at about 94\% of the per-objective optimum on average in under 10\,ms, ahead of extracting two sites by clustering from a predicted combined pathloss map and level with clustering a predicted SINR or capacity map. Sampling candidate pairs from a diffusion model over the two radio maps and ranking them with the propagation model (\TwinDiff) raises the quality with the number of candidates, but with a propagation model as fast as SAIPP-Net, an exhaustive search over the pairs of a coarse grid of sites reaches the quality of every \TwinDiff{} budget faster. The value map, the best objective value of any pair that contains a site, connects the two settings: it makes a score map available for joint placement, and the conditional score map models propose partners for its highest-ranked sites. This combination (\ValueField) reaches 97.6\% with a single SAIPP-Net evaluation in about 27\,ms and 99.1\% in about 0.34\,s, more than \TwinDiff{} with one hundred candidates; averaged over the objectives, every timed grid search that is better takes at least eight times as long.

The networks learn the objective only from their training labels, so the same architectures served four joint and seven conditional objectives. The reference deployments also characterize the problem itself. The objectives conflict, sum SINR most strongly with the others; of the stored optimal deployments, those of SINR capacity retain the most of the other objectives on average, and the learned methods inherit these conflicts. Sum SINR also loses most objective value under a given transmitter displacement, and every method, learned or not, is furthest from the optimum on it. On maps of the size considered here, the exhaustive search is dominated by computing the candidate radio maps, so the benefit of learned placement is the avoided propagation model evaluations, and coarse grids, which avoid most of them, are the baseline a learned method has to beat. The combinatorial cost of joint search takes over from three transmitters on, whereas the cost of conditional search hardly grows with the number of existing transmitters. Training conditional models with several existing transmitters and evaluating greedy chains of conditional placements are therefore the natural next steps.

\section{Declaration of Generative AI Use}
Generative AI tools were used for two purposes in this work. Anthropic Claude Opus 4.6 and 5.5 and OpenAI GPT-6 Astra assisted with parts of the code implementation (Section~\ref{sec:methods}); all such outputs were critically reviewed, tested and revised by the author before use. Claude Opus 5.5, GPT-6 Astra and GPT-6.2 Astra assisted with writing and editing the manuscript. The author reviewed and edited all outputs and takes full responsibility for the code and for the content of the published article.

\appendix

\section{Numerical Effects of the Radio Map Encoding}
\label{app:numerics}

Three approximations enter every objective value. (i)~\emph{Truncation.} A signal weaker than $-104$\,dBm is represented by $-104$\,dBm. If this signal is the interference, the computed SINR is lower than the exact one by at most a factor $1+10^{-2}$ (0.04\,dB); if it is the serving signal, both the computed and the exact SINR are at most $10^{-2}$. Hence SNR coverage, whose threshold lies at least 16\,dB above the floor, is unaffected; SINR coverage can change only at receivers whose SINR lies within 0.04\,dB of the threshold; a receiver's contribution to sum SINR changes by at most 1\% or by at most $10^{-2}$; and its contribution to SINR capacity by at most $\log_2(1.01)\approx0.014$\,bit/s/Hz. For SNR capacity (Section~\ref{sec:fixed_obj}), in which both signals are useful, flooring raises a receiver's contribution by at most $\log_2(1.02)\approx0.029$\,bit/s/Hz. (ii)~\emph{Clipping.} Radio map values above one, which occur next to a transmitter, are clipped, which caps the SNR at 60\,dB; the search and all evaluations use the clipped radio maps (Section~\ref{sec:exhaustive_implementation}). (iii)~\emph{Storage.} Radio maps stored as 8-bit images have a step of $80/255\approx0.31$\,dB. They serve as training targets and, in the Fixed-1Tx evaluations, as the Tx1 radio map; the exhaustive search and all other scores use floating-point radio maps. All three effects are relative to SAIPP-Net, whose own prediction error is not considered here.

\section{Timing Protocol and Checks}
\label{app:timing}

This appendix complements Section~\ref{sec:runtime}.

\paragraph{Timing boundary.}
Each objective is timed three times per map on the hardware of Section~\ref{sec:setup}, with GPU synchronization delimiting each request. We take the median over repetitions for each map and then average the three map medians. Models are resident, and scoring kernels and map-independent lookup tables are initialized before timing. Deployment ends when the coordinates are returned; SAIPP-Net calls used solely to assess placement quality are outside this interval.

Each request starts from the decoded and normalized city map in CPU memory; Fixed-1Tx requests also start from the full FP32 Tx1 radio map. If only the Tx1 location is known, this radio map costs one SAIPP-Net call, about 8.2\,ms (the anchor radio map of \ValueField{} with $k=K=1$), and can be reused across requests. Encoding the Tx1 radio map for the placement model, transferring the input, and evaluating and ranking proposed Tx2 sites where required all count as placement time. For exhaustive search, candidate SAIPP-Net evaluation and receiver-data preparation are included, but the initial input phase (feasible site enumeration and initial map tensor preparation) is recorded separately. The reported exhaustive latency therefore excludes this input phase.

For each learned method and objective $m$, the speedup is $T_{\mathrm{exh},m}/T_{\mathrm{method},m}$ within the same setting. Ranges group objective-specific measurements and, where stated, models; they are not confidence intervals. Each exhaustive timing solves one objective with freshly computed candidate radio maps. Dataset generation can reuse these radio maps across objectives, but the table does not report a combined all-objective run.

\paragraph{One run.}
All methods except \TwinField{} were timed in one job on one GPU, with all objectives, budgets and maps; no other compute process used this GPU during the job. \SumField{} and \ObjField{} were timed with their final HDBSCAN settings (Section~\ref{sec:hdbscan}) in a second job on the same node. It also repeated their requests with the setting $(90,5)$ of the first job, which took 0.99--1.00 times as long as there. \TwinField{} was timed in an earlier run with the same protocol on a GPU of the same type; the retrained models have the same architecture.

\paragraph{SAIPP-Net calls and timing decomposition.}
On maps 34584, 5808 and 9569, each exhaustive search issues 263, 265 and 265 batched SAIPP-Net calls (262, 264 and 264 full batches of 64 sites, followed by one batch of 13, 50 and 51 sites), which produce all candidate radio maps; the supplied Tx1 radio map requires no timed call. These are batched calls, not one call per feasible deployment. The radio map stage covers input construction, the transfer to the GPU and the forward passes; receiver preparation covers the extraction and conversion of the receiver values (Section~\ref{sec:exhaustive_implementation}). In Fixed-1Tx, our implementation moves each batch of radio maps to the CPU within the radio map stage, and then extracts and scores the receiver values there with the arithmetic of the dataset generator; Table~\ref{tab:runtime_components} reports these two steps as one stage.

For the measured deployment interval,
\[
 T_{\mathrm{exh}}=T_{\mathrm{maps}}+T_{\mathrm{receiver\ prep}}
                  +T_{\mathrm{score/select}}+T_{\mathrm{return}}.
\]
Table~\ref{tab:runtime_components} decomposes the exhaustive search into these stages. The stage times come from a separate synchronized trial per map, the one with the median profiled total, and are averaged over the three maps. Because they are measured separately, they can sum to a slightly different value than the full request. Returning the coordinates takes less than 0.1\,ms in both settings. Every exhaustive request, timed or profiled, returned the reference deployment of its map: the 126 Fixed-1Tx requests reproduced the dataset generator's candidate scores (354{,}718 site--objective values) exactly, and the 72 Joint-2Tx requests scored the same receiver values as the reference implementation.

\paragraph{Learned methods.}
In all 126 timed configurations of the heatmap and score map models (seven objectives, three maps, the heatmap model and five shortlist sizes), the request returned the site of the evaluation; for $K=200$, three of the 21 shortlists contain the same sites as in the evaluation but rank tied sites in a different order, which leaves the returned site unchanged. The timed \TwinField{} implementation decodes each channel by its argmax over the whole crop, as the original accuracy evaluations did; the outdoor decoder behind the reported quality (Section~\ref{sec:setup}) adds a mask and the collision rule, which were not timed separately.

Both diffusion settings use 50 DDIM steps. Joint \TwinDiff{} processes up to 64 samples of the same map per batch, decodes them with the collision rule and scores the distinct proposed sites with SAIPP-Net batches of up to 64; the $x_0$ and $\varepsilon$ networks use the same sampler, decoder and ranking routine. On the three maps, the $x_0$ networks evaluated 17--20 distinct sites at $N{=}10$, 35--50 at $N{=}25$ and 91--186 at $N{=}100$, and all 144 timed configurations (two parameterizations, four objectives, six budgets, three maps) reproduced the proposals and the winner of their warm-up run. The timed Fixed-1Tx implementation generates the $N$ samples of a request in one batch, as the accuracy evaluation does, decodes each over the outdoor pixels and evaluates the distinct proposed Tx2 sites with SAIPP-Net batches of up to 64, with the Tx1 radio map supplied; repeated proposals reuse the score of their site, and $N{=}1$ needs no SAIPP-Net call. On the three maps, $N{=}100$ produced 30--99 distinct sites. In all 126 timed configurations (seven objectives, six budgets, three maps), the requests returned the evaluated samples and the evaluated best of $N$. For $N>1$, candidate evaluation and best-of-$N$ selection are timed; $N=1$ requires no ranking. The accuracy evaluations of \TwinDiff{} used smaller batches (5 samples and 4 SAIPP-Net radio maps per batch). Two checks with the two \SINRSum{} models compared larger batches with this configuration. On 16 test maps, sample batches of up to 32 and SAIPP-Net batches of up to 64 produced the same candidate pairs and selected the same winners. On 250 test maps with three noise seeds each and $N{=}100$, sample batches of 32, 64 and 100 selected the same winners as batches of 5 in every case and gave the same mean $\pctgt$; with $x_0$-prediction, the scores with batches of 32 and 64 were bit-identical. The timed configuration therefore returns the evaluated placements for these models; the models of the other objectives share the architecture, the sampler and the batching code but were not checked separately.

\paragraph{\SumField{} and \ObjField.} A timed request starts from the 8-bit city map in CPU memory and ends with the returned coordinates. It contains the forward pass, the 8-bit encoding of the predicted map that the evaluation also uses, and the HDBSCAN extraction of Section~\ref{sec:hdbscan} with the implementation of the evaluation (scikit-learn 1.7.2) on four CPU cores. Each model was timed with its selected checkpoint and its final setting, with two untimed requests per map before the timed ones, which ran in a random order. All 63 timed requests returned the evaluated pair of their map.

\paragraph{\ValueField.} A timed request starts from the 8-bit city map in CPU memory and ends with the returned coordinates. It contains the value network, the anchor selection, the SAIPP-Net radio maps of the anchors (one batch), the partner model (one batch of $k$ inputs), the radio maps of the proposed partners (batches of up to 64) and the scoring of all $kK$ pairs; with $k=K=1$, the last two steps are not needed. The timed function is the one that produced the evaluated placements, with the same batches. Before timing, the value networks, every SAIPP-Net batch size from 1 to 64 and every partner batch size are warmed up, and each configuration is run once untimed. The 40 configurations of a repetition (two network kinds, four objectives, five budgets) are timed in a random order. All 360 timed requests (three maps, three repetitions, 40 configurations) returned the evaluated pair of their map.

\paragraph{Grid search.}
The timed grid search builds the grid of Section~\ref{sec:grid_baseline}, computes fresh SAIPP-Net radio maps for all grid sites in batches of up to 64, prepares the receiver values, scores all grid sites (Fixed-1Tx, with the Tx1 radio map supplied) or all pairs of grid sites (Joint-2Tx), and returns the selected coordinates; all outdoor receivers of the central region remain in the objective. On the three maps, the grids have 805, 741 and 758 sites ($s=5$), 458, 413 and 429 ($s=7$), 100, 96 and 98 ($s=15$) and 25 ($s=31$). In all 351 timed grid configurations (three maps; strides 3--31 in Fixed-1Tx and 5--31 in Joint-2Tx; all objectives), the request returned the deployment of the evaluation behind Tables~\ref{tab:grid_fixed} and~\ref{tab:grid}.

\section{Validation Curves}
\label{app:curves}

\begin{figure}[htbp]
\centering
\includegraphics[width=\textwidth]{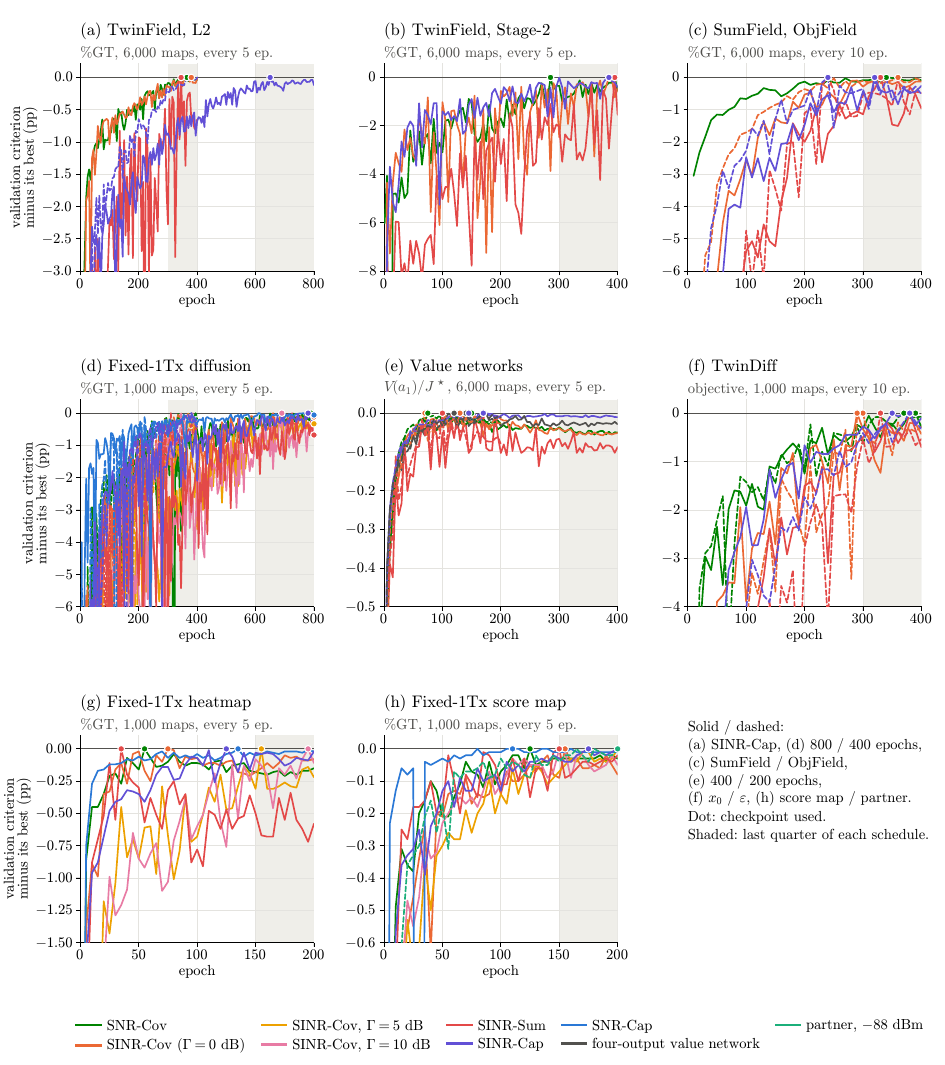}
\caption{Validation curves of all models: the checkpoint criterion at each evaluation during training, minus its best value, per objective (color). Dots mark the checkpoints used; the shaded bands are the last quarters of the schedules. (a, b) \TwinField{} with the L2 and the Stage-2 loss (L2 on \SINRCap: 400-epoch run dashed, 800-epoch run solid); (c) \SumField{} (solid) and \ObjField{} (dashed); (d) Fixed-1Tx diffusion, 400-epoch (dashed) and 800-epoch runs (solid); (e) value networks, 400 (solid) and 200 epochs (dashed); (f) \TwinDiff{}, $x_0$ (solid) and $\varepsilon$ (dashed); (g) Fixed-1Tx heatmap models; (h) Fixed-1Tx score map models (solid) and the $-88$\,dBm \SNRCov{} partner (dashed). Criteria: $\pctgt$ on 6{,}000 validation maps (a--c), $V(a_1)/J^\star$ on 6{,}000 maps (e), summed objective value divided by that of the references, on 1{,}000 maps (d, f--h).}
\label{fig:validation_curves}
\end{figure}

Figure~\ref{fig:validation_curves} shows the checkpoint criterion of every model during training (Section~\ref{sec:setup}), relative to its best value. Whether a curve still rises at the end of training is judged by a straight line fitted to its last quarter: a model counts as still improving if the line rises by at least 0.2\,pp over this quarter and the rise is significant, with a $t$-statistic of at least 2 for the slope, so that the scatter of a noisy curve alone does not count as a rise.

\SumField{} and \ObjField{} improved by 0.2--1.1\,pp from 200 to 400 epochs and now reach their best at epochs 240--360. The value networks were first trained for 50 epochs and then for 200 and for 400 epochs; the 200- and 400-epoch networks differ by at most 0.013\,pp, and the 400-epoch networks reach their best between epochs 70 and 170. The Fixed-1Tx diffusion models improved by 0.3--1.2\,pp from 200 to 400 epochs. On all 6{,}000 validation maps, the selected 800-epoch weights are 0.2--2.0\,pp better than the better of the two 400-epoch candidates, so all seven models use 800-epoch weights. Four of them still rise over the last quarter, by 0.22--0.64\,pp (\SNRCov, \SINRCovG{5}, \SINRCovG{10} and \SINRSum), at the cap of 800 epochs. \TwinField{} was trained for 400 epochs; the L2 model of \SINRCap, whose curve still rose, was also trained for 800 epochs, which raised its best validation result by 0.54\,pp, from 95.84\% to 96.37\%. The Stage-2 curves of \TwinField{} vary by 0.2--1.1\,pp from one evaluation to the next. Over the last quarter, only the \SNRCov{} curve rises significantly, by 0.50\,pp ($t=3.0$), back to the level of its best checkpoint at epoch 285; it was not trained again (Section~\ref{sec:setup}). The Fixed-1Tx heatmap and score map models and the partner were not retrained; their curves change by $-0.04$ to $+0.11$\,pp over the last quarter. Of the eight \TwinDiff{} models, three still rise by 0.32--0.33\,pp over the last quarter.

\clearpage

\bibliographystyle{IEEEtran}
\bibliography{references}

\end{document}